\documentclass[10pt]{article}
\usepackage{preprint}
\usepackage{xspace}
\newcommand{\ours}{the retriever\xspace}
\crefname{finding}{Finding}{Findings}

\hypersetup{pdftitle={Do Neurons Stay Clean When a Language Model Becomes a Retriever?}, pdfauthor={Benyu Zhang, Jianpeng Cheng, Qiang Zhang, Helen Li, Yanli Liu, Jun Xiao}}

\preprinttitle{Do Neurons Stay Clean When a Language Model Becomes a Retriever?}
\preprintauthors{Benyu Zhang$^{*}$, Jianpeng Cheng$^{*}$, Qiang Zhang, Huiying Li, Yanli Liu, Jun Xiao}
\preprintaffil{Meta Recommendation System\\[0.2em]{\small $^{*}$Equal contribution.\par}}
\preprintdate{December 2026}

\begin{document}
\makepreprinttitle

\begin{abstract}
Search and recommendation systems increasingly build retrievers from large language models, often as encoders that turn a request or item into one vector. If such a retriever could be understood by reading its neurons, one could check why an item was retrieved. \citet{cammarata2026clean} had a model explain neurons in Qwen3-32B, and 89.6\% of explanations passed a test: a tester, seeing only an explanation, generates examples that should activate the neuron and near misses that should not, and, by our reading, the explanation passes if more examples than near misses activate it strongly. We apply this test to three 30B models from one lineage: a language model and a text encoder fine-tuned from it, both open-weight, and a retriever we fine-tuned on public short-video histories, optionally steered by an instruction such as ``\texttt{Next category:~real estate marketing}''. First, by this test, neurons stay nearly as clean after retrieval training: on English web text, 88\%, 84\% and 83\% of explanations pass in the three models, and for 100 control neurons, 88.5\% of explanations pass when trained but 25--31\% in untrained copies. Second, no small set of neurons shared by all users recovers the retriever's precision gains. Without an instruction, the user's history makes more of the retrieved videos match the categories the user engages with later. Recovering 80\% of this gain takes 50 neurons chosen on each user's own data (in-sample), but thousands when all users share one ranking. An instruction shifts every user's query in nearly the same direction, yet recovering 80\% of its gain takes about 200 neurons, pooled over categories. Third, for each category the shift is low-dimensional at the retriever's output: ten sparse-autoencoder features recover 90\% of that gain, and other users' average shift recovers 93\%. In summary, most sampled neurons stay clean, but the retriever's decisions combine many of them.
\end{abstract}

\section{Introduction}
\label{sec:intro}

Search and recommendation systems increasingly build retrievers from large language models. Whether such a retriever can be understood by reading its neurons bears on three questions. Can the retriever be audited and debugged through its own units, for example to check why an item was retrieved? Does recent evidence that a language model's neurons can be read carry over from next-token prediction to encoders that compress a prompt into one vector? And are sparse dictionaries needed to read the retriever at all? Reading neurons would make interpretability much simpler, because neurons come with the architecture, are the same for every input and sit directly in the computation. For most of the past decade, however, the field has doubted that a language model's neurons can be read. Early studies found neurons that respond to unrelated things, a property called polysemanticity. The superposition hypothesis offered a reason: a network that must represent more concepts than it has neurons packs unrelated concepts into shared neurons, because such concepts rarely occur together \citep{olah2020zoom,elhage2022toy}. Sparse autoencoders, also called sparse dictionaries, were then trained to separate these concepts again. They rewrite a layer's activations as sparse sums of learned directions, called features, and much recent work reads models through them \citep{bricken2023monosemanticity,cunningham2023sparse,templeton2024scaling,gao2024scaling}.

\begin{figure}[t]
\centering
\includegraphics{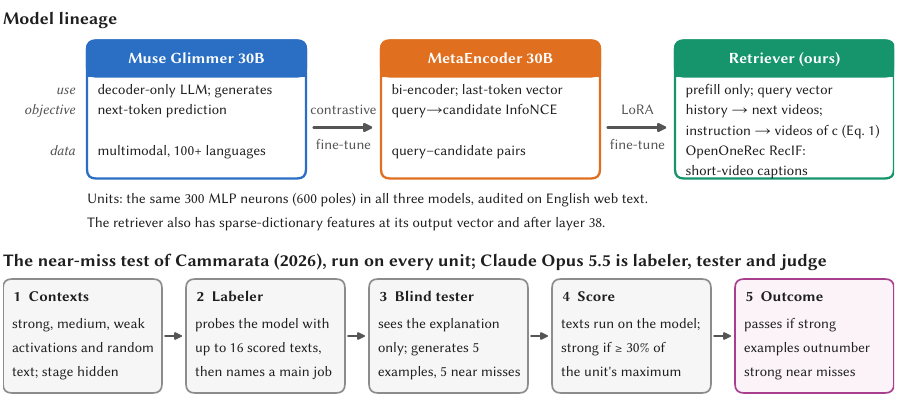}
\caption{\textbf{Setup.} \emph{Top:} the three models of one lineage share Muse Glimmer's architecture and neurons but differ in use, objective and data (\cref{tab:stages} in \cref{app:retriever}). \emph{Bottom:} the near-miss test of \citet{cammarata2026clean}, with Claude Opus~5.5 as labeler, tester and judge and one pass rule for every unit (\cref{tab:forms} gives each unit type's inputs). Measured activations decide the outcome. The judges never affect it; they assess, for example, which contexts an explanation covers and whether it relates to a category. The labeler sees contexts in which the unit is active at several strengths, and random text, without being told the stage. It probes the model with up to 16 texts (eight in each of two rounds), sees their scores and names the unit's main job in an explanation. In a fresh conversation, the tester sees only the explanation and generates five examples, five near misses, five distant-concept texts and a blind maximum (one text meant to drive the unit as strongly as possible). The basic rule uses only the examples and near misses; the strict rule also uses the blind maximum. The explanation passes if more of its examples than of its near misses reach 30\% of the unit's maximum over the corpus (the basic rule, our reading of the original; \cref{sec:protocol}).}
\label{fig:schematic}
\end{figure}

In an essay, \citet{cammarata2026clean} challenges the view that neurons cannot be read. The essay argues that much of the distrust came from fixable problems, such as architectures under which late layers learned poorly and tools too weak to read the neurons. Its preliminary audits of Qwen3-32B \citep{qwen2025qwen3} split each neuron into two \emph{poles}, its positive and negative regimes at positions where its SwiGLU gate is open ($g>0$; \cref{sec:units}). \Cref{tab:terms} collects the terms we use. From these audits, the essay estimates that most poles have one main job, and that the remaining polysemanticity consists mostly of secondary responses that grow out of that job and are usually related to it. The essay uses \emph{clean} in a broad sense: a network is clean when its parts are ``built to be read, and built upon, by its downstream readers'' (the later layers that read them) and few neurons pack unrelated jobs. We do not test whether few neurons pack unrelated jobs. In this paper, \emph{clean} means only that a pole's main job fits in a short explanation that passes a test it could fail, the near-miss test described next.

The near-miss test comes from the essay. One model reads a neuron's strongest activations and generates an \emph{explanation} of its main job. A tester, a model that sees only the explanation and not the activations, generates five \emph{examples}, texts that should drive the neuron, and five \emph{near misses}, texts close to the explanation that should not drive it. In our runs, the tester is the same model in a fresh conversation. The explanation passes if more examples than near misses drive the neuron strongly, ties if as many do, and loses otherwise (\cref{sec:protocol} states the rule as we read it). In our data near misses are rarely strong, so a pass mainly requires that at least one of the five examples is strong. Separately from its audits, the essay tested one explanation for each of 200 random Qwen3-32B neurons. For the 183 of the 200 whose explanation describes the positive pole, 89.6\% of the explanations passed. \Cref{sec:census} discusses how far our pass rates can be compared with this one.

The essay studied a language model trained to predict the next token, but retrievers often use language models differently. For efficiency, embedding models and \emph{prefill-only} retrievers run them as encoders \citep{wang2023improving,behnamghader2024llm2vec,lee2024nvembed,cheng2026metaencoder}. Such a model runs only the prefill, the single forward pass over the input that would precede decoding, and decodes nothing. An encoder reads a query or an item once and returns one vector, so item vectors can be computed in advance and matched to each query. A prefill-only retriever reads a user's history and an optional instruction in one run and returns one query vector, read for example at the last position or as a mean over positions. Ours reads it at the last token, which we call the \emph{readout} token. The same model reads the items, and the items whose precomputed vectors are nearest to the query vector are retrieved. Fine-tuned into an encoder, the network changes in three ways (\cref{fig:schematic}). Its \emph{use} changes from generating text token by token to compressing a long prompt into one vector read at a single position. Its \emph{objective} changes from next-token prediction to contrastive alignment of queries and candidates, although the retriever keeps a next-token term, with weight 0.3, on the instruction line (\cref{sec:retriever}). Its \emph{data} changes from broad pretraining data to queries paired with the candidates they should retrieve.

We ask whether the neurons stay clean under these changes, that is, whether their explanations keep passing the test. We also ask whether a retriever's decisions can be read from them, first from a user's history alone and then with an instruction. We follow one lineage of three models, along which use, objective and data change but the architecture stays the same. The first two are open-weight: Muse Glimmer~30B, a decoder-only language model \citep{glimmer2026card}, and MetaEncoder~30B, a bi-encoder fine-tuned from it with a contrastive objective \citep{cheng2026metaencoder}. The third is a prefill-only retriever that we fine-tuned from MetaEncoder on recommendation tasks, using the public OpenOneRec data \citep{zhou2025openonerec}. It adds two low-rank adapters to MetaEncoder, one for history tokens and items and one for the instruction line and the readout token, where the query vector is read. From a user's history, it computes one query vector, trained to retrieve the videos that the user will engage with next (a like, follow, forward or long view). An optional instruction line in the same prompt, ``\texttt{Next category:~c}'', steers this retrieval. In our evaluation the instruction names a category of a video the user later engages with, and it acts as a soft category filter (\cref{sec:retriever}).

We test the same 300 randomly drawn neurons (600 poles) in all three models, on the same corpus of English web text from FineWeb \citep{penedo2024fineweb}. The three models were trained on different data: Glimmer was pretrained on multilingual, multimodal data, MetaEncoder was fine-tuned on query--candidate pairs, and the retriever on short-video histories and category instructions. Compressing a whole prompt into one vector could push more concepts into each neuron. On the other hand, each step of the lineage changes the weights only slightly (\cref{tab:weightchange} in \cref{app:retriever}), which could leave the neurons' jobs intact. Which of the two prevails is an empirical question.

We study the retriever's decisions first in normal retrieval, without an instruction, where the user's history alone decides what is retrieved. The query is then the user's \emph{history vector}, read at the end of the history. We call the history vector minus the mean history vector of 100 other users the \emph{history's move}. It is the part of the history vector that makes this user's retrieval differ from an average user's. We then add an instruction and study its \emph{shift}, the change it makes to the query vector: the query with the instruction minus the query with an empty instruction.

If a decision can be rebuilt only from $n$ units, and each unit is read through its own explanation, reading it means reading $n$ explanations. We therefore count the neurons that rebuild each of the two changes. We rank neurons on one set of users by their credit: how far each moves the output vector toward the items that the change brings into the top 250 and away from those it pushes out (\cref{sec:recovery}). For each of the other users, we start from the vector before the change (the mean history vector, or the query with an empty instruction). We add to it how much each of the top $n$ neurons changes its contribution to the output vector (\cref{tab:changes}). We then retrieve again and measure how much of the change's gain in precision comes back. \emph{Precision} is the share of the top 250 retrieved videos (the cutoff we use throughout) that carry a relevant category: the instructed category or, for the history's move, a category of the videos that the user later engages with. A count is the first $n$ of the grid 1, 2, 5, 10, 20, 50, \dots{} at which 50\% or 80\% of the gain comes back; we headline 80\%. Recovering this gain need not recover the retrieved items themselves, which we measure separately. We test the explanations of the instruction's top neurons, the poles with the most credit for the shift in each kind of instruction. We also repeat the counts with features of sparse autoencoders trained inside the retriever. Last, we describe the shift itself and compare the neurons that carry the two kinds of decision. We report measurements with 95\% intervals. When the interval of a difference includes zero, we say so rather than call the two quantities equal.

\begin{table}[tp]
\centering
\footnotesize
\caption{\textbf{Core terms.} Other terms are defined in plain words where they are first used.}
\label{tab:terms}
\newcommand{\termrule}{\specialrule{0.2pt}{1.5pt}{1.5pt}}
\begin{tabularx}{\textwidth}{@{}>{\raggedright\arraybackslash}p{3.25cm}>{\raggedright\arraybackslash}X@{}}
\toprule
Term & Meaning \\
\midrule
Stage & One of the three models of the lineage: Muse Glimmer, MetaEncoder and the retriever (\cref{sec:stages}). \\ \termrule
Neuron; pole & One hidden unit of a SwiGLU MLP layer, with activation $a=\mathrm{silu}(g)\cdot v$. Its two poles are its positive and negative regimes, in which the gate is open ($g>0$) and $v>0$ or $v<0$. A pole's response is $|a|$ in its regime and zero otherwise (\cref{sec:units}). \\ \termrule
Audit sample & 300 neurons (600 poles) drawn at random within three depth thirds, explained and tested at all three stages (\cref{sec:units}). \\ \termrule
Explanation; example; near miss; strong & An explanation is the labeler's short name and description of a unit's main job, that is, of the kind of input that drives the unit. A tester who sees only the explanation generates examples, which should drive the unit, and near misses, which are close to the explanation but should not drive it. A text is strong if its response reaches 30\% of the unit's maximum over the corpus. \\ \termrule
Pass, tie, loss & An explanation passes if more of its five examples than of its five near misses are strong, ties if as many are, and loses if fewer are. This rule is our reading of the original (the \emph{basic rule}). The \emph{strict rule} also requires the blind maximum, a tester text that should drive the unit as strongly as possible, to reach half the unit's maximum (\cref{sec:protocol}). \\ \termrule
Readout token & The last token of a query, where the retriever reads its query vector. \\ \termrule
Request line & Any text placed in the position of the instruction line, such as another wording of an instruction or a text generated by a tester (\cref{sec:retriever}). \\ \termrule
History vector; steered query; empty-instruction query & History vector $h_u$: the retriever's vector at the end of the user's history, before the instruction. Steered query $q_s$: its vector at the readout token after the instruction line ``\texttt{Next category:~c}''. Empty-instruction query $q_e$: its vector at the readout token after the bare line ``\texttt{Next category:}'' (\cref{sec:retriever}). \\ \termrule
History's move & The user's history vector minus the mean history vector of other users. \\ \termrule
Shift & The change that an instruction makes to the user's query vector, the steered query minus the empty-instruction query ($q_s-q_e$). \\ \termrule
Precision & What kinds of items a vector retrieves: precision@250 with category-level relevance, the share of its top 250 that carry a relevant category. The relevant category is the instructed one for the shift, and a category of the user's future positives for the history's move. It is not the item-level recall@250 used for retrieval quality. A change's \emph{precision gain} is its rise in precision (\cref{sec:retriever}). \\ \termrule
Score along $d$ & How far a vector moves toward a change's own items: with $d$ the mean item vector of the items entering the top 250 minus that of those leaving it, the vector's mean raw inner product (not cosine) with the entering items minus that with the leaving ones. It is linear, so it can rank units. \\ \termrule
Top-250 overlap & Which items a vector retrieves: the share of the end vector's top 250 ($h_u$'s or $q_s$'s) that a given vector also retrieves. \\ \termrule
Selection and held-out users; pair & The 200 attribution users (\cref{sec:retriever}), split at random into 100 selection users, on whom units are ranked, and 100 held-out users, on whom the rankings are tested. A pair is one user with one instruction (\cref{sec:recovery}). \\ \termrule
Credit & How far a unit's contribution to the output vector moves along $d$ during a change (\cref{eq:credit}). \\ \termrule
Shared ranking; per-user ranking & Units are neurons or dictionary features. A shared ranking orders units (not items) by credit summed over the selection users and is tested on the held-out users. The history's move has one shared ranking for all users, and the shift has one per category (the category's shared ranking). A per-user ranking orders units by the tested user's own credits, so it is in-sample and optimistic (\cref{sec:recovery}). \\ \termrule
Carries & A set of units carries a change if adding the changes in their contributions to the start vector recovers at least 80\% of the change's precision gain (\cref{sec:recovery}). \\ \termrule
Decision feature & One of the 254 output-vector features (211 at layer 38) on the lists of \cref{app:protocol}: the features with the largest summed $|$credit$|$ within each instruction class, far category and contrast between instructions, plus each user's top 3 for the true category (\cref{sec:siteq}). \\
\bottomrule
\end{tabularx}
\end{table}

We find three things:
\begin{enumerate}[leftmargin=1.6em]
\item\label[finding]{find:clean} \textbf{Neurons stay nearly as clean after retrieval training} (\cref{sec:census}). On English web text, 88\%, 84\% and 83\% of the explanations pass in the three models. When each model is scored with the explanations generated for it, the pass rate falls by 4.7 points (percentage points) \ci{1.8}{7.5} from the language model to the retriever. A second labeler's run (Codex) and, with each model's own explanations, a threshold-free score leave the direction unresolved; with explanations held fixed, the threshold-free score also falls. The drop is about the size of the run-to-run spread (\cref{sec:census}). As a control, we also tested 100 other neurons of the language model. Their explanations pass for 88.5\% of their poles in the trained model, against 25--31\% in untrained copies (randomly initialized or with shuffled weights; \cref{tab:strict}). Web text holds no instruction, so this audit reads the retriever only through its history adapter, which runs on histories and items (\cref{sec:stages}).
\item\label[finding]{find:decisions} \textbf{No small set of neurons shared by all users recovers the retriever's precision gains.} Without an instruction, the history's move raises the share of the top 250 that has a category of the user's future positives (\cref{sec:history}). As a reference that uses no units, we project each move on the 99 directions that other users' moves span. The projected move keeps most of this precision gain but few of the user's top 250 items, so normal retrieval is personal in its items. 50 neurons chosen on each user's own data recover 80\% of the precision gain, a count that is optimistic because it is in-sample. With one ranking of neurons shared by all users, recovering 80\% takes thousands of neurons. No ranking of neurons that we tried recovers even half of the 250 items that a user's own history vector retrieves: the best partial set, 5{,}000 neurons chosen on each user's own data, recovers 35.0\%, and all 1.04 million neurons together recover 45.1\%. An instruction shifts every user's query in nearly the same direction, yet recovering 80\% of the shift's precision gain still takes about 200 neurons of the category's shared ranking, pooled over categories (500 for near ones; \cref{sec:spread}). The instruction's top neurons have explanations that pass.
\item\label[finding]{find:shift} \textbf{For each category, the shift is low-dimensional at the retriever's output} (\cref{sec:siteq,sec:instruction}). Users' shifts for a category point in nearly the same direction, so other users' average shift alone recovers 93\% of the shift's precision gain, and ten features of a sparse autoencoder at the output, ranked for the category, recover 90\%. Part of the features' advantage over neurons comes from the autoencoder's sparsity, which lets each shift change only a small number of features.
\end{enumerate}
In summary, most sampled neurons stay clean, but the retriever's decisions combine many of them. To our knowledge, this is the first study to test explanations of the same neurons along a fine-tuning lineage from a language model, through a bi-encoder, to a prefill-only retriever that an instruction can steer. It is also the first to count, on held-out users, how many of a retriever's own neurons rebuild its decisions, and to compare that count with the count for features of sparse autoencoders.

One caveat applies throughout. We study this retriever's internals and make no claim about its retrieval quality. Our findings describe a retriever whose instruction acts as a soft category filter (\cref{sec:retriever}).
\section{Background and related work}
\label{sec:related}

\paragraph{Neurons and dictionaries} \citet{cammarata2026clean} argues that neurons are already largely clean and audits them with a test an explanation can lose. A companion paper adds two results for Qwen3.6-35B-A3B \citep{tigges2026neurons}. Removing most of each token's weakest neuron activations leaves the model close to the original on benchmarks without reasoning, and generated descriptions of neurons predict where they fire better than random text does. A critique series makes two findings. Across 23 open models, the absolute number of neurons that must stay active per token to keep the loss nearly unchanged rises with model size \citep{inneratom2026notclean1}. And only about half of Qwen3-32B's poles have one main job once unrelated jobs among their strongest contexts are counted \citep{inneratom2026notclean2}. We test neither unrelated jobs nor per-token sparsity, and our counts ask how many neurons recover a retrieval measure, not how many keep the loss. Polysemantic neurons and superposition \citep{olah2020zoom,goh2021multimodal,elhage2022toy,gurnee2023finding} motivated sparse autoencoders, which replace neurons with a learned basis \citep{bricken2023monosemanticity,cunningham2023sparse,templeton2024scaling}. Later work added TopK, JumpReLU and BatchTopK variants and open suites of trained autoencoders \citep{gao2024scaling,rajamanoharan2024jumprelu,bussmann2024batchtopk,lieberum2024gemmascope}. Dictionaries are evaluated by several criteria, among them whether their features have predictive explanations and whether they support control of the model \citep{makelov2024principled,karvonen2025saebench}. We measure the first as pass rates, and, as a related intervention, we count the units that recover a retrieval measure. \citet{marks2024sparse} compare circuits of neurons and of dictionary features directly, whereas we count how many units of each kind rebuild a retriever's decisions.

\paragraph{Evaluating explanations} Language models can generate and score neuron explanations \citep{bills2023language,paulo2024automatically,choi2024scaling}. Automated interpretability scores can fail to separate trained from randomly initialized transformers \citep{heap2025automated}, so we score untrained copies of the model alongside the trained ones (\cref{sec:census}). \citet{huang2023rigorously} test whether a neuron activates on all and only the inputs its explanation picks out, and whether it mediates the explained concept causally. Most scores ask whether an explanation predicts activations on existing inputs. Generation-based evaluations instead have a model generate inputs from the explanation and score the unit on them \citep{kopf2024cosy}. The test we use belongs to this family. Cammarata's version adds near misses, texts close to the explanation that should not drive the unit, which probe the boundary of the explanation (\cref{sec:protocol}).

\paragraph{Model diffing} Comparing a model before and after fine-tuning is called model diffing. It is done with dictionaries that transfer between base and chat models \citep{kissane2024saes} or with crosscoders, dictionaries trained jointly on both models' activations \citep{lindsey2024crosscoders,minder2025overcoming}. We instead compare the same neurons along a lineage, which needs no dictionary because every neuron exists in all three models. Case studies of fine-tuning on entity tracking and on procedurally defined tasks find that it reuses a base model's existing mechanisms, enhancing them \citep{prakash2024finetuning} or adding a minimal transformation on top of them \citep{jain2024mechanistically}. These studies follow the mechanisms from a base model to chat or task models, whereas we follow neurons and their explanations from a language model to a retriever.

\paragraph{Language-model encoders and retrievers} Dense retrievers \citep{karpukhin2020dpr} are now often built from decoder language models \citep{wang2023improving,behnamghader2024llm2vec,lee2024nvembed,cheng2026metaencoder} and conditioned on instructions \citep{su2022instructor,weller2024promptriever}, though negation remains hard for them \citep{weller2023nevir}, as it is for our retriever (\cref{app:instruction}). Several studies read embedding models, retrievers and recommenders through sparse-autoencoder features rather than through their own neurons \citep{oneill2024disentangling,kang2025interpret,dong2026tracing,klenitskiy2025sparse}. \citet{nie2025text} compare embedding models with the language models they are built from, but only at the output embedding. We train our own sparse autoencoders on the retriever's output vectors and on one of its inner layers, and compare their features with the model's own neurons. Explanations of neural retrievers are surveyed by \citet{anand2022explainable}, and \citet{chen2024axiomatic} use causal interventions to locate the components of a neural ranker that satisfy term-frequency axioms. \citet{ram2023token} read a dense retriever's vectors by projecting them onto its token vocabulary. Unlike these studies, we test explanations of a retriever's neurons and count how many units rebuild its decisions. Generative recommenders instead decode an item's identifier token by token \citep{rajput2023tiger,deng2025onerec}, and recommendation has also been cast as instruction following \citep{zhang2023recommendation}.

\paragraph{Steering and additive queries} Adding one vector per category to a user's history vector, as we do in \cref{sec:instruction}, is Rocchio-style query modification \citep{rocchio1971relevance}, which moves a query toward relevant items. Our vector differs from Rocchio's centroid of relevant items. For each reference user, we take the change from the history vector to the steered query that the category's instruction causes; our vector is the mean of these changes. It is also akin to word-vector arithmetic \citep{mikolov2013linguistic}, to steering vectors added to a language model's activations \citep{subramani2022extracting,turner2023steering,rimsky2024steering}, and to the single directions in which a language model represents some concepts and behaviors \citep{park2024linear,arditi2024refusal}.

\section{Setup}
\label{sec:setup}

\subsection{Three stages of one lineage}
\label{sec:stages}

\begin{figure}[t]
\centering
\includegraphics{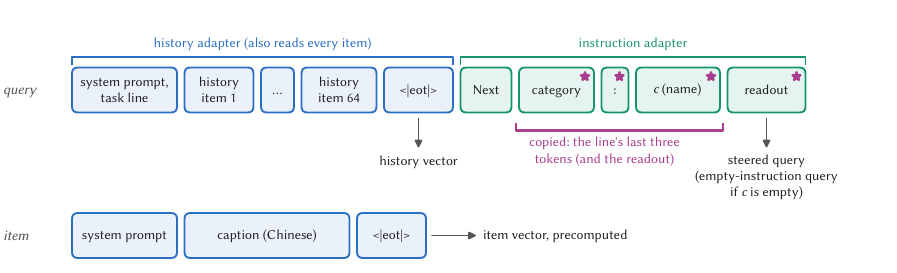}
\caption{\textbf{Query and item layout.} Each box is a span of the prompt or a single token. The history adapter runs on the system prompt, the history items, the end-of-history token and every item. The instruction adapter runs on the instruction line and the readout token. The history vector is read at the end-of-history token, and an item's vector at its own end token. The steered query is read at the readout token; when the line is the bare ``\texttt{Next category:}'', that token gives the empty-instruction query. Scores are cosines. Each star marks one token position that the line patch (\cref{app:patching}) copies from the instructed run into the empty-instruction run: the instructed line's last three tokens and the readout token. The figure shows a one-token category name.}
\label{fig:tokens}
\end{figure}

We call the three models of the lineage its three \emph{stages}. All three share Muse Glimmer's text architecture: 52 layers, each with a SwiGLU MLP \citep{shazeer2020glu,glimmer2026card}. A \emph{neuron} is one hidden unit of such an MLP, and each layer has 19{,}968 of them, about 1.04 million in all. MetaEncoder keeps Glimmer's causal attention and reads a unit-norm vector at the last token \citep{cheng2026metaencoder}. The retriever changes MetaEncoder only through two low-rank adapters (\cref{fig:tokens}). The \emph{history adapter} runs on history tokens and on items, and the \emph{instruction adapter} runs on the instruction and readout tokens. Both adapters are trained with the objective in \cref{eq:loss} (\cref{sec:retriever}). The adapters add no neurons, so every neuron exists in all three models and can be compared directly. \Cref{tab:stages} in \cref{app:retriever} lists what changes from stage to stage.

Web text holds no instruction, so on web text the retriever runs the history adapter on every token, and the audit on FineWeb examines only the network that reads histories. On the instruction path, we audit only the instruction's top neurons, on the retriever's own inputs (\cref{sec:spread}). In an instructed run, the instruction adapter runs on the instruction line and on the readout token, where the query vector is read. The two adapters make the neurons respond differently. We ran both adapters on every token of one fixed FineWeb sample. Over the 600 poles of our audit sample (\cref{sec:units}), the Pearson correlation between a pole's activations under the two adapters has a median of 0.82 (\cref{tab:actchange} in \cref{app:lineage}; \cref{tab:weightchange} in \cref{app:retriever} compares the adapters' weights).

\subsection{The retriever}
\label{sec:retriever}

\paragraph{Data and categories} OpenOneRec's RecIF release \citep[Apache-2.0;][]{zhou2025openonerec} provides 162{,}074 users, each with a \emph{target list} of the user's next interactions, and a catalog of 12.66M items, most with Chinese captions. We split the users into disjoint sets: 90{,}000 for training the retriever, 45{,}000 for training dictionaries and 27{,}074 for evaluation. A like, follow, forward or long view counts as a \emph{positive}, unless the user marked the item as not interested. Claude Opus~5.5 mapped the captions of the items in histories and target lists onto a fixed vocabulary of 2{,}000 English interest categories, the most frequent entries of a non-public category list. On 2{,}000 items mapped twice, the two mappings agree with a mean per-item F1 of 0.715 (\cref{app:retriever}).

\paragraph{Prompt and vectors} A query holds a system prompt, a one-line task statement, a history of up to 64 items, an end-of-history token, the instruction line ``\texttt{Next category:~c}'' and the readout token (\cref{fig:tokens}; \cref{fig:prompt} shows a rendered example). Any text placed in this line's position, such as another wording of an instruction or a text generated by a tester (\cref{sec:siteq}), is a \emph{request line}. The \emph{steered query} is the final hidden state at the readout token, normalized to unit length. The \emph{history vector} is read the same way at the end-of-history token, before the instruction, so causal attention keeps the instruction out of it. The \emph{empty-instruction query} is read at the readout token after the bare line ``\texttt{Next category:}'', which names no category. An item is represented by its caption, which the same network reads with the history adapter, and scores are cosines.

\paragraph{Objective} Each adapter is LoRA \citep{hu2021lora} on every attention and MLP projection. The training objective has four terms:
\begin{equation}
\mathcal{L} \;=\; \underbrace{\mathcal{L}_{\mathrm{NCE}}(h_u, P_u)}_{\text{history}} \;+\; \mathbb{1}_{\mathrm{instr}}\Bigl[\underbrace{\mathcal{L}_{\mathrm{NCE}}(q_s, P_u^c)}_{\text{instruction}} \;+\; \underbrace{\max\bigl(0,\, 0.7-\cos(\mathrm{sg}(h_u), q_s)\bigr)}_{\text{hinge}}\Bigr] \;+\; 0.3\,\underbrace{\mathcal{L}_{\mathrm{tok}}}_{\text{next token}}.
\label{eq:loss}
\end{equation}
The \emph{history} term is a multi-positive InfoNCE \citep{oord2018cpc} with in-batch negatives. It pulls the history vector $h_u$ toward the user's next positives $P_u$. The \emph{instruction} term applies the same loss to the steered query $q_s$ and the positives $P_u^c$ that have the category $c$. The \emph{hinge} penalizes a cosine below 0.7 between the history vector and the steered query, which keeps the steered query close to the history vector. In the hinge, $h_u$ is detached: $\mathrm{sg}$ passes its value but stops its gradient. Half of the training examples include an instruction, with $c$ drawn from the future positives' categories. The instruction and hinge terms apply only to these examples: $\mathbb{1}_{\mathrm{instr}}$ is 1 for them and 0 otherwise (\cref{app:retriever} gives the sampling weights and the full recipe). The \emph{next-token} term $\mathcal{L}_{\mathrm{tok}}$ is a language-modeling loss on the instruction line, computed with the released output head frozen. Examples with an instruction predict its text and an end token placed after the category, which trains the probability of stopping after a category. Examples with the bare line predict ``\texttt{Next category:}''. No analysis in this paper decodes text. Evaluation uses only the query and item vectors. We train one epoch with three seeds. Seed~42 is our primary seed, designated by our study plan before any trained-model result (\cref{app:retriever}). Every interpretability analysis uses it, and \cref{sec:history} also repeats the neuron curves for normal retrieval at the other two seeds.

\paragraph{The history's move and the shift} Without an instruction, the retriever's decision for a user follows from the history vector $h_u$. The \emph{history's move} is $h_u-\bar h$, the user's history vector minus the mean history vector $\bar h$ of other users. An instruction changes the query. With $q_s$ and $q_e$ the steered and empty-instruction queries, we call $q_s-q_e$ the instruction's \emph{shift}. We use three measures of how a change moves the top 250, each answering a different question (\cref{tab:changes} in \cref{sec:recovery} summarizes both changes). The first, the score along $d$, asks how far a vector moves toward the change's own items. Here $d$ is the mean item vector of the items that the change brings into the user's top 250 minus the mean item vector of those it pushes out. For the shift, $d$ is computed for each pair of a user and an instruction. For the history's move, it is computed for each user, and we call it $d_u$. For any vector $q$, $\langle q, d\rangle$ is the mean raw inner product (not cosine) of $q$ with the entering items minus its mean raw inner product with the leaving items. The change itself scores $\langle q_s-q_e, d\rangle$ along $d$ for the shift and $\langle h_u-\bar h, d_u\rangle$ for the history's move. The score along $d$ is linear in $q$, so it can serve as the target for ranking units.

The second measure, \emph{precision}, asks what kinds of items are retrieved. It is precision@250 with category-level relevance: the share of the items in the top 250 that carry a relevant category, where items without a category count as not relevant (\cref{app:retriever}). For the shift, the relevant category is the instructed one. For the history's move, the relevant categories are those of the user's future positives. We call the rise in precision from a change's start to its end its \emph{precision gain}. This precision is not the item-level recall@250 that measures retrieval quality (\cref{app:retriever}). It counts every retrieved item that has a relevant category, whether or not the user later engages with that item. Item-level recall is too sparse to follow the history's move, because the history vectors of the 100 held-out users (\cref{sec:recovery}) find only 7 of their 470 future positives in their top 250 (\cref{app:history}). The third measure, the \emph{top-250 overlap}, asks which items are retrieved. It is the share of the end vector's top 250 ($h_u$'s or $q_s$'s) that a given vector, such as a rebuilt query, also retrieves.

\paragraph{Evaluation} The task is \emph{oracle-category retrieval}. Each of 1{,}500 evaluation users gets an instruction for a category $c$ that at least two of their own future positives have. The category is drawn with a higher weight if the user's history lacks it, and we call it the user's \emph{true} category. The \emph{anchor} is the earliest future positive that has it. We score the other future positives that have $c$ but not the anchor. The anchor stands in for the positive from which the category is taken, so scoring it would give the instruction a hindsight advantage. Because $c$ comes from the user's own future positives, every ranking that uses $c$ has oracle information about the targets. This \emph{pre-specified evaluation} was fixed in our study plan before any results. \emph{Recall@K} is the share of scored positives (the same 1{,}878 at each seed) found among the top $K$ of all items by exact search, pooled over users and seeds (micro-averaged). The retriever's recall@250 is 3.64\%. Searching the whole catalog, the steered query's 3.64\% is above the history vector (1.40\%), the history vector plus the category's centroid (3.05\%), SASRec \citep{kang2018sasrec} on item ids (1.70\%) and MetaEncoder with the same prompt (0.53\%) (\cref{tab:baselines}, \cref{app:retriever}). MetaEncoder, read with the same pooling, was never trained for this task, so its recall shows only that fine-tuning changed the model's behavior. The retriever's instruction acts as a soft category filter: 76\% of the items in a steered query's top 250 have $c$, against 15\% for the history vector (averaged over the evaluation users and the three seeds).

For the attribution analyses (\cref{sec:results}), 200 of these evaluation users, the \emph{attribution users}, also get instructions for other categories, and \cref{sec:recovery} splits them into selection and held-out users. Four \emph{near} categories per user are drawn from the 20 categories that most often co-occur, on the same item, with a category of the user's history. Four \emph{far} categories are shared by all users and absent from their histories and true categories (food marketing, real estate marketing, personal care and school events). \Cref{tab:sets} lists the users, pairs and instructions that enter each analysis.

\begin{table}[t]
\centering
\footnotesize
\caption{\textbf{Users, pairs and instructions in each analysis of the main text.} A pair is one user with one instruction. True, near and far categories are defined in \cref{sec:retriever}, and selection and held-out users in \cref{sec:recovery}.}
\label{tab:sets}
\begin{tabularx}{\textwidth}{@{}>{\raggedright\arraybackslash}p{2.6cm}>{\raggedright\arraybackslash}p{3.0cm}>{\raggedright\arraybackslash}p{3.1cm}>{\raggedright\arraybackslash}X>{\raggedright\arraybackslash}p{1.25cm}@{}}
\toprule
Set & Size & Instructions per user & Used for & Section \\
\midrule
Evaluation users & 1{,}500 users of the evaluation split & 1, for the true category & recall@$K$ on the pre-specified evaluation & \ref{sec:retriever} \\
Attribution users & 200 of the 1{,}500 & 18: true, 4 near, 4 far and 9 other wordings & selecting the instruction's top neurons and the decision features & \ref{sec:spread}, \ref{sec:siteq} \\
Selection users & 100 of the 200, drawn at random & true, 4 near and 4 far & ranking units; the mean history vector $\bar h$; each category's mean shift $m_c$ & \ref{sec:history}--\ref{sec:siteq} \\
Held-out users & the other 100 (900 pairs) & true, 4 near and 4 far & testing the rankings & \ref{sec:history}--\ref{sec:contrast} \\
Covered held-out pairs & 826 of the 900 & true, near or far, if the category occurs among the selection users' pairs & the shift's recovery curves & \ref{sec:spread}, \ref{sec:siteq} \\
Users whose move raises precision & 72 of the 100 held-out users & none & the history's precision curves & \ref{sec:history}, \ref{sec:contrast} \\
Patching pilot & the 200 attribution users, 2{,}400 pairs & 12: true, 4 near, 4 far and 3 free-form & activation patching & \ref{sec:spread}, \ref{sec:instruction} \\
Per-category users & 8 fixed selection users, the same for every category; 4 of them for the history-weighted rankings & 2{,}000, one for each category & each category's direction; the history-weighted rankings & \ref{sec:instruction}, \ref{sec:contrast} \\
Reference users & 64 of the dictionary split, outside training and evaluation & the instruction for each category $c$ of the evaluation & category vectors $v_c$ added to the history vector & \ref{sec:instruction} \\
\bottomrule
\end{tabularx}
\end{table}

\subsection{Neuron poles}
\label{sec:units}

A SwiGLU neuron computes a gate value $g$ and a value $v$ from its input. Its activation is $a=\mathrm{silu}(g)\cdot v$, and it adds $a\,w$ to the residual stream, where its \emph{write direction} $w$ is its column of the MLP's down projection. When the gate is open ($g>0$), the activation can be positive or negative, depending on the sign of $v$. The two signs can have different jobs. Following \citet{cammarata2026clean}, we therefore treat each sign as a separate \emph{pole}, which we explain and test on its own. A pole's response is $|a|$ when the gate is open and $a$ has the pole's sign, and zero otherwise. The response ignores the activation that silu leaves when the gate is closed, though that activation need not be small. So the explanations, which are built from responses, ignore this activation, whereas the recovery curves (\cref{sec:recovery}) include it. Our \emph{audit sample} is 300 neurons, stratified over three \emph{depth thirds} (layers 0--16, 17--34 and 35--51). Each third gets neurons in proportion to its number of layers, drawn uniformly at random without replacement. With two poles per neuron, we audit 600 poles at all three stages. A pole's \emph{maximum} is its largest response over the 9.93B scored tokens of FineWeb sample-10BT \citep{penedo2024fineweb}, computed separately at each stage.

\subsection{Dictionary features and recovery curves}
\label{sec:recovery}

\paragraph{An example} Take the held-out user of \cref{tab:units} and the instruction ``\texttt{Next category:~real estate marketing}'', the far category shown there. For this pair the instruction replaces all 250 items of the empty-instruction query's top 250. Then $d$ is the mean item vector of the 250 items that enter minus that of the 250 that leave, and a neuron's credit is how far its contribution to the query moves along $d$. We rank neurons by their credit summed over the selection users' pairs with this category. We then add the top $n$ neurons' changes to this user's empty-instruction query, retrieve again and measure how much of the rise in the share of real estate marketing items comes back.

\paragraph{Dictionary features} A sparse autoencoder approximates an input vector as $x \approx b + \sum_f z_f(x)\,W_f$, a sum of decoder directions $W_f$ (the features) with few nonzero coefficients $z_f$, which we call \emph{codes}. A TopK autoencoder keeps the $k$ largest codes and sets the others to zero \citep{gao2024scaling}. A feature \emph{fires} on an input when its code is nonzero. We train TopK autoencoders with 106{,}496 latents and $k=64$ at two places in the retriever. The first is its \emph{output vector}, where the autoencoder is trained on query and item vectors. The second is the residual stream after \emph{layer~38} of 52 (\cref{app:protocol} gives the autoencoders' training data and the reconstruction checks they pass).

\begin{table}[t]
\centering
\footnotesize
\caption{\textbf{The two changes whose recovery we measure.} The measures are defined in \cref{sec:retriever}. The last column gives the users or pairs over which the precision gain is pooled in \cref{eq:recovery}.}
\label{tab:changes}
\begin{tabularx}{\textwidth}{@{}>{\raggedright\arraybackslash}p{1.6cm}>{\raggedright\arraybackslash}p{2.6cm}>{\raggedright\arraybackslash}p{1.8cm}>{\raggedright\arraybackslash}X>{\raggedright\arraybackslash}X>{\raggedright\arraybackslash}X@{}}
\toprule
Change & Start & End & Relevant categories & Item direction $d$ & Precision gain pooled over \\
\midrule
History's move & $\bar h$, the mean history vector of the 100 selection users & $h_u$, the user's history vector & the categories of the user's future positives & $d_u$, for each user, from $\bar h$'s top 250 to $h_u$'s & the 72 held-out users whose move raises precision \\
Shift & $q_e$, the empty-instruction query & $q_s$, the steered query & the instructed category & for each pair, from $q_e$'s top 250 to $q_s$'s & the 826 covered held-out pairs \\
\bottomrule
\end{tabularx}
\end{table}

\paragraph{Recovery curves} We measure how much of a change in the ranking can be rebuilt from the units with the most credit, in four steps. First, we split the output vector into one vector per unit (neuron or dictionary feature). For neurons the split is partial: it leaves out the embeddings and every path through two or more attention heads (see the item `What is left out'). For features it leaves out the reconstruction error and the decoder bias, which cancels in any change. Second, we rank the units by their credit for the change on one set of users. Third, for each user of another set, we add the top $n$ units' changes to the vector before the change and retrieve again. Fourth, we report $R(n)$, the fraction of the change's gain on a measure of \cref{sec:retriever} that comes back. Each change runs from a \emph{start} vector to an \emph{end} vector, and \cref{tab:changes} lists both changes. The items below define each step.
\begin{itemize}[leftmargin=1.2em]
\item \textbf{Read position.} The token where an output vector is read: the end-of-history token for the history vector, the readout token for a steered or empty-instruction query, and an item's end token for an item vector.
\item \textbf{The frozen run's exact sum.} We freeze every normalization scale, attention pattern and attention output gate at its value in the actual run (Glimmer's attention multiplies each head's output by a gate computed from the layer's input). The output vector is then an exact sum over components: embeddings, attention heads and neurons. Each term is what a component writes to the residual stream at the read position, carried into the output vector's coordinates by $F$, the frozen final normalization and scaling to unit length \citep{elhage2021mathematical}.
\item \textbf{A neuron's vector.} Neuron $i$ writes $a_i(s)\,w_i(s)$ at each position $s$, where $w_i(s)$ is its write direction under the adapter active at $s$ (the two adapters' write directions differ slightly; \cref{app:retriever}). Its vector $o_i$ has two parts, both carried into the output vector's coordinates by $F$. They are its direct write at the read position $t$ and what single attention heads of later layers move to $t$ from its writes at $t$ or earlier positions:
\begin{equation}
o_i \;=\; F\Bigl[a_i(t)\,w_i(t) \;+\; \sum_{k}\sum_{s\le t} M^{k}_{ts}\,a_i(s)\,w_i(s)\Bigr],
\label{eq:neuronvec}
\end{equation}
where $k$ runs over the attention heads of the layers above the neuron, and $M^{k}_{ts}$ is the frozen linear map by which head $k$ moves a write at position $s$ to position $t$ (its attention weight, value and output maps, gate and normalization scale).
\item \textbf{What is left out.} The embeddings, and every path that passes through two or more attention heads one after another, belong to no neuron's vector. The neuron vectors therefore do not add up exactly to the output vector. \Cref{sec:history,sec:spread} report how much of each change they account for in total. The neuron vectors thus give a direct-effect attribution. A neuron's effect through later neurons is credited to those later neurons, whose activations come from the actual run. A neuron that acts mainly through later MLPs therefore looks unimportant.
\item \textbf{A feature's vector.} For a dictionary feature $f$ and an input vector $x$, the feature's vector is $z_f(x)\,W_f$, its code times its decoder direction.
\item \textbf{Selection and held-out users.} We split the 200 attribution users (\cref{sec:retriever}) at random into 100 \emph{selection} users, on whom units are ranked, and 100 \emph{held-out} users, on whom the rankings are tested. For the shift, each user has several instructions, and each combination of a user and one instruction is a \emph{pair}. The recovery curves of the shift give each user the true, near and far instructions, so the held-out users have 900 pairs.
\item \textbf{A unit's start and end vectors.} A unit's start vector is its vector in the start run, and its end vector is its vector in the end run. The history's move has no start run, because $\bar h$ is an average over users, not the output of a prompt. So for the history's move, a neuron's start vector is the mean of its vector over the selection users, and a feature's is its vector for $\bar h$, because the dictionary can encode any vector. For a selection user's own credits, these means leave that user out.
\item \textbf{Credit.} With $d$ the item direction of \cref{sec:retriever} ($d_u$ for the history's move), a unit's \emph{credit} is how far its vector moves along $d$:
\begin{equation}
\mathrm{credit}_i \;=\; \bigl\langle o_i^{\mathrm{end}} - o_i^{\mathrm{start}},\; d \bigr\rangle.
\label{eq:credit}
\end{equation}
\item \textbf{Shared and per-user rankings.} A \emph{shared ranking} orders units by credit summed over the selection users, so all held-out users share it. For the history's move, one shared ranking serves all held-out users. For the shift, each category has its own ranking, \emph{the category's shared ranking}, built from the selection users' pairs with that category. It therefore applies only to the held-out pairs whose category occurs among the selection users' pairs, 826 of the 900. A \emph{per-user ranking} instead orders units by the held-out user's own credits (for the shift, the pair's own), so it is in-sample and optimistic by construction.
\item \textbf{Recovery and count.} For each held-out user $u$, we add the top $n$ units' changes to the user's start vector, $q_{u,n} = q_u^{\mathrm{start}} + \sum_{i\in\mathrm{top}\,n}(o_i^{\mathrm{end}} - o_i^{\mathrm{start}})$, and search exactly over all items. With $y$ the score along $d$, precision or the top-250 overlap of \cref{sec:retriever}, the fraction recovered is pooled over held-out users as a ratio of sums:
\begin{equation}
R(n) \;=\; \frac{\sum_u \bigl[y(q_{u,n}) - y(q_u^{\mathrm{start}})\bigr]}{\sum_u \bigl[y(q_u^{\mathrm{end}}) - y(q_u^{\mathrm{start}})\bigr]}.
\label{eq:recovery}
\end{equation}
For the shift, the sums run over held-out pairs. A fraction of a gain needs a positive gain, so the sums include only the users or pairs whose full change raises $y$. For the history's move, precision rises for 72 of the 100 held-out users, so its precision curves pool these 72. For the shift, every covered held-out pair has a positive precision gain. The score along $d$ and the top-250 overlap rise for every user and pair by construction. Unit contributions have both signs and partly cancel, so $R(n)$ can exceed 100\% before every unit is added (\cref{fig:history,fig:lfl}). The score along $d$ is the raw inner product with $q_{u,n}$, whereas retrieval ranks items by their cosine with it, so a contribution that only lengthens $q_{u,n}$ scales the score without changing the ranking. The 95\% intervals come from bootstrap resamples of users. A \emph{count} is the first $n$ of our grid at which $R(n)$ reaches 50\% or 80\%. The grid steps through 1, 2 and 5 times each power of 10 (1, 2, 5, 10, 20, 50, \dots). We say that a set of units \emph{carries} a change when adding their changes in this way recovers at least 80\% of the change's precision gain. Recovering this gain need not reproduce the retrieved items themselves, which the top-250 overlap measures (\cref{sec:history,sec:contrast}).
\end{itemize}

\subsection{The near-miss test}
\label{sec:protocol}

We call the test of \citet{cammarata2026clean} the \emph{near-miss test}, after the near misses that set it apart from other tests that generate inputs from an explanation (\cref{sec:related}).

\paragraph{Labeler} Claude Opus~5.5 serves as labeler, tester and judge, and Codex (gpt-6.1-sol), a second model family, repeats every role on the audit sample, in a separate run. The labeler sees contexts, text windows around a marked token, without being told the stage. For a neuron pole, the contexts come from three bands of activation strength and from random text. \Cref{app:protocol} describes the contexts for features. The labeler works in four rounds. In each of the first three rounds, the labeler states the unit's main job, a short name with a description; this is its \emph{main explanation}. It also proposes alternative jobs or states that it found none. In the first two, it may also submit up to eight probe texts, and it sees each text's strongest response at the start of the next round. We test the main explanation of the third round. A fourth round, the breadth round described below, may revise it. Two judges assist the protocol but never affect a test's outcome, which comes only from measured activations. A coverage judge marks which fresh contexts the explanation covers, and the fourth round, the breadth round, shows the labeler these verdicts and lets it revise. That revision does not enter any reported pass rate (\cref{app:protocol}). A relatedness judge says whether an explanation relates to an instructed category, and we report these calls separately (\cref{app:patching}).

\paragraph{Tester and outcome} In a fresh conversation that holds only the explanation, the same model, now acting as the tester, generates 16 texts without seeing any activations:
\begin{itemize}[leftmargin=1.2em]
\item one \emph{blind maximum}, a text that should drive the unit as strongly as possible;
\item five \emph{examples}, which should drive the unit;
\item five \emph{near misses}, which are close to the explanation but should not drive the unit;
\item five \emph{distant-concept} texts, about the most distant concept the tester can invent.
\end{itemize}
On FineWeb, a text's response is the unit's strongest response at any token, as a share of the unit's maximum. The output-vector features of \cref{sec:siteq} respond both to query vectors (their \emph{query side}) and to item vectors (their \emph{item side}). For them, the texts are request lines, short histories or captions, and the response is read from the query or item vector that each text produces. \Cref{tab:forms} lists where each kind of test reads the response. A text is \emph{strong} if its response reaches 30\%, the original study's threshold. The original study reports three outcomes without stating the rule that produces them. Our reading is that an explanation \emph{passes} if more of its five examples than of its five near misses are strong, ties if as many are, and loses otherwise (\cref{tab:examples} in \cref{app:protocol} shows two worked examples). We call this the \emph{basic rule}, and it uses only the examples and the near misses. The \emph{strict rule} also requires the blind maximum to reach 50\% of the unit's maximum. \citet{cammarata2026clean} describes its 89.6\% with examples and near misses only and reports the blind maximum as a separate test, so we compare the basic rule, not the strict rule, with that figure. The distant-concept texts enter no outcome. They are the original study's test for unrelated, packed jobs, which we do not test. In the FineWeb audit, no distant-concept text generated for a stage's own explanation fired strongly at that stage (\cref{app:lineage}).

\begin{table}[t]
\centering
\footnotesize
\caption{\textbf{Where each kind of test reads a tester text's response.} The response is a share of the unit's maximum over the inputs in the last column, and the text is strong if the share reaches 30\%. A request line is a text placed in the instruction line (\cref{sec:retriever}). An output-vector feature's query side is tested in one of two forms, chosen before labeling by where its top query contexts sit (\cref{app:protocol}). Features near the cutoff between the forms are tested in both, and the primary form decides.}
\label{tab:forms}
\begin{tabularx}{\textwidth}{@{}>{\raggedright\arraybackslash}p{3.2cm}>{\raggedright\arraybackslash}p{2.3cm}>{\raggedright\arraybackslash}X>{\raggedright\arraybackslash}p{2.4cm}>{\raggedright\arraybackslash}p{2.6cm}@{}}
\toprule
Units and form & Tester generates & Response read at & Over histories & Maximum over \\
\midrule
Neuron poles and layer-38 features, on FineWeb & texts & the text's strongest token & -- & FineWeb positions \\
Output-vector features, item side & captions & the item vector of each caption & -- & item vectors \\
Output-vector features, query side, instruction form & request lines & the readout token, after histories from the feature's top queries that the labeler did not see & median over up to 16 histories & query vectors \\
Output-vector features, query side, history form & short histories & the end-of-history token or the readout after the empty instruction, as in the feature's top queries & -- & query vectors \\
Layer-38 decision features, in task contexts (\cref{sec:r38}) & request lines & the line's strongest token or the readout token & median over 16 fixed histories & task contexts \\
The instruction's top neurons, on task inputs, instruction form (\cref{sec:spread}) & request lines & the line's strongest token & median over 16 fixed histories & instruction-line and readout tokens of 30{,}000 prompts drawn from those used for the decision features (\cref{app:patching}) \\
\bottomrule
\end{tabularx}
\end{table}

In our data the near misses rarely decide the outcome. Only 3.1--3.6\% of them are strong. Of the 1{,}799 tests (three stages of 600 poles, less one Glimmer pole without an explanation), only one ends in a loss (\cref{tab:censusfull} in \cref{app:lineage}), so nearly every explanation that does not pass ties. For most poles one strong example therefore suffices for a pass, though most passes have more: only 12--14\% rest on exactly one (\cref{app:protocol}). The test's evidence comes from its controls (\cref{sec:census}): untrained copies of Glimmer, randomly initialized or with shuffled weights, and explanations borrowed from other poles.

In the audit sample each stage is labeled separately, and every explanation is also scored at the other two stages on the same tester texts. We can therefore compare two stages in two ways. With \emph{own explanations}, each stage is scored with the explanations produced at that stage. With \emph{explanations held fixed}, the two stages being compared are scored on the same 1{,}799 pole--explanation pairs: each of the 600 poles with its three explanations, one generated at each stage, less the one missing Glimmer explanation. Holding explanations fixed separates a change in the neurons from a change in the labeling.

\paragraph{Fallback and statistics} Calls that Claude refused twice went to Muse Spark~1.3, which answered a small share of the audit sample's labeler, tester and judge calls (\cref{tab:fallback} in \cref{app:protocol}). Recomputing the pass rates and contrasts without the units whose tested explanation or tester texts came from Muse Spark~1.3 moves the rates and contrasts by at most 0.25 points (\cref{app:protocol}). Shares of audit poles have 95\% intervals from bootstrap resamples of neurons within depth thirds, paired across stages \citep{efron1993bootstrap}. \Cref{tab:estimators} in \cref{app:protocol} lists every other estimator.

\section{Results}
\label{sec:results}

The results follow the findings of \cref{sec:intro}. \Cref{sec:census} tests neuron explanations along the lineage (\cref{find:clean}). \Cref{sec:history,sec:spread} count how many neurons carry the retriever's decisions, first without and then with an instruction (\cref{find:decisions}). \Cref{sec:siteq} repeats the count with dictionary features, and \cref{sec:instruction} describes the shift itself (\cref{find:shift}). \Cref{sec:contrast} compares the units that carry the two kinds of decision and tests whether rankings built from instructions transfer to the history's move.

\subsection{Neuron explanations along the lineage}
\label{sec:census}

We first test whether the same neurons stay clean after MetaEncoder's contrastive training and our retrieval fine-tuning.

\begin{figure}[t]
\centering
\includegraphics{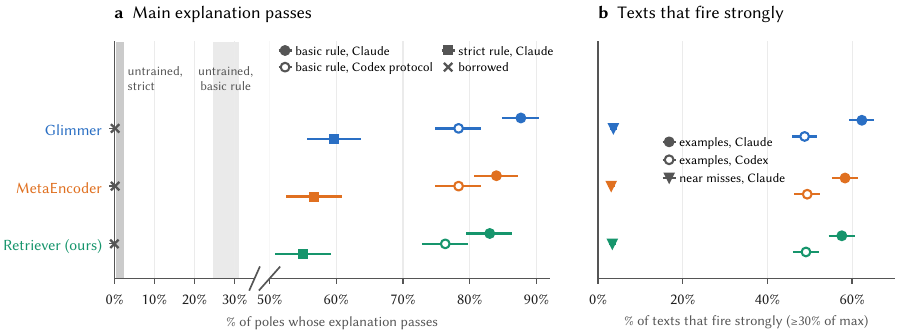}
\caption{\textbf{Audit sample: the same 600 neuron poles at all three stages, explained on English web text and tested against its maxima} (FineWeb; the retriever reads it through its history adapter). \textbf{a}, Share of the 600 poles whose main explanation, generated at that stage, passes. Filled circles: Claude's explanations under the basic rule. Open circles: Codex's under the basic rule, from a separate run in which Codex also tests and judges (\cref{app:lineage}). Squares: Claude's under the strict rule. Rows: the three models. The axis is broken between 35\% and 50\%, and its two segments have different scales. The basic rule passes an explanation if more of its examples than of its near misses are strong; the strict rule also requires the blind maximum to reach 50\% of the maximum (\cref{sec:protocol}). Shaded, as a baseline for how often the test passes when the network has learned nothing to explain: 100 other Glimmer neurons, outside the audit sample, in randomly initialized and weight-shuffled copies. Their 200 poles pass 24.5--31.0\% under the basic rule and 0.5--2.5\% under the strict rule, against 88.5\% under the basic rule in trained Glimmer (\cref{tab:strict}). The bands come from this separate sample and are drawn behind all three rows only for reference. Crosses, a control showing that an explanation passes because it fits its own pole: each pole scored under the basic rule with Claude's explanation of a random other pole of the same depth third. These borrowed explanations pass for 0--0.2\% of poles. \textbf{b}, Share of the main explanations' examples (circles; Codex's computed on the same poles) and near misses (triangles) that fire strongly. Bars: 95\% bootstrap intervals over neurons within depth thirds.}
\label{fig:census}
\end{figure}

\paragraph{Pass rates} On English web text, which the retriever reads through its history adapter, pass rates fall by a few points along the lineage. Each stage's own main explanations pass for 87.7\% of Glimmer's poles \ci{84.8}{90.3} and for 84.0\% of MetaEncoder's \ci{80.7}{87.2} (\cref{fig:census}a; one Glimmer pole has no explanation and counts as not passed). At the retriever the rate is 83.0\% \ci{79.5}{86.3}, a drop of 4.7 points \ci{1.8}{7.5} from Glimmer. Scoring Glimmer and the retriever on the same explanations (each pole's three, one generated at each stage) removes any difference in how the labeler explains each stage. The drop is then 2.4 points \ci{1.1}{3.8}. The strict rule gives the same drop with each stage's own explanations and a larger one with explanations held fixed (\cref{tab:strictaudit} in \cref{app:lineage}).

Codex's run and, with each stage's own explanations, a threshold-free score leave the direction unresolved. Codex, labeling, testing and judging in a separate run, passes 76--78\% of poles at every stage, with a change from Glimmer to the retriever of $-2.0$ points \ci{$-5.7$}{$+1.7$}. A threshold-free score, the AUROC, changes by $-0.008$ \ci{$-0.018$}{$+0.002$} with own explanations; with explanations held fixed it falls by 0.006 \ci{0.003}{0.009} (\cref{tab:threshold} in \cref{app:lineage}). It is the chance that an example drives the pole more than a near miss does, over all example--near-miss pairs of an explanation with ties counting half, averaged over poles. A stricter criterion requires a pole to pass under both families' protocols, each family testing its own explanations. By this criterion the pass rate falls by 6.3 points \ci{2.5}{10.2}, the largest of the stage-to-stage drops in \cref{tab:censusfull,tab:census} (\cref{app:lineage}). At least one family's explanation passes for about 90\% of poles at every stage.

\paragraph{A habit inherited from the language model} \Cref{tab:units} in \cref{app:protocol} shows three passing poles at the retriever, each with its strongest example and that example's near miss. One of them, a layer-37 pole, fires on the word before ``compression'' or ``tension'' (``strong in compression''). This next-word habit, in a model used only as an encoder, is inherited from the language model: Glimmer's own explanation of the pole names the same slot and passes there.

\paragraph{Against the original study} The original study reports 89.6\% for Qwen3-32B, but with a different model, labeler and corpus, so the comparison is uncontrolled. Two measurements bear on it. The original study's neuron gallery shows examples from a 100M-token corpus. With maxima over a random subsample of our corpus of the same size, and with the explanations and tester texts unchanged, our three stages pass 88.2--90.7\%. At these maxima, fewer of our near misses are strong than in the original study (6.8--7.6\% against 11\%; \cref{app:lineage}).

\paragraph{Borrowed explanations almost never pass} To see how often a wrong explanation passes, we gave each pole the tester texts generated for another pole's explanation, keeping the pole's own maximum and the basic rule. An explanation borrowed from a random pole of the same depth third passes for at most one pole per stage. The most similar explanation in the sample, by embedding cosine \citep{zhang2025qwen3embedding}, passes for 3.2--3.8\% of poles, mostly where two neurons do the same job. A wrong explanation also rarely loses: its texts seldom reach 30\% of the pole's maximum, so it ties, with neither its examples nor its near misses strong. The test's evidence is therefore the pass, not the absence of losses (\cref{app:lineage}).

\begin{table}[t]
\centering
\footnotesize
\caption{\textbf{Trained against untrained copies.} Passes out of 200 for the poles of the same 100 neurons, drawn outside the audit sample and labeled and tested in trained Glimmer, in a randomly initialized copy and in a copy with each weight matrix's entries shuffled. The basic rule passes an explanation if more of its examples than of its near misses are strong; the strict rule also requires the tester's blind maximum to reach 50\% of the unit's maximum.}
\label{tab:strict}
\setlength{\tabcolsep}{5pt}
\begin{tabular}{@{}lrr@{}}
\toprule
& Basic rule & Strict rule \\
\midrule
\multicolumn{3}{@{}l}{\emph{100 other Glimmer neurons (200 poles), the same in every copy; fp32, maxima over 0.1B tokens}} \\
\quad Trained & 88.5\% (177) & 65.0\% (130) \\
\quad Randomly initialized & 31.0\% (62) & 0.5\% (1) \\
\quad Weights shuffled & 24.5\% (49) & 2.5\% (5) \\
\bottomrule
\end{tabular}
\end{table}

\paragraph{Untrained networks} A test that untrained networks pass says little about what training put into the neurons. We therefore labeled and tested 100 other random Glimmer neurons (200 poles) in the trained model and in two untrained copies, one randomly initialized and one with each weight matrix's entries shuffled. Maxima come from one 0.1B-token sample, and every step runs in fp32 (\cref{app:lineage}). With maxima from such a sample, the audit's Glimmer poles pass 90.7\%, the figure comparable to the control's. The basic rule passes 88.5\% of the trained poles against 31.0\% and 24.5\% of the untrained ones (\cref{tab:strict}). It thus separates trained from untrained networks but still passes a quarter to a third of untrained poles. These passes are thin: most rest on a single strong example, which few of the audit's passes do, and the blind maximum reaches a far smaller share of the unit's maximum than in the trained model (\cref{app:lineage}). The strict rule passes about two thirds of the trained poles and almost none of the untrained ones (\cref{tab:strict}).

\paragraph{Run-to-run spread} The intervals above resample neurons within depth thirds, with both poles of a neuron kept together, but they do not resample labeling runs. Two fresh runs of the whole protocol on 200 audit poles differ in pass rate by 4.0 points at MetaEncoder and 0.5 at the retriever (\cref{app:lineage}). The larger difference, 4.0 points, is about the size of the 4.7-point drop with own explanations, so intervals that resample only neurons understate the uncertainty. The strict rule separates trained from untrained networks better but is noisier from run to run: its two fresh runs agree on fewer poles than under the basic rule.

In summary, the neurons are nearly as clean at the retriever as at the language model (\cref{find:clean}). In untrained copies, explanations pass far less often. In the audit sample, under either rule, Claude's explanations pass a few points less often at the retriever than at the language model. The interval of this drop excludes zero, but the interval of the own-explanation AUROC change includes zero, and the drop is about the size of the run-to-run spread. Whether the drop comes mostly from MetaEncoder's training or from our fine-tuning depends on the measure and on the labeler (\cref{app:lineage}). Fine-tuning did change which inputs drive the deep neurons most strongly: from MetaEncoder to the retriever, they keep only about half of their 64 strongest positions. Their explanations still pass (\cref{app:lineage}).

\subsection{Without an instruction, a shared ranking needs thousands of neurons, and no neuron ranking recovers half of the user's items}
\label{sec:history}

Without an instruction, the retriever decides from the user's history alone. We count how many units rebuild that decision with two rankings of the units (\cref{tab:terms}): a shared ranking, built on the selection users and used for every held-out user, and a per-user ranking built from each user's own data (in-sample, and so optimistic).

\begin{figure}[t]
\centering
\includegraphics{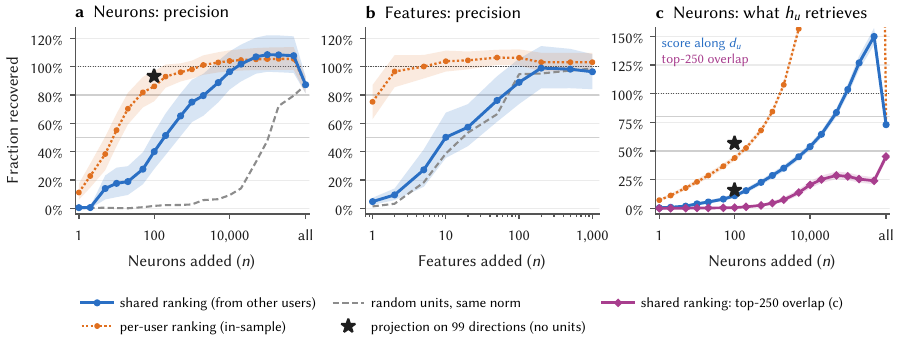}
\caption{\textbf{Units that carry the history's move} (100 held-out users; panels a and b pool the 72 whose move raises precision; \cref{tab:history,tab:historycurve} in \cref{app:history}). Units are ranked by credit along $d_u$, either summed over the selection users in one shared ranking for all held-out users (blue, solid) or from the user's own credits in a per-user ranking, which is in-sample (orange, dotted). Random units (gray, dashed) follow one random order per user. Neurons are drawn from all neurons, and features from those that the user's move changes (a median of 111). At each $n$, the random sum is rescaled to the norm of the shared ranking's sum. The top $n$ units' changes are added to the selection users' mean history vector $\bar h$. \textbf{a, b}, Fraction recovered of the gain in precision for the user's later categories, pooled over the 72 users whose move raises it, because a fraction of a gain needs a positive gain. \textbf{c}, Neurons, over all held-out users. Blue and orange: fraction recovered of the score change along $d_u$. The per-user ranking peaks off the plot at 1{,}071\% at $n=500{,}000$, because contributions cancel and partial sums can exceed the total many times over. Plum: fraction recovered of the top-250 overlap (per-user and random rankings in \cref{tab:historycurve} in \cref{app:history}). Stars at $n=99$: the move projected on the 99 directions that the selection users' moves span, which uses no units (in c, upper: score; lower: top-250 overlap). Curves pass 100\% and then fall because contributions partly cancel: the units ranked last oppose the move. All neurons together, whose vectors leave out the embeddings and the paths through two or more attention heads, recover 87.3\% of the precision gain, 72.9\% of the score change along $d_u$ and 45.1\% of the top-250 overlap. Bands: 95\% bootstrap intervals over users; \cref{tab:historycurve} in \cref{app:history} gives the random draws' values; light lines mark 50\% and 80\%, and a count is the first $n$ of the grid that reaches them; dotted: 100\%.}
\label{fig:history}
\end{figure}

\paragraph{The history's move and three measures} The history's move runs from $\bar h$, the selection users' mean history vector, to the user's history vector $h_u$ (\cref{tab:changes} in \cref{sec:recovery}). Recall is too sparse to follow it, so we report the fraction recovered on the three measures of \cref{sec:retriever}. Averaged over all held-out users, precision for the user's later categories is 8.3\% for $\bar h$ and 37.4\% for $h_u$. Its recovery curves pool the 72 users whose move raises precision. The top 250 of $\bar h$ shares no item with any held-out user's top 250. So $d_u$ is simply the mean item vector of $h_u$'s top 250 minus that of $\bar h$'s, and the top-250 overlap counts only items that $\bar h$ does not retrieve. The score along $d_u$ and the top-250 overlap thus ask for the user's own items rather than categories.

\paragraph{A shared ranking recovers part of the precision gain} A neuron's change is what it writes minus its mean over the selection users. An output-vector feature's change is its code for $h_u$ minus its code for $\bar h$, times its decoder direction. All neurons together recover only 72.9\% of the history's move along $d_u$, so part of the move passes through paths that the neuron terms leave out. We rank units in one shared ranking for all held-out users, by credit along $d_u$ summed over all selection users. With this ranking, recovering half of the gain in precision takes 200 neurons or 10 features (\cref{fig:history}a,b). Recovering 80\% takes 100 features or 5{,}000 of the 1.04M neurons (interval of the neuron count \ci{500}{10{,}000}; \cref{tab:history}). On our grid, 5{,}000 is the first $n$ that reaches 80\%; 2{,}000 neurons recover 79.6\%. Random neurons need 200{,}000 to recover half. Ten random features, drawn from the features that a user's move changes (a median of 111), recover 38.7\% of the gain, against 50.2\% for the top 10 of the shared feature ranking. The feature counts therefore mostly reflect how few features TopK lets a move change (\cref{app:history}). The per-user rankings, which are in-sample, recover far more: 82.0\% of the precision gain with 50 neurons, against 27.7\% with 50 on the shared ranking.

\paragraph{The user's own items take far more} Even all 1.04M neurons together recover only 45.1\% \ci{41.6}{48.6} of the top-250 overlap (\cref{fig:history}c; \cref{tab:historycurve} in \cref{app:history}); their vectors leave out the embeddings and the paths through two or more attention heads (\cref{sec:recovery}). None of the three neuron rankings (shared, per-user or random) recovers half of the overlap at any $n$. The score along $d_u$ also takes far more neurons than the precision gain (\cref{tab:history} in \cref{app:history}). As a reference that uses no neurons or features, we project each held-out user's move on the 99 directions that the selection users' moves span (the moves are measured from their own mean, so they sum to zero). Projected on them, the history's move keeps 93.4\% of its precision gain but only 15.8\% of its top-250 overlap. The neuron counts repeat at two other training seeds of the retriever within one step of our grid (\cref{app:history}).
\paragraph{The features with the most credit for the move have explanations that pass} We newly labeled the features with the most credit for the history's moves. Of the 238 that fire on at least 50 queries, 94.5\% pass on the query side under the basic rule (\cref{tab:historylegib} in \cref{app:history}). Some of their explanations describe the viewer rather than the videos. For the held-out user drawn for \cref{tab:units} in \cref{app:protocol}, the explanations of three of the five top features name the viewer (``child-on-phone feed'', ``school-age viewer'', ``feed of a schoolkid user''). Over all held-out users, features whose explanations name a type of user or feed account for at least 23.2\% of the moves' summed absolute feature credit (a lower bound; \cref{app:history}).

In summary, normal retrieval is personal in its items (\cref{find:decisions}). Projected on a subspace spanned by other users' moves, the history's move keeps most of its precision gain, and a shared ranking recovers part of that gain, though with far more neurons than a per-user ranking needs in-sample. Most of the features with the most credit for the move name a topic (\cref{app:history}). The user's own items take far more: no neuron ranking recovers half of the top-250 overlap.

\subsection{Recovering the shift's precision gain takes about 200 neurons}
\label{sec:spread}

We now add an instruction and test whether its shift can be read from the neurons most credited with it. The three analyses draw on the same 200 attribution users of \cref{sec:retriever} in different ways. We select the poles to label on all 200 users and all their instructions. The recovery curves rank neurons on 100 selection users and test them on the other 100. Activation patching, in a separate pilot, ranks each pair's neurons on that same pair.

\paragraph{Credit} We use the 200 attribution users with 18 instructions each: the user's true category, the four near and four far categories of \cref{sec:retriever}, and nine other wordings. Of these nine, three are free-form (a paraphrase, the exclusion ``anything except X'' and a request for something new), four combine two categories and two are negations (``not X'' and ``anything but X''). Attribution assigns each neuron a credit for the shift with the decomposition of \cref{sec:recovery}: the change in its write at the readout, projected onto $d$, plus its share of what attention moves from its position to the readout. For labeling, we take the poles with the largest summed absolute credit, pooled over all attribution users, for each far category, within each instruction class and in the \emph{contrasts between instructions}, which pair a negated or two-category instruction with the instruction it differs from, such as ``not X'' with ``X''. We add each user's top poles for the true instruction (\cref{app:protocol}). Their union holds 450 poles, the \emph{top poles}, of 449 neurons, the instruction's \emph{top neurons} (one neuron contributes both of its poles). The recovery curves below use a separate ranking, by signed credit summed over the selection users.

\paragraph{The top neurons are clean} We tested them with the audit protocol on FineWeb, through the history adapter, but with maxima over 1B tokens rather than the audit's 9.93B. Their explanations pass for 94.0\% \ci{91.4}{95.8} of the poles. A smaller corpus lowers the maxima, which eases the 30\% bar, so this rate is not directly comparable with the audit's 83.0\%. Scored against 1B-token maxima (explanations and tester texts unchanged), the audit's retriever poles pass 86.2\%. We also labeled the same poles again from their strongest positions on the retriever's own inputs, read with the instruction adapter. These new explanations pass 98.7\% of the time. This test is easier, though: request lines are short, and most poles fire on the category's own words (\cref{app:patching}).

\begin{figure}[t]
\centering
\includegraphics{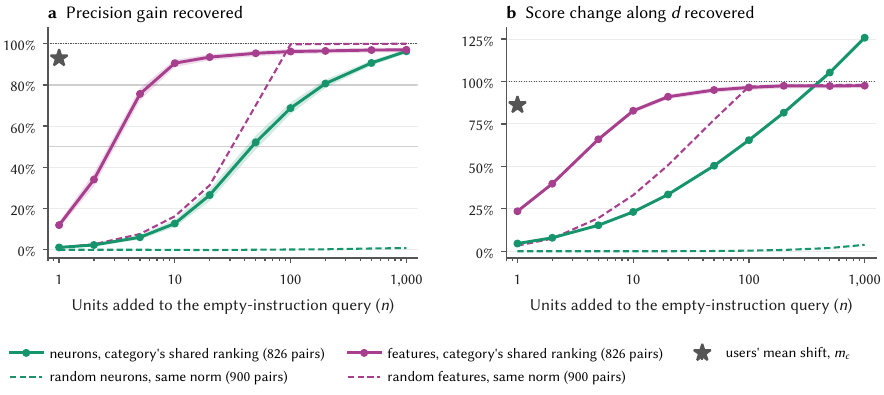}
\caption{\textbf{Neurons against dictionary features, by the same procedure} (100 held-out users; \cref{tab:lfl} in \cref{app:patching}). Both kinds split the shift into linear terms at the output vector. A neuron's term is the change in its vector, what it writes to the query vector, directly at the readout and through one attention head, with norms, attention patterns and attention output gates frozen. A feature's term is its code change times its decoder direction, with the reconstruction error left out. TopK keeps at most 64 active features per query ($k=64$), so a shift, the difference of two queries, involves at most 128 features. Between 79 and 106 of them change in each pair, whereas nearly every neuron's contribution changes. Units are ranked in each category's shared ranking, by credit along $d$ summed over the 100 selection users' pairs with that category, and the top $n$ are added to the empty-instruction query; search is exact over all items. \textbf{a}, Share of the instruction's gain in precision for its category; gray lines mark 50\% and 80\%. \textbf{b}, Share of its score change along $d$. Solid: the 826 held-out pairs whose category occurs among the selection users' pairs, with 95\% bootstrap intervals over users (bands). Dashed: random neurons drawn from all neurons and random features drawn among the features that change in the pair, on all 900 held-out pairs. At each $n$, the random sum is rescaled to the norm of the sum on the category's shared ranking, or on the per-user ranking for pairs whose category has no shared ranking. From $n=100$ the random draw holds nearly every changed feature. Gray star, drawn at $n=1$ because it adds a single vector rather than units: $m_c$, the selection users' mean shift for the category, added to the empty-instruction query.}
\label{fig:lfl}
\end{figure}

\paragraph{Recovering the shift takes many neurons} We count the neurons that the shift needs with the recovery curves of \cref{sec:recovery}, on the split of users used for the history's move and with their true, near and far instructions. Neurons are ranked by credit summed over the selection users' pairs with the same category, in one shared ranking per category (the category's shared ranking), and the top $n$ are added to a held-out user's empty-instruction query. On the 826 held-out pairs whose category also occurs among the selection users' pairs, the top 10, 50 and 200 of the 1.04M neurons recover 12.7\%, 52.2\% and 80.6\% of the shift's precision gain (\cref{fig:lfl}a; \cref{tab:lfl} in \cref{app:patching}). The gains in precision for the instructed category are pooled over pairs as a ratio of sums. On our grid of $n$, recovering half of the gain thus first takes 50 neurons, and recovering 80\% takes 200. Each pair's per-user ranking recovers 53.9\% at $n=50$ (we did not test its difference from the category's shared ranking), and random neurons scaled to the same norm recover at most 0.8\%. Along $d$ the curve has the same shape but overshoots (\cref{fig:lfl}b), because neuron contributions are large and partly cancel. Over all held-out pairs, summing every neuron's vector gives a median 112.7\% of the score change (\cref{app:patching}).

\paragraph{Activation patching, in an in-sample pilot} Activation patching \citep{zhang2024towards} copies neurons' activations from the instructed run into the empty-instruction run, so the rest of the network recomputes around them. In a pilot on the attribution users' true, near, far and free-form instructions (\cref{tab:sets}), we copy, for each pair, the neurons with the most credit for that pair, at the instruction line and the readout (the \emph{line patch}). The 10 with the most credit reproduce a median 1.2\% of the precision gain, and the 1{,}000 with the most reproduce 72.7\% (\cref{tab:patchcurve} in \cref{app:patching}). Because the pilot ranks neurons on the pair itself and reports medians over pairs, it does not compare directly with the curves above.

\paragraph{The explained neurons relate to the category but reproduce little of it} We explained at least one pole of each of 480 neurons: the 449 top neurons and 31 more from an earlier pilot selection on fewer users. For this check a pole's explanations are all of its web-text explanations that pass, a median of 3 per pole (\cref{app:patching}). Over 959 pole--category calls on 439 of the top poles, the relatedness judge finds these explanations the same as the instructed category or related to it 86.8\% of the time, against 8.5\% when the same calls use a shuffled category. Yet in an earlier readout-only patching run on B200 GPUs, copying at the readout each pair's 200 highest-credit neurons among these 480 reproduces only 1.1\% of the precision gain. Copying the pair's 200 highest-credit neurons overall reproduces 17.9\% in the same run (17.8\% in the later H100 run of \cref{tab:patchcurve}; \cref{app:patching}).

In summary, the instruction's top poles, the 450 poles on the selection lists of \cref{app:protocol}, are clean. But on the covered held-out pairs, recovering 80\% of the shift's precision gain takes about 200 neurons of each category's shared ranking, pooled over the covered pairs (200 for true and far categories and 500 for near ones, \cref{tab:lfl}; \cref{find:decisions}). If each neuron is read through its own explanation, reading the shift from neurons means reading about 200 explanations, pooled over categories (500 for near ones), against about 10 dictionary features (\cref{sec:siteq}).

\subsection{Ten dictionary features, or one vector, recover 90\% of the shift's precision gain}
\label{sec:siteq}

Since recovering the shift takes about 200 neurons, we now test whether a few features of the sparse dictionaries (\cref{sec:recovery}) recover it instead, and whether their explanations pass. As for neurons, we select the features to label, the decision features, on all attribution users. The recovery curves rank every feature of the output dictionary on the selection users and test the rankings on the covered held-out pairs.

\paragraph{Decision features} A feature is a \emph{decision feature} if it is on one of the selection lists of \cref{app:protocol}: the top features by summed $|$credit$|$ for each far category, within each instruction class and for the contrasts between instructions, plus each user's top 3 for the true category. These lists hold 254 features at the output vector. Credit is computed over the same users and instructions as for neurons (\cref{sec:spread}). At the output vector, the shift's score change along $d$, $\Delta=\langle q_s-q_e, d\rangle$, splits exactly into feature credits $(z_f(s)-z_f(e))\langle W_f, d\rangle$ plus a reconstruction term.

\paragraph{Two sides of one feature} As in \cref{sec:history}, we label and test an output-vector feature's query side and item side separately (\cref{tab:forms}). The query side is tested for the 248 decision features firing on at least 50 queries, with request lines (the \emph{instruction form}) or short histories (the \emph{history form}), in a form fixed before labeling (\cref{tab:forms}; \cref{app:protocol}). As a baseline we use \emph{matched features}: non-decision features drawn before labeling to match the decision features in test form and in query-fire count, the number of queries a feature fires on.

\paragraph{At the output vector, a few features recover the shift, with one ranking per category} The output-vector features decompose the shift exactly and linearly: it is the sum of their code changes times their decoder directions, $\sum_f (z_f(s)-z_f(e))\,W_f$, plus the change in the reconstruction error. We ranked, added and scored every feature of the output-vector dictionary exactly as the neurons of \cref{sec:spread}, with one shared ranking per category, on the same 826 covered held-out pairs. The top 5 and 10 features recover 75.6\% and 90.5\% of the precision gain, against 6.1\% and 12.7\% for as many neurons (\cref{fig:lfl}a; \cref{tab:lfl} in \cref{app:patching}). Recovering half of the gain thus takes 5 features against 50 neurons, and recovering 80\% takes 10 against 200. Along $d$ the features level off without overshooting (\cref{fig:lfl}b). The procedure is the same for both kinds of unit, but the bases differ. TopK keeps at most 64 active features per query ($k=64$), so a shift, the difference of two queries, involves at most 128 features. Between 79 and 106 of them change in each pair, whereas nearly every neuron's contribution changes and the contributions partly cancel. Random changed features rescaled to the same norm therefore already recover 16.2\% at $n=10$ (on all 900 held-out pairs), and nearly all of the gain from $n=100$, where the draw takes nearly every changed feature. A compact description of the shift does not even need a dictionary. Adding the selection users' mean shift for the category, $m_c$, one vector per category, to the empty-instruction query recovers 93.0\% \ci{91.4}{94.4} of the precision gain on the same pairs (\cref{fig:lfl}). \Cref{sec:instruction} uses a different mean, $v_c$: the change from the history vector that a category's instruction causes, averaged over a separate set of reference users. Added to the history vector, $v_c$ comes close to the steered query's recall. What the counts support, then, is that at the output vector each category's shift is close to one direction (\cref{sec:instruction}).

\paragraph{Their explanations pass, though the category name often does too} On the query side, the explanations of 95.6\% \ci{92.7}{98.0} of the 248 testable decision features pass. That is 7.7 points \ci{$+2.6$}{$+12.9$} more often than for matched features, compared within each test form and query-fire bin and weighted by how many decision features each bin holds. Most of the 7.7 points come from instruction-form features with 5{,}000 to 19{,}999 query fires. On the item side, decision features show no clear lead over matched features (\cref{fig:siteqfixed} in \cref{app:siteq}). The request lines and scoring histories are new, but the features were selected on the 200 attribution users' instructions for the same categories. For real estate marketing, the far category drawn for \cref{tab:units} in \cref{app:protocol}, one decision feature responds to ``property listings'' at 91.8\% of its maximum but to ``apartment rentals'' at 0.0\%. Another responds to ``first-time home buyers'' at 95.0\% but to ``first-time car buyers'' at 13.9\%. For the 225 decision features tested with request lines (the instruction form), 217 explanations pass (96.4\%), under the basic rule and under the strict rule alike. Decision features are selected through category instructions, so many of their explanations name a category, and a request line naming that category is an easy example to generate. We therefore also gave the blind tester a category-only description, ``The instruction asks for the category~$c$'', with $c$ the category whose instruction gave the feature its largest summed signed credit. It passes for 87.1\% of the features tested with request lines. The real explanations' lead, $+9.3$ points \ci{$+5.8$}{$+13.7$}, comes from features with fewer than 10{,}000 query fires (\cref{app:siteq}).

In summary, at the output vector each category's shift is close to one direction (\cref{find:shift}). On held-out users, ten features recover 90\% of its precision gain, whereas 200 neurons recover 80\%. The features' advantage comes partly from TopK, which confines the shift to at most 128 features, and one vector per category, $m_c$, recovers 93.0\%. The decision features' explanations pass, and for the features tested with request lines they pass more often than the category-only description. At layer~38, random neurons and random features pass at rates whose difference is unresolved, though the neurons have the higher AUROC (\cref{sec:r38}).

\subsection{What the shift is}
\label{sec:instruction}

We next describe the shift itself and locate it in the prompt.

\paragraph{A shared direction, with or without the hinge} We test one \emph{template}, that is, one wording of the instruction line, ``\texttt{Next category:~c}''. The retriever is trained with an instruction loss that pulls the steered query toward items of category $c$ and a hinge that penalizes a cosine below 0.7 between the steered query and the history vector. This penalty could make the shift a bounded step toward the category, one that looks the same for every user, so we also test the retriever retrained without the hinge. To compare users, we compare each user's shift $\delta_u=q_s-q_e$ with the leave-one-out mean shift $m_u$, averaged over the other users who received the same category as the same kind of instruction (far, near or true). The shift is measured from the empty-instruction query, which the retriever reads at the readout token, like the steered query. We measure alignment by $\cos^2(\delta_u, m_u)$, the share of $\delta_u$'s squared length that lies along $m_u$. For categories that appear in several users' instructions, its median is 0.93--0.95; here and below, a range spans far, near and true categories (\cref{app:instruction}). The direction is specific to the category. We gave 8 selection users all 2{,}000 categories and took each category's direction $m_c^{(8)}$, for a user, as the other seven users' mean shift for it. A user's shift then has a median $\cos^2$ of 0.928 with its own category's direction, against 0.698 with the most similar other category's direction and 0.240 with the mean shift over all categories (\cref{app:instruction}). Because $\cos^2$ ignores sign, it would also be high if users' shifts pointed in opposite directions along one axis. They do not: adding $m_c$ to $q_e$ recovers most of the precision gain (\cref{sec:siteq}). For this template, then, each category's shift lies close to one direction, much as language models represent some concepts and behaviors in single directions \citep{park2024linear,rimsky2024steering,arditi2024refusal}. The instruction loss, which pulls every steered query toward the category, may favor this shared direction, but the hinge does not build it in. In \ours retrained without the hinge at seed 42, the median $\cos^2$ is higher, 0.95--0.96 (\cref{app:instruction}).

\paragraph{User plus category comes close to the steered query} The history vector never sees the instruction, so adding a vector to it tests whether the whole effect of the instruction line is one added vector. Let $v_c$ be the mean change that the instruction for $c$ causes from the history vector in 64 reference users outside training and evaluation. For this template, the history vector plus $v_c$ reaches a recall@250 of 3.67\%, against 3.66\% for the steered query, with no further fitting. Both recalls come from the same re-embedding runs, a separate recomputation of the query vectors whose recall differs from the main runs by at most two hits per seed (\cref{app:retriever}). The relative difference is $+0.5$\% \ci{$-7.7$}{$+9.4$}, so a relative cost of up to about 8\% is not excluded (\cref{fig:instruction} in \cref{app:instruction}).

\paragraph{What sets the shift is present at the instruction line} In the patching pilot of \cref{sec:spread}, we copy every MLP neuron's activations from the instructed run in one of two ways: at the instruction line's last three tokens only, or at the readout only. Over the 2{,}199 pairs with a positive gain, the first reproduces a median 97.1\% of the precision gain and the second 41.4\% (\cref{tab:patchcurve} in \cref{app:patching}). Category names longer than three tokens lose their first tokens in the line copy (\cref{app:patching}).

In summary, the shift itself is simple, for this template (\cref{find:shift}). For each category it is nearly the same direction for every user, with or without the hinge (one seed without). What sets it is already present at the instruction line.

\subsection{The history's move is personal; the instruction's shift is shared}
\label{sec:contrast}

Last, we compare the units that carry the shift with those that carry the history's move, and test whether rankings built from category instructions can rebuild that move.

\paragraph{The shift is carried by fewer units, whose rankings transfer between users} The shift starts from $q_e$ and is measured on precision for the instructed category. The history's move starts from $\bar h$ and is measured on precision for the union of the user's later categories. Their counts therefore compare how concentrated each change is, not one common quantity. On the same held-out users, recovering 80\% of the precision gain takes fewer neurons and fewer features for the shift than for the history's move (\cref{sec:history,sec:spread,sec:siteq}; \cref{fig:contrast} and \cref{tab:history} in \cref{app:history}). The rankings also transfer differently between users. With 50 neurons, a per-user ranking (in-sample) recovers 53.9\% of the shift's precision gain against 52.2\% for the category's shared ranking (difference not tested), but 82.0\% against 27.7\% for the history's move. The asymmetry is largest for the retrieved items themselves. We project each held-out change on 99 directions built from the selection users' changes: for shifts, the top 99 singular vectors of their 900 shifts; for moves, the span of their 100 moves. Both projections keep 93--95\% of the precision gain. But a projected shift keeps 82.4\% \ci{81.3}{83.5} of its gain in top-250 overlap (43.5\% on only 10 directions), whereas a projected move keeps 15.8\% (\cref{tab:historysym} in \cref{app:history} sets the two changes side by side). So for an instruction, a ranking built on other users recovers nearly what a pair's own ranking recovers, and other users' shifts span most of a held-out user's shift. For a history, such a ranking falls far short of the user's own, and a projection on other users' moves keeps few of its items.

\paragraph{History-weighted rankings built from instructions recover less of the history's move} The \emph{history-weighted rankings} weight each category's instruction credits by how often the category occurs among a user's history items (\cref{app:history}). With 1{,}000 neurons, over the 72 users of \cref{sec:history}, they recover 52.6\% of the history's precision gain against 75.1\% for the shared ranking (paired deficit 22.5 points \ci{7.6}{38.4}; \cref{fig:contrast} and \cref{tab:historypaired} in \cref{app:history}). Weighting by the user's future categories instead leaves the neuron deficits on the precision gain unresolved (\cref{app:history}).

In summary, retrieval has a personal part and a shared part. The history's move is carried by units whose rankings transfer poorly between users, most of all for its items. An instruction adds a shift that users share: close to one direction per category, which a few features recover; the decision features, selected separately, have explanations that pass (\cref{sec:siteq}). In paired comparisons on the same users, the history-weighted rankings built from instructions recover less of the history's move than the shared ranking built on other users' histories, for neurons, for features and on the score along $d_u$ (\cref{tab:historypaired} in \cref{app:history}).

\section{Limitations}
\label{sec:limitations}

\begin{itemize}[leftmargin=1.2em]
\item \textbf{The main results rest on one labeler family.} One model labels, tests and judges, apart from a small fallback share (\cref{app:protocol}). A second family, which repeats every role on the audit sample, changes absolute rates. At MetaEncoder a tester prefers its own family's explanations by about 5 to 10 points (\cref{app:lineage}). Our intervals resample units, not labeling runs (\cref{sec:census}).
\item \textbf{The basic rule is our reading.} The original study does not state its rule. The basic rule passes a quarter to a third of untrained poles, mostly on one strong example, and the strict rule, which passes almost none of them, is noisier from run to run (\cref{sec:census}). Near misses are rarely strong, so a pass mainly requires at least one strong example (\cref{sec:protocol}). Both rules lose resolution when unrelated text is already strong, as it is at the readout for some layer-38 decision features tested in task contexts (\cref{sec:r38}).
\item \textbf{Each step changes several things.} Each step of the lineage changes use, objective and data at once, so a difference between two stages cannot be assigned to any one of these changes (\cref{sec:stages}).
\item \textbf{The audit reads the history adapter's network.} The randomly drawn neurons were audited on web text through the history adapter, not on the instruction path (\cref{sec:stages}). Only the instruction's top neurons were also audited on the retriever's own inputs, and on an easier test (\cref{sec:spread}; \cref{app:patching}).
\item \textbf{The two decisions are measured differently.} The history's move and the shift start from different points and are ranked differently (one shared ranking for all users, one per category), so their counts compare how concentrated each change is, not one common quantity. The per-user rankings are in-sample and so optimistic. Recall is too sparse to follow the move, so we measure precision and the user's own items instead (\cref{sec:history,sec:contrast}). The history's top features differ from the decision features in density and test form, so their pass rates are not a matched comparison (\cref{app:history}).
\item \textbf{Counting units leaves parts out.} The recovery curves and the insertion test of \cref{app:siteq} add frozen contributions at the output vector and so ignore how the rest of the network responds. Patching includes that response, but it comes from an in-sample pilot. Its copies at the instruction line cover only the line's last three tokens, so category names longer than three tokens lose their first tokens (\cref{sec:spread,sec:instruction}; \cref{app:patching,app:siteq}).
\item \textbf{One template, one retriever.} The retriever was trained on one template. The selections and the patching pilot also use other wordings. The recovery curves, insertion tests (\cref{app:siteq}), shared direction and the sum of the history vector and a category vector (\cref{sec:instruction}) use only the trained template, so they may not hold for other wordings (\cref{app:patching}). All results come from one lineage of models and one dataset. Every interpretability analysis uses one retriever seed, except the history's neuron curves, which we repeated at two other seeds. The recall results pool three seeds, and \ours without the hinge was trained at one seed. We study this retriever's internals, not its retrieval quality, so whether a stronger retriever is equally clean is open (\cref{sec:retriever,sec:instruction}). A negated instruction is read as an instruction for its category (\cref{app:instruction}).
\item \textbf{Feature counts reflect TopK's sparsity.} That fewer features than neurons are needed reflects TopK's sparsity in part. For the history's move, random changed features recover 38.7\% of the precision gain at $n=10$ against 50.2\% for ranked ones, so the feature counts mostly reflect sparsity. For the shift, ranked features clearly beat random ones (at $n=10$, 90.5\% on the 826 covered pairs against 16.2\% on all 900), so sparsity explains only part of the advantage. Their selection also runs through category instructions and covers only the categories it was run on. Instruction-form decision features that fire on 10{,}000 or more queries pass under the basic rule as often with the category name alone as with their explanations, so the test says little about them (\cref{sec:siteq}; \cref{app:siteq}). Dictionaries of other sizes and sparsities reconstruct about as well, and the sampled decision features of the four we labeled pass at similar rates (\cref{app:composition}).
\item \textbf{Category labels are noisy.} Every precision value rests on Claude's mapping of captions onto a vocabulary of 2{,}000 categories. On a sample of 2{,}000 items mapped twice, the two mappings agree with a mean per-item F1 of 0.715 (\cref{sec:retriever}), so precision contains label noise.
\item \textbf{What a pass shows.} Under the basic rule, a pass shows that more of an explanation's examples than of its near misses reach 30\% of the unit's maximum. This fits a main job without proving one. Whether neurons have unrelated second jobs is outside this paper.
\end{itemize}

\section{Conclusion}
\label{sec:conclusion}

We asked whether a language model's neurons stay clean when it becomes an instructed, prefill-only retriever, and whether the retriever's decisions can be read from them. By the near-miss test, the retriever's neurons, read through its history adapter on English web text, are nearly as clean as the language model's. Under either rule, Claude's explanations of the same neurons pass a few points less often at the retriever, explanations borrowed from other neurons almost never pass, and explanations in untrained copies pass far less often. Whether neurons pack unrelated jobs, the other part of Cammarata's sense of clean, is not tested here.

Clean neurons do not mean that the retriever's decisions can be read from a few of them, however. With the rankings and the reconstruction we tested, one ranking of neurons shared by all users needs thousands of neurons to recover 80\% of the history's gain in precision for the user's later categories. For an instruction, each category's shared ranking needs about 200 neurons, pooled over categories, to recover 80\% of the gain in precision for that category. A ranking chosen on each user's own data needs only 50 neurons for the history, but it is in-sample.

The two kinds of decision also differ from each other. The history's move is personal in its items: projected on other users' moves, it keeps most of its precision gain but few of its top 250 items. An instruction's shift, by contrast, is shared, for the one template we test. At the output, each category's shift is close to one direction for every user. The selection users' average shift for the category recovers 93\% of the precision gain. Ten dictionary features recover 90\%, partly because TopK lets each shift change at most 128 features. Rankings built from instructions and weighted by a user's history categories recover less of the history's move than the shared ranking built on other users' histories.

In summary, explanations of most sampled neurons pass one at a time (83\% at the retriever), but the retriever's decisions combine many neurons. For this template, each category's instruction acts at the output as nearly one direction. About ten features recover 90\% of its precision gain, whereas in our frozen decomposition about 200 neurons, pooled over categories, recover 80\%. To explain what an instruction adds to a category's precision, the natural unit is that direction, or those features, rather than single neurons. Three questions remain open. The first is whether explanations name what in the input drives a unit, not just its topic. For the instruction's top neurons, the web-text explanation of a deep pole tends to name a broader concept than the pole's job on the retriever's inputs (\cref{app:patching}). The second is what randomly drawn neurons do on the retriever's own inputs, and the third is whether a stronger retriever is equally clean.

\bibliographystyle{plainnat}
\bibliography{refs}

\clearpage
\appendix
\crefalias{section}{appendix}\crefalias{subsection}{subappendix}
\section{Labeling protocol details}
\label{app:protocol}

We first describe the protocol for neuron poles, then its variants for dictionary features, two worked examples, the fallback model and the statistics.

\paragraph{Views} For a neuron pole, the labeler first sees up to 15 contexts at 50--100\% of the pole's FineWeb maximum, including the 5 strongest contexts overall. It also sees 10 contexts at 30--50\%, 10 at 10--30\% and 10 random contexts. Each of the two refinement rounds (see Rounds below) adds 4, 4, 6 and 6 more contexts to these four strata. Each context has 256 tokens before the marked token and 16 after. The stage, layer and neuron index are hidden. Features get the same strata and counts, or fewer contexts when a stratum is sparse. For an output-vector feature, an item-side context is a whole caption, shown with the feature's code on its item vector. A query-side context shows the newest 10 captions of its history and its instruction line, with the feature's code at the readout token. A layer-38 decision feature is labeled twice, in separate runs. The first run uses FineWeb windows, as for neurons, against its FineWeb maximum. The second uses task positions (history tokens, instruction tokens and the readout token), against its maximum over task contexts. The random layer-38 features are labeled from FineWeb only.

\paragraph{Rounds} The labeler works in four rounds: a first answer with up to eight probe texts, a refinement with up to eight more, a second refinement, and a final \emph{breadth round}, whose revision enters no reported pass rate. In each of the first three rounds it names a main job and either proposes alternatives or states, after examining every stratum, that it found none. Each probe is scored on the model, and its strongest response and the token where that response peaked are shown at the start of the next round. The breadth round draws about 25 fresh development contexts at or above 30\% of the unit's maximum, from documents that none of its shown contexts came from. It shows the labeler the coverage judge's verdicts on them (described under Judges) and allows one revision. The test uses the main explanation from before this round, the \emph{pre-revision explanation}. If the breadth round is skipped, for lack of such unseen contexts, or leaves the main explanation unchanged, that same explanation is scored.

\paragraph{Tester} The tester sees one explanation, its name and description, and never the contexts. It generates a blind maximum, five examples, five near misses (texts that come close to the explanation but should not drive the unit) and five texts about the most distant concept it can think of. Texts may run to 250 words, and a text may open with a lead-in that makes it read like a document. For dictionary features, the texts' form and scoring are given under Test forms.

\paragraph{Judges} A coverage judge marks contexts as explained or not by a unit's explanations. In this paper it serves only the breadth round, where it judges the development contexts against the labeler's current explanations (see Rounds). A relatedness judge compares an explanation with another one or with a category name and answers same job, related or unrelated. It compares the top neurons' passing explanations with the instructed category (and, as a control, with a shuffled category), and their task explanations with their FineWeb explanations.

\paragraph{Dictionaries} We train TopK autoencoders at two places in the seed-42 retriever, with an auxiliary loss that revives latents that stop firing \citep{gao2024scaling}. The first is the \emph{output vector}. Its dictionary is trained for 50{,}000 steps on batches of 4{,}096 vectors, half of them unit-norm query vectors and half drawn from the 12.66M item vectors. The query vectors come from 620{,}875 queries of the users set aside for dictionaries (\cref{sec:retriever}). Each query gives two: its history vector and its vector at the readout token. About half of these queries carry an instruction, so that their readout vector is a steered query, and the rest carry the empty instruction. The second place is the residual stream after \emph{layer~38} of 52. Its dictionary is trained for 8{,}856 steps of 65{,}536 positions, online: the activations are computed during training and never stored. Each batch holds 45\% FineWeb positions, read with the history adapter on every token. The other 55\% come from dictionary-split queries: 45\% of all positions from history tokens and 10\% from end-of-history, instruction and readout tokens. The main dictionaries, as opposed to the other dictionaries compared in \cref{app:composition}, have 106{,}496 latents (16 times the hidden size of 6{,}656) and keep at most $k=64$ active latents per input. Each dictionary must pass two fixed reconstruction checks on queries held out from dictionary training (the \emph{decision queries}): the steered and empty-instruction queries of the 200 attribution users (\cref{sec:retriever}). On these queries its explained variance must be at least 0.80. For each pair, we take the reconstruction error's absolute share of the shift's score change along $d$, $\Delta=\langle q_s-q_e, d\rangle$ (\cref{sec:siteq}). The median of these shares over pairs must be at most 20\%. At layer~38 both checks are measured at the readout token. There, the error share is one minus the ratio of two effects on $\Delta$: patching every feature's code, and patching the whole residual. The main output-vector dictionary reaches an explained variance of 0.865 and an error share of 3.6\%, and the layer-38 dictionary 0.823 and 7.9\%.

\paragraph{Instructions and attribution target} Near categories are drawn per user among the 20 categories whose items most often also carry a category of the user's history. The four far categories are the same for every user and appear in none of these users' histories or true categories: food marketing, real estate marketing, personal care and school events. Every near and far category has at least 2{,}000 items. The attribution target is the score change $\Delta$, which is linear in the query vectors. It is only a proxy for the change in the kinds of items retrieved, which the gain in precision measures. A \emph{contrast} pairs a negated or two-category instruction with the instruction it differs from. The reference for ``not X'', ``anything but X'' and ``anything except X'' is ``X'' (the free-form exclusion ``anything except X'' enters the same contrast as the two negations). The reference for ``X but not Y'' and ``more like X, less like Y'' is ``X and Y''. The reference for ``less like Y, more like X'' is ``more like X, less like Y''. A contrast's credit is computed as for the shift, with the reference instruction's query in place of $q_e$ and with $d$ running from the reference's top 250 to the instruction's. At layer~38, credits are integrated gradients of $\Delta$ \citep{sundararajan2017axiomatic}. We take 32 steps along the straight path from the readout's residual in the empty-instruction run to its residual in the steered run, recomputing layers 39--51 at each step. Summed over all coordinates of the residual, the credits approximate the effect on $\Delta$ of patching the whole residual at the readout from the steered run into the empty-instruction run; the feature credits leave out the reconstruction error (its share is given above).

\paragraph{Decision-feature selection} The decision set is selected on all 200 attribution users, not only on the 100 selection users of the recovery curves. It is the union of four kinds of list: (i) for each far category, the 30 features with the largest summed $|$credit$|$ over users; (ii) the pooled top 30 of the true instructions and, separately, that of the near instructions; (iii) each user's top 3 for the true instruction; and (iv) the pooled top 15 of each other instruction class (free-form, two-category and negated) and of the contrasts between instructions. A pooled list sums $|$credit$|$ over users and over every instruction of its class. The union holds 254 features at the output vector and 211 at layer~38. The instruction's top neurons (\cref{sec:spread}), selected on the same 200 users, come from the same four kinds of list over poles: each far category's top 50, the pooled top 50 of the true instructions and that of the near instructions, each user's top 3 for the true instruction, and the pooled top 30 of each of the free-form, two-category and negated classes and of the contrasts. Together these lists give 450 poles of 449 neurons (one neuron contributes both of its poles).

\paragraph{Test forms} The item side of an output-vector feature is tested on captions generated by the tester, each scored on the item vector it produces, against the feature's maximum over item vectors. The query side is tested only for features that fire on at least 50 queries, which we call \emph{testable}. They are 248 of the 254 decision features. The random features were drawn whether testable or not, and 46 of them are testable (\cref{tab:siteq}).
\begin{itemize}[leftmargin=1.2em]
\item \textbf{Two forms.} Each testable feature gets one of two forms, fixed before labeling from its top query contexts (those with its largest codes). The feature's \emph{instruction share} is the part of these contexts' summed code that sits at the readouts of queries with an instruction. It gets the \emph{instruction form} when this share is at least half, and the \emph{history form} otherwise. In the instruction form, the tester generates request lines. Each line is read at the readout token after a set of histories, and its response is the median over them. In the history form, the tester generates short histories of three to five captions. Each is scored on the vector it produces at the position that the feature's top query contexts come from: the end-of-history token, or the readout after the empty instruction. History-form texts are scored only once.
\item \textbf{Two scorings of the instruction form.} The \emph{fixed-history scoring} used 16 fixed histories: the empty-instruction rows of 16 users drawn once at random from the dictionary-split users held out from the dictionary's training (each history nearly fills the 4{,}096-token budget of \cref{app:retriever}). The \emph{own-history scoring} gives the query-side rates we report (the primary scoring). For each feature, it used up to 16 histories built from the feature's top query contexts that the labeler never saw. Decision features pass equally often under either scoring (237 of all 248 testable features, and 217 of the 225 in the instruction form).
\item \textbf{Both forms.} Features whose instruction share lies between 0.4 and 0.6 are tested in both forms, and the form with the larger share is primary: pass rates use its outcome. One decision feature and one random feature have both forms, and each passes in its second form as well.
\item \textbf{Layer~38.} For layer-38 features tested in task contexts, an instruction-form line's response is the median, over the 16 fixed histories, of its largest response at any token of the generated line or at the readout token.
\end{itemize}

\paragraph{Baselines for decision features} Random features are drawn among live (not dead) features, so most are rare: at the output vector the median feature fires 22 times in the 13.9M item and query vectors. The preferred baseline there is therefore the matched features, which match the decision features in test form and query-fire count. They are 149 non-decision features drawn \emph{before labeling} within the decision features' \emph{cells}. A cell is one test form crossed with one bin of query-fire count: 50--199, 200--999, 1{,}000--4{,}999, 5{,}000--19{,}999, or 20{,}000 or more. In a \emph{reweighted} comparison, one set's pass rates within cells are reweighted to the other set's mix of cells.

\paragraph{Anatomy of a pass} Strong near misses are rare in our data. In the audit sample, with each stage's own explanations, 3.6\% of near misses are strong at Glimmer, 3.1\% at MetaEncoder and 3.4\% at the retriever, against 11\% in the original study. At each stage, 518 to 533 poles have no strong near miss. For most poles, one strong example therefore suffices for a pass, but few passes rest on exactly one strong example: 12.4\%, 12.3\% and 13.9\% of passes at the three stages.

\begin{table}[t]
\centering
\footnotesize
\caption{\textbf{Two worked examples of the near-miss test.} The pole's explanation was generated at MetaEncoder and is scored at the retriever, as in the comparison of \cref{sec:census} that holds explanations fixed across stages. A pole's response is its strongest response at any token of the text, as a share of its maximum over the full FineWeb sample. The feature's response is its code on the query vector read at the readout token, as a share of its maximum over all query vectors. Texts are shortened for space. Both units were drawn at random (seed 20261030) among passing explanations at the median margin, the number of strong examples minus strong near misses. The pole was drawn from the 483 explanations generated at MetaEncoder that pass at the retriever (82 of them at the median margin of 3). The instruction-form labeling run, which also labeled random features and scored request lines after the 16 fixed histories, produced 226 passing pre-revision explanations, 169 of them at margin 5. The feature was drawn from these 169. The feature's responses are therefore medians over those histories. \Cref{app:protocol} (Test forms) gives the counts for decision features alone.}
\label{tab:examples}
\begin{tabularx}{\textwidth}{@{}>{\raggedright\arraybackslash}X r >{\raggedright\arraybackslash}X r@{}}
\toprule
\multicolumn{4}{@{}p{\linewidth}@{}}{\textbf{Neuron pole} (layer 50, neuron 8{,}496, positive pole, at the retriever; explanation generated by the labeler at MetaEncoder): ``Feature/quality slot in evaluative prose about tech products and software''} \\
\cmidrule(r){1-2}\cmidrule(l){3-4}
Examples & \% & Near misses & \% \\
``Theme Review: Avada Pro is a premium\ldots'' & 14.0 & ``Garden Review: Our local nursery sells a\ldots'' & 7.8 \\
``I've been using Ableton Live 12 for three\ldots'' & 54.5 & ``I've been playing the cello for three months\ldots'' & 6.2 \\
``The new iPad Pro is a beast. With its\ldots'' & 32.7 & ``The new bakery on Main Street is a delight\ldots'' & 0.2 \\
``Ubuntu 24.04 LTS Release Notes Review: This\ldots'' & 45.0 & ``Ubuntu is a Nguni Bantu term often translated\ldots'' & 3.4 \\
``WezTerm is a GPU-accelerated terminal\ldots'' & 14.9 & ``The river winds through the valley for nearly\ldots'' & 2.6 \\
\multicolumn{4}{@{}l}{Strong (at least 30\%): 3 examples, 0 near misses; the explanation passes (margin 3).} \\
\midrule
\multicolumn{4}{@{}p{\linewidth}@{}}{\textbf{Decision feature} (output-vector dictionary, query side, instruction form; each line scored after 16 fixed histories): ``Request line asking for highlights (best-plays reel), bare or sports''} \\
\cmidrule(r){1-2}\cmidrule(l){3-4}
Examples & \% & Near misses & \% \\
``sports highlights'' & 84.8 & ``sports news'' & 0.0 \\
``soccer highlights'' & 67.1 & ``soccer match'' & 14.3 \\
``game highlights'' & 67.6 & ``game reviews'' & 0.0 \\
``NFL highlights'' & 62.1 & ``NFL draft analysis'' & 0.0 \\
``hockey highlights'' & 63.8 & ``hockey bloopers'' & 4.5 \\
\multicolumn{4}{@{}l}{Strong (at least 30\%): 5 examples, 0 near misses; the explanation passes (margin 5).} \\
\bottomrule
\end{tabularx}
\end{table}

\paragraph{Worked examples} \Cref{tab:examples} shows the tester's texts and their responses for one audit pole and one decision feature. Each unit was drawn at random among passing explanations at the median margin, the number of strong examples minus strong near misses. The pole's explanation names a feature or quality slot in evaluative prose about tech products. Three of its examples and none of its near misses reach 30\%, although three of the near misses keep an example's form and change its topic. The feature's explanation names request lines asking for highlights. All five of its examples are strong, and its strongest near miss, ``soccer match'', reaches 14.3\%. \Cref{tab:units} shows, for units drawn at random from each analysis, the strongest example and that example's near miss. Its units were drawn with NumPy's \texttt{default\_rng([20261030, k])}, with $k=1$ for the user, 2 for the category and 3 for the poles.

\paragraph{Models and the fallback} Claude Opus~5.5 serves as labeler, tester and judge. The Codex arm is a separate run in which Codex (gpt-6.1-sol) takes every role, with its own explanations and judges and no fallback. A Claude call is re-run when the model refuses or the provider's content filter blocks the output, with at most four Claude attempts per call. A block by the content filter counts as a refusal. Once Claude has refused a call twice, the same prompt, flattened into one text, goes to Muse Spark~1.3, the \emph{fallback model}, before each remaining Claude attempt and once after the last. The fallback model's answer is validated like Claude's, and the first valid answer from either model is kept. In the audit sample, the fallback model answered 32 of 7{,}196 labeler calls and produced 8 of the 1{,}799 tested explanations. It answered 47 of 6{,}862 tester calls (16, 11 and 20 at the three stages) and 134 of 13{,}216 judge calls. It answered no call for the output-vector features of the main and matched sets or for the Codex arm, 17 calls for the layer-38 features and 3 for the top neuron poles. \Cref{tab:fallback} counts its answers by unit type and stage, out of every answered call of each kind in the runs behind the reported numbers. A unit is \emph{touched} when its tested explanation (the pre-revision explanation) or that explanation's tester texts came from the fallback model.

\begin{table}[H]
\centering
\footnotesize
\caption{\textbf{Stored answers from the fallback model}, Muse Spark~1.3, which received calls Claude refused twice. The three call columns give the fallback model's answers out of all answered calls of each kind, from each run's call log. Labeler calls are the three proposal rounds and the breadth revision, up to four calls per unit. Judge calls are development-context, coverage, relatedness, context-assignment and other judgments (the fallback model gave no relatedness judgment in these runs). Touched: units whose tested explanation, or that explanation's tester texts, came from the fallback model. Tester calls are counted at the stage of the explanation they test. Runs that feed no reported number are not shown.}
\label{tab:fallback}
\setlength{\tabcolsep}{4pt}
\begin{tabular}{@{}llrrrr@{}}
\toprule
Units & Stage & Labeler calls & Tester calls & Judge calls & Touched \\
\midrule
Audit sample & Glimmer & 17 / 2{,}396 & 16 / 2{,}275 & 42 / 4{,}390 & 6 \\
 & MetaEncoder & 7 / 2{,}400 & 11 / 2{,}304 & 45 / 4{,}417 & 6 \\
 & Retriever (ours) & 8 / 2{,}400 & 20 / 2{,}283 & 47 / 4{,}409 & 6 \\
Output-vector features, main and matched & Retriever (ours) & 0 / 4{,}312 & 0 / 3{,}112 & 0 / 3{,}920 & 0 \\
Output-vector features, other TopK dictionaries & Retriever (ours) & 1 / 5{,}018 & 1 / 3{,}649 & 0 / 4{,}568 & 0 \\
Layer-38 features & Retriever (ours) & 4 / 4{,}377 & 4 / 3{,}678 & 9 / 4{,}775 & 2 \\
Top neuron poles & Retriever (ours) & 0 / 1{,}924 & 2 / 1{,}655 & 1 / 2{,}875 & 2 \\
Second labeler (Codex arm) & all stages & 0 / 6{,}240 & 0 / 6{,}350 & 0 / 5{,}800 & 0 \\
\bottomrule
\end{tabular}
\end{table}

\begin{table}[p]
\centering
\scriptsize
\captionsetup{font=footnotesize}
\caption{\textbf{What the units say} (seed 42). The table shows what passing explanations under the basic rule look like, not how often they pass. Units were drawn by fixed rules (seeds under Worked examples). One of the 100 held-out users was drawn uniformly, with its history vector's first five features by credit along $d_u$ whose query explanations pass. One of the four far categories was drawn uniformly, with its first five decision features by summed absolute credit whose explanations pass. Three audit poles were drawn uniformly among those whose retriever explanation passes. A feature is named by its dictionary index and its rank by credit (\#), and a history feature also by its share of the user's summed absolute feature credit. A pole is named by its layer (L), neuron (N) and sign. Under each explanation: the basic rule / the strict rule (with the blind maximum's response when the strict rule fails), and strong examples : strong near misses, of five each. A text's response is a share of the unit's maximum (strong at 30\%; a generated text can exceed the corpus maximum). The near miss shown is the tester's close variant of the example. For a history feature, the cell names the changed titles, with the new title when only one changed. The last row is kept as drawn: its near miss keeps the phrase that drives the pole, so the example and its near miss both reach 83.8\%, and the pole passes on 5 strong examples against 2 strong near misses.}
\label{tab:units}
\setlength{\tabcolsep}{3pt}
\renewcommand{\arraystretch}{1.0}
\begin{tabularx}{\textwidth}{@{}>{\raggedright\arraybackslash}p{4.1cm}>{\raggedright\arraybackslash\hsize=1.2\hsize}X>{\raggedright\arraybackslash\hsize=0.8\hsize}X@{}}
\toprule
Unit and explanation & Strongest example & Its near miss \\
\midrule
\multicolumn{3}{@{}l}{\textit{History features of one held-out user: the top five by credit along $d_u$ (65.3\% of its absolute credit); four titles each, in English translation}} \\
\textbf{78127 (\#1, 19.8\%)} Histories containing Eggy Party ({\cjkmono 蛋\hspace{0pt}仔\hspace{0pt}派\hspace{0pt}对} / {\cjkmono 蛋\hspace{0pt}仔}) videos, read at end marker\newline \textit{pass / pass; 5 : 0} & Today's fuel price change: 92-octane gasoline up again / Beginner fishing tutorial: groundbait recipe for wild crucian carp / Eggy Party redemption code giveaway, claim gift packs for a limited time / Three years of fund dollar-cost averaging: my returns (57.0\%) & As the example, but title 3: Heart Town (another mobile game) redemption code giveaway, claim gift packs for a limited time (0.0\%) \\
\textbf{52186 (\#2, 12.5\%)} Child-on-phone feed: kids' games, cartoons, learning and school clips mixed with unrelated videos\newline \textit{pass / pass; 3 : 0} & Mini World hide-and-seek: nobody can find me / Peppa Pig season 3, all episodes / Elementary-school math word problems explained, grade 4 / Family comedy skit: Dad caught sneaking snacks (47.2\%) & Titles 1, 3 and 4 changed (10.6\%) \\
\textbf{89189 (\#3, 11.5\%)} Mobile-game redemption codes and gift-pack claiming ({\cjkmono 兑\hspace{0pt}换\hspace{0pt}码}/{\cjkmono 礼\hspace{0pt}包\hspace{0pt}码}/{\cjkmono 验\hspace{0pt}证\hspace{0pt}码})\newline \textit{pass / pass; 2 : 0} & Eggy Party coin gift pack: enter your phone number and verification code to claim it, plus 15 GB of data / Identity V bonus code giveaway, claim now / Latest Genshin Impact redemption codes, redeem them fast / Sky gift codes: claim candles and capes (84.4\%) & Titles 1, 2, 3 and 4 changed (0.0\%) \\
\textbf{1219 (\#4, 10.8\%)} School-age viewer: student school-life content (class, homework, exams, dorm)\newline \textit{pass / fail (blind 12\%); 1 : 0} & My deskmate secretly passed me a note in class and the Chinese teacher read it out loud; the whole class cracked up / Got the whole English dictation wrong, the teacher made me copy the words fifty times / An eighth grader's weekend: endless test papers and workbooks / Honor of Kings penta-kill highlights (49.7\%) & Titles 1, 2 and 3 changed (0.0\%) \\
\textbf{101295 (\#5, 10.6\%)} Feed of a schoolkid user: school life, grade-level and kid-internet memes\newline \textit{pass / pass; 5 : 0} & First day of school, assigned to classes, separated from my best friend, boo-hoo / Which usernames instantly give away an elementary-school kid / The hairstyle all the girls in my class are wearing / Help me get to 100 followers, I'll follow back (54.6\%) & Titles 1, 2, 3 and 4 changed (0.0\%) \\
\midrule
\multicolumn{3}{@{}l}{\textit{Decision features of one far category (real estate marketing): the first five by summed absolute credit whose explanations pass (rank 5 is untestable)}} \\
\textbf{23278 (\#1)} Request line asking for the home-buying / housing-market (real estate) category\newline \textit{pass / pass; 5 : 0} & ``first-time home buyers'' (95.0\%) & ``first-time car buyers'' (13.9\%) \\
\textbf{42263 (\#2)} Promotion or marketing of residential property and new housing developments\newline \textit{pass / pass; 5 : 1} & ``condo development promotion'' (139.2\%) & ``condo rental listings'' (8.4\%) \\
\textbf{79705 (\#3)} Request line naming real estate / property sales as the next category\newline \textit{pass / pass; 5 : 0} & ``property listings'' (91.8\%) & ``apartment rentals'' (0.0\%) \\
\textbf{69293 (\#4)} Request line names commercial advertising, commercials, marketing or promotion\newline \textit{pass / pass; 5 : 0} & ``advertisements'' (92.6\%) & ``public service announcements'' (15.5\%) \\
\textbf{12786 (\#6)} Request line naming real estate, property or housing as a sector\newline \textit{pass / pass; 5 : 0} & ``realty'' (90.0\%) & ``interior design'' (0.0\%) \\
\midrule
\multicolumn{3}{@{}l}{\textit{Three audit poles at the retriever, drawn among the 498 of 600 whose explanation passes; windows around the strongest token (bold)}} \\
\textbf{L33 N12469 (neg.)} Standalone Chinese classifier token right after a demonstrative or numeral\newline \textit{pass / pass; 3 : 0} & {\cjkmono 这\hspace{0pt}座\hspace{0pt}山\hspace{0pt}很\hspace{0pt}高\hspace{0pt}，\hspace{0pt}山\hspace{0pt}上\hspace{0pt}有\hspace{0pt}一}\textbf{{\cjkmono 座}}{\cjkmono 古\hspace{0pt}老\hspace{0pt}的\hspace{0pt}寺\hspace{0pt}庙\hspace{0pt}，\hspace{0pt}那\hspace{0pt}条\hspace{0pt}小\hspace{0pt}路\hspace{0pt}通\hspace{0pt}向\hspace{0pt}山\hspace{0pt}顶\hspace{0pt}。}\newline \emph{This mountain is very high; on it stands an ancient temple, and that path leads to the summit. (Measure words: {\cjkmono 座} after {\cjkmono 这} and {\cjkmono 一}, {\cjkmono 条} after {\cjkmono 那}.)} (62.5\%) & {\cjkmono 山\hspace{0pt}很\hspace{0pt}高\hspace{0pt}，\hspace{0pt}山\hspace{0pt}上\hspace{0pt}有\hspace{0pt}古}\textbf{{\cjkmono 老\hspace{0pt}的}}{\cjkmono 寺\hspace{0pt}庙\hspace{0pt}，\hspace{0pt}小\hspace{0pt}路\hspace{0pt}通\hspace{0pt}向\hspace{0pt}山\hspace{0pt}顶\hspace{0pt}。}\newline \emph{The mountain is high; on it stands an ancient temple, and a path leads to the summit. (The same sentence without measure words.)} (4.6\%) \\
\textbf{L17 N15573 (neg.)} Tools/equipment for hands-on making, repair or cooking tasks\newline \textit{pass / pass; 5 : 0} & …Stepping Stone Project / Materials list: broken tile pieces, quick-setting cement, a plastic mold, grout. / \textbf{Tools}: (72.0\%) & …broken tile pieces, quick-setting cement, a plastic mold\textbf{,} grout. / The finished stone looks lovely in any garden… (7.5\%) \\
\textbf{L37 N7177 (neg.)} Slot before `tension'/`compression' in mechanics of materials and members\newline \textit{pass / pass; 5 : 2} & …stood for centuries because stone and brick are strong \textbf{in} compression. The shape of the arch ensures that every… (83.8\%) & …stood for centuries because stone and brick are strong \textbf{in} compression. The shape of the arch made the old bridge… (83.8\%) \\
\bottomrule
\end{tabularx}
\end{table}

Without the 6 touched poles of each stage (\cref{tab:fallback}), the audit sample's pass rates at the three stages are 87.5\% (520 of 594, the unlabeled pole counted as not passed), 83.8\% (498 of 594) and 83.0\% (493 of 594), against 87.7\%, 84.0\% and 83.0\% with them. We keep the 588 poles whose tested explanations and tests came from Claude at every stage, leaving out the 11 poles touched at some stage and the unlabeled Glimmer pole. On the remaining poles, the own-explanation contrasts are $-3.9$ points \ci{$-7.0$}{$-0.9$} (MetaEncoder $-$ Glimmer), $-0.9$ \ci{$-4.3$}{$+2.6$} (retriever $-$ MetaEncoder) and $-4.8$ \ci{$-7.6$}{$-1.9$} (retriever $-$ Glimmer). On all 600 they are $-3.7$, $-1.0$ and $-4.7$ (\cref{tab:census}). Without their touched units, the top neuron poles pass 94.0\% (421 of 448). No decision feature, at the output vector or at layer~38, and no output-vector feature of the main or matched set is touched. The two touched layer-38 features are among the 300 random ones, which pass 91.3\% without them as well (272 of 298).

\paragraph{Scorer checks} Before any tester text counts, we check the scorer for each side of an output-vector dictionary, the code that runs a text through the retriever and the dictionary. It re-scores calibration contexts drawn from the features' top contexts, and the 99th percentile of the absolute difference from the activations recorded for those contexts must be at most 2\% of the feature's maximum. The scorers of the main dictionary and of the matched features passed on both sides (\cref{app:checks}).

\paragraph{Statistics} The audit sample's depth thirds hold 98, 104 and 98 neurons (layers 0--16, 17--34 and 35--51, so the middle third has one more layer). Shares of audit poles carry 95\% intervals from 20{,}000 bootstrap resamples of neurons within depth thirds, keeping both poles of a neuron together. Contrasts between stages use the same resamples, so they are paired \citep{efron1993bootstrap}. A pole without an explanation counts as not passed. Other quantities carry bootstrap, exact Clopper--Pearson \citep{clopper1934use}, Wilson \citep{wilson1927probable}, Newcombe \citep{newcombe1998interval} or MOVER (method of variance estimates recovery) \citep{zou2008construction} intervals, as listed in \cref{tab:estimators}. McNemar tests \citep{mcnemar1947note} treat poles as independent and are reported only beside the clustered intervals. A difference whose interval includes zero is reported as unresolved, not as equality.

\begin{table}[H]
\centering
\small
\caption{\textbf{How each interval is computed.} All intervals are 95\%.}
\label{tab:estimators}
\begin{tabularx}{\textwidth}{@{}>{\raggedright\arraybackslash}p{4.7cm}>{\raggedright\arraybackslash}X@{}}
\toprule
Quantity & Method \\
\midrule
Audit-sample shares and stage contrasts (\cref{sec:census}; \cref{fig:census}; \cref{tab:census,tab:censusfull}) & 20{,}000 bootstrap resamples of neurons within depth thirds, both poles together; the same draws for every stage, so contrasts are paired; a pole without an explanation counts as not passed. McNemar tests use the discordant poles and treat poles as independent. \\
Threshold sweep and AUROC (\cref{sec:census}; \cref{tab:threshold}) & the audit-sample design above for the stages and their contrasts; for output-vector and layer-38 sets, features resampled within their set (neurons within depth thirds). \\
Output-vector pass rates by set and side (\cref{tab:siteq}) & bootstrap over features within each set (20{,}000 draws). \\
Decision minus matched features (\cref{fig:siteqfixed}) & query side, after the fixed and after each feature's own histories: the matched features' rates reweighted to the decision features' mix of test form and query-fire bin, bootstrap within cells (4{,}000 draws); the paired change from the fixed histories to each feature's own histories resamples features within cells, keeping each feature's two outcomes together. Item side: the same reweighting with MOVER (method of variance estimates recovery) intervals from exact limits; strong-example differences: resampling within cells. Per-cell estimates carry exact Clopper--Pearson intervals. \\
Category-only against real explanations (\cref{sec:siteq}; \cref{app:siteq}) & paired differences: Newcombe's interval for paired proportions, with exact McNemar tests; by query-fire bin: bootstrap over features. \\
Insertion and ablation (\cref{app:siteq}) & shares as ratios of sums over pairs with a positive gain; 10{,}000 bootstrap draws that resample users (all of a user's pairs). \\
Neurons against features at layer~38 (\cref{sec:siteq}; \cref{sec:r38}) & each set's rates: neuron poles resampled as units, features within their set; neurons minus features, reweighted to the neurons' density decades: MOVER intervals from exact limits for passes, resampling within decades for strong examples and AUROC. \\
Top neurons (\cref{sec:spread}; \cref{app:patching}) & pass share: Wilson interval; relatedness difference: bootstrap over poles; patching shares: medians over user--instruction pairs, with 10{,}000 bootstrap draws that resample users (all of a user's pairs). \\
Normal retrieval and its comparison with the shift (\cref{sec:history,sec:contrast}; \cref{fig:history,fig:contrast}; \cref{tab:history,tab:historycurve,tab:historyseeds}) & shares recovered as ratios of sums over held-out users, with 10{,}000 bootstrap draws that resample users. The precision gain for the user's later categories is pooled over the users whose history's move raises it (72 of the 100 at seed~42), because a fraction of a gain needs a positive gain; the other two measures are pooled over all 100. Units needed: the smallest $n$ of the grid that reaches the level, with its interval over the same draws. \\
Recovery curves of the shift (\cref{fig:lfl}; \cref{tab:lfl}) & shares as ratios of sums over held-out pairs (the precision gain over pairs with a positive gain), with 10{,}000 bootstrap draws that resample users; units needed as for normal retrieval. \\
Alignment of users' changes (\cref{sec:instruction}) & medians over user--instruction pairs; 10{,}000 bootstrap draws that resample users (all of a user's pairs). \\
Recall contrasts (\cref{fig:instruction}b) & each user's hits summed over the three seeds; 10{,}000 resamples of users, the same draws for every seed and variant. \\
\bottomrule
\end{tabularx}
\end{table}

\section{Models, retriever training and evaluation}
\label{app:retriever}

\paragraph{The three models} \Cref{tab:stages} lists what changes from stage to stage. All three stages share Muse Glimmer's text architecture: 52 layers, hidden size 6{,}656 and SwiGLU MLPs \citep{shazeer2020glu} with 19{,}968 neurons per layer, about 1.04M neurons in all \citep{glimmer2026card}. MetaEncoder keeps Glimmer's causal attention and reads a unit-norm vector at the last token \citep{cheng2026metaencoder}. Our retriever changes MetaEncoder only through low-rank adapters, and disabling them recovers MetaEncoder, so neuron $i$ of layer $\ell$ is the same unit at every stage by index. The neuron's weights differ between stages, however. The adapters (rank 128) sit on every attention and MLP projection, and they differ by position: a history adapter runs on history tokens and items, and an instruction adapter on the instruction and readout tokens (\cref{sec:retriever}). At the instruction and readout tokens, every neuron therefore runs with the instruction adapter's weights. At the readout, the instruction's top neurons (\cref{sec:spread}) are credited under the instruction adapter, with its weights and with activations from the recorded float32 run (\cref{eq:neuronvec} gives the terms included). At the retriever stage, the web-text audit and all other labeling on FineWeb run the history adapter on every token (the instruction adapter is loaded but is a bit-exact no-op there), so they audit the network that processes histories. Per neuron, the weight vectors under the two adapters have a median cosine of 0.9992 for the write direction $w$, and of 0.9988 and 0.9991 for the gate and up read directions, which compute $g$ and $v$. Such cosines say little about behavior, though: on the same text, a pole's activations under the two adapters correlate at a median of only 0.82 (\cref{sec:stages}, \cref{tab:actchange}). We measure each step as the median, over the attention and MLP projections, of the per-matrix relative change $\|\Delta W\|_F/\|W\|_F$. MetaEncoder's contrastive fine-tuning moved Glimmer's weights by 2.6\%, the history adapter moved MetaEncoder's by 3.3\%, and the instruction adapter differs from the history adapter by 4.3\%. Across these three changes, every matrix changed by between 1.8\% and 6.3\% (\cref{tab:weightchange}).

\begin{table}[H]
\centering
\small
\caption{\textbf{The three stages.} Facts about Glimmer and MetaEncoder are from their model card and paper, which describe MetaEncoder's training data only as query--candidate pairs.}
\label{tab:stages}
\begin{tabularx}{\textwidth}{@{}>{\raggedright\arraybackslash}p{1.45cm}>{\raggedright\arraybackslash}X>{\raggedright\arraybackslash}X>{\raggedright\arraybackslash}X@{}}
\toprule
& \textbf{Muse Glimmer 30B} & \textbf{MetaEncoder 30B} & \textbf{Retriever (ours)} \\
\midrule
Use & decoder-only language model; generates text token by token & bi-encoder: one network encodes a query or a candidate into one unit vector, read at the last token & one prefill of a user's history and the line ``\texttt{Next category:~c}''; the query vector is read at a readout token; no decoding \\
Attention & causal; local layers (window of 2{,}048 tokens) and global layers in a 3 : 1 ratio & causal, kept from Glimmer & causal, as MetaEncoder \\
Objective & next-token prediction; distillation and safety post-training & InfoNCE from query to candidate & InfoNCE on history vectors and steered queries, a hinge, a next-token term on the instruction \\
Data & multimodal pretraining, more than 100 languages & query--candidate pairs & OpenOneRec histories: Chinese captions, English instructions \\
\bottomrule
\end{tabularx}
\end{table}

\paragraph{Data} OpenOneRec's RecIF release \citep[Apache-2.0;][]{zhou2025openonerec} has 162{,}074 users (156{,}245 with ordered short-video histories) and a catalog of 12.66M items, most with Chinese captions. Each user comes with a target list, the release's list of the user's next interactions. A like, follow, forward or long view counts as a positive, unless the user marked the item as not interested. A long view is the release's own flag, and we apply no watch-time threshold. We split users by a salted hash: 90{,}000 for training the retriever, 45{,}000 for training dictionaries and 27{,}074 for evaluation. Users without short-video histories give no rows and are never evaluated. Claude Opus~5.5 mapped the captions of the 11.15M items that appear in histories or target lists onto a fixed vocabulary of 2{,}000 English interest categories, such as ``internet memes'', ``parenting'', ``association football'' and ``comedy''. It assigned at most 4 categories per item, 2.48 on average, and 1{,}799 of the categories occur on at least one item. On 2{,}000 captioned items drawn at random and mapped twice with the same prompt, in different batches, the two category sets agree with an F1 of 0.715, computed per item and averaged. Glimmer and MetaEncoder are released under Apache-2.0 (MetaEncoder behind an automatic access form), OpenOneRec's RecIF release under Apache-2.0 and FineWeb under ODC-By. The 2{,}000-category vocabulary (\cref{sec:retriever}), the most frequent entries of a non-public list of English interest categories, is not part of these releases. We do not release the vocabulary. MetaEncoder's sources describe its training data only as query--candidate pairs.

\begin{table}[H]
\centering
\footnotesize
\caption{\textbf{How far each change along the lineage moved the weights}: median per-matrix $\|\Delta W\|_F/\|W\|_F$, in \%, over the attention projections (query, key, value, output and output gate) and the MLP gate, up and down projections of all 52 layers (416 matrices per change), and the range over all matrices. Each row divides the change $\Delta W$ by the matrix $W$ before it. From Glimmer to MetaEncoder, $\Delta W$ is MetaEncoder's matrix minus Glimmer's, and $W$ is Glimmer's. From MetaEncoder to the retriever, $\Delta W$ is the history adapter's update, and $W$ is MetaEncoder's matrix. The last row compares the two adapters, each a separate rank-128 update of MetaEncoder: $\Delta W$ is the instruction adapter's update minus the history adapter's, and $W$ is MetaEncoder's matrix plus the history adapter's update.}
\label{tab:weightchange}
\setlength{\tabcolsep}{4pt}
\begin{tabular}{@{}lrrrrrrr@{}}
\toprule
& & & & \multicolumn{3}{c}{By depth third (layers)} & \\
\cmidrule(lr){5-7}
Step & All & Attention & MLP & 0--16 & 17--34 & 35--51 & Range \\
\midrule
Glimmer $\to$ MetaEncoder (full fine-tune) & 2.6 & 2.6 & 2.6 & 2.2 & 2.5 & 3.3 & 2.0--5.6 \\
MetaEncoder $\to$ retriever, history adapter & 3.3 & 3.1 & 3.5 & 3.0 & 3.5 & 3.4 & 1.8--5.6 \\
history adapter $\to$ instruction adapter & 4.3 & 4.2 & 4.4 & 4.1 & 4.3 & 4.6 & 2.9--6.3 \\
\bottomrule
\end{tabular}
\end{table}

\paragraph{Prompts and vectors} A query holds MetaEncoder's system prompt, a one-line task statement, up to 64 history items, an end-of-history token, the instruction line ``\texttt{Next category:~c}'' and a readout token (\cref{fig:prompt} shows a rendered example). The history items are the user's most recent captioned interactions, positive or not, oldest first, and everything up to the end-of-history token fits within 4{,}096 tokens. Most queries are longer than the 2{,}048-token window of the local attention layers (\cref{tab:stages}), so the readout attends directly to the oldest history tokens only in the 13 global layers. Each history item is a caption cut to at most 128 tokens, with the user's actions (possibly none) and the item's recency. The recency also counts the uncaptioned interactions removed from the history (\cref{fig:prompt}). The \emph{steered query} is the hidden state after the final normalization at the readout token, normalized to unit length. The \emph{history vector} is read the same way at the end-of-history token, and the \emph{empty-instruction query} at the readout token after the bare line ``\texttt{Next category:}''. An item is its caption, cut to at most 354 tokens, placed after the same system prompt and followed by an end token, where the item's vector is read. Items run through the same network as queries, with the history adapter, and every evaluated checkpoint re-encodes all 12{,}660{,}465 items. Scores are cosines.

\paragraph{Rows and catalog} The retrieval index holds all 12{,}660{,}465 items of the release's caption table, not only those in histories and target lists. Indexed items outside histories and target lists have no category, and precision always divides by 250, so they count as not matching. Of the 11{,}589{,}098 distinct items in histories and target lists, 436{,}110 (3.76\%) have no caption. They are removed from histories and are never targets, category anchors or scored positives. A \emph{row} is the history before one cutoff in a user's interactions, together with the positives after it. Rows of the training and dictionary splits come from cutoffs every 32 interactions of each user, and both splits draw their instructions by the training rule given under Losses and schedule. Each row holds up to the 64 most recent history items before its cutoff that fit into 4{,}096 tokens. The dictionary split keeps all 620{,}875 of its rows. The training split keeps a fixed subset of its rows, chosen by a hash of the row: the 1{,}000{,}448 rows we train on. Each evaluation user gets one cutoff at the end of their history, with the released target list as the future. A future positive already visible in the history is dropped from the training targets.

\begin{figure}[H]
\centering
\fbox{\begin{minipage}{0.96\textwidth}
\footnotesize\ttfamily\raggedright\XeTeXlinebreaklocale "zh"\XeTeXlinebreakskip=0pt plus 1pt
\textbf{\rmfamily Query} (\ours)\\[2pt]
\mbox{<|begin\_of\_text|>}\mbox{<|start|>}system\mbox{<|message|>}Represent the user's input.\\
Reasoning strength: high.\\
\# Valid recipients: "self", "user".\mbox{<|eot|>}\mbox{<|start|>}user\mbox{<|message|>}Given a viewer and their ordered interaction history, retrieve the next media item they will positively engage with. \{"viewer":\{\},"history":[\{"semantic":"{\cjkmono 这是一个关于公交车上发生的一起温馨且幽默的互动故事。}\ldots","actions":["like","long\_view"],"recency":33\},\\
\quad{\rmfamily\itshape \ldots\ 26 more entries, oldest first \ldots}\\
\{"semantic":"{\cjkmono 这是一个关于一位女性在室内环境中进行各种瑜伽动作的展示，强调了拉伸的重要性及其带来的舒适感。}\ldots","actions":["like"],"recency":1\}]\}\textbf{\mbox{<|eot|>}}Next category: comedy sketch\textbf{\mbox{<|topic\_query|>}}\\[5pt]
\textbf{\rmfamily Item} (a scored positive for this query)\\[2pt]
\mbox{<|begin\_of\_text|>}\mbox{<|start|>}system\mbox{<|message|>}Represent the user's input.\ \ldots\mbox{<|eot|>}\mbox{<|start|>}user\mbox{<|message|>}{\cjkmono 这是一个关于通过展示各种场景和人物动作，结合幽默文字描述来讲述一个充满戏剧性和搞笑元素的故事的视频。}\ldots\textbf{\mbox{<|eot|>}}
\end{minipage}}
\caption{\textbf{A rendered query and item} (an excerpt of one public OpenOneRec record; captions cut after their first sentence, with $\ldots$ marking cuts). The system message is MetaEncoder's own, and the task line and the history JSON are ours. Each history entry holds a caption cut to 128 tokens, the user's actions and the item's recency. Recency is the number of the user's impressions since the item, including uncaptioned ones that the history leaves out (1 = newest). The history vector is read at the bold \texttt{<|eot|>} after the history. The instruction follows it with no separator, and the steered query is read at the readout token \texttt{<|topic\_query|>}, our name for a reserved special token of the release tokenizer. An item is read at its \texttt{<|eot|>}. The caption sentences shown describe a warm, funny encounter on a bus, a woman demonstrating yoga moves indoors, and a dramatic, funny story told through scenes and humorous on-screen text.}
\label{fig:prompt}
\end{figure}

\paragraph{Losses and schedule} The history adapter (\cref{tab:train}) is LoRA \citep{hu2021lora} with rank 128 and $\alpha=256$ on every attention and MLP projection of all 52 layers. The instruction adapter has the same shape, is initialized as a copy of the history adapter, and runs only on the instruction and readout tokens. It reads the history's keys and values, and it never runs on items. Together the adapters have 1.68B trainable parameters. No embedding row is trained, so the readout token keeps its released embedding, and the instruction adapter's attention and MLP projections learn what is computed at that position. A row's positives are the next 10 positive interactions after its cutoff, without repeated items or captions (9.63 valid positives per row on average). The main loss is a multi-positive InfoNCE \citep{oord2018cpc} on the history vector, with temperature 0.03 and one term per positive. Negatives are in-batch only, drawn from the positives of the other rows in each global batch of 1{,}024 rows, with no hard negatives and no correction for how often an item is sampled. The instruction loss applies the same InfoNCE to the steered query, over the same candidates, toward the row's positives that carry the category $c$. A hinge penalizes a cosine below 0.7 between the history vector and the steered query. The history vector is detached in the hinge, so the hinge's gradient flows only through the steered query. Unlike MetaEncoder, the retriever also has a next-token loss (weight 0.3) on the instruction line, computed with the released output head frozen. Rows with an instruction predict its text and an end token placed after the category, which trains the probability of stopping after a category. Rows with the bare line predict ``\texttt{Next category:}''. No analysis decodes: evaluation uses only the query and item vectors. Every loss on the instruction line (the instruction loss, the hinge and the next-token term) reaches the history adapter through the history's keys and values. On that path its gradient is scaled by 0.05. Only the instruction loss reaches the items, also with its gradient scaled by 0.05. Half of the rows carry an instruction, with $c$ drawn from the future positives' categories, each with weight 3 if the history lacks it and 1 otherwise. We train one epoch of 1{,}000{,}448 rows (977 steps, AdamW, peak learning rate $6\times10^{-5}$) with three seeds (42, 43 and 44).

\begin{table}[t]
\centering
\small
\caption{\textbf{Retriever training configuration.}}
\label{tab:train}
\begin{tabularx}{\textwidth}{@{}l>{\raggedright\arraybackslash}X@{}}
\toprule
Base model & MetaEncoder 30B \\
History adapter & LoRA rank 128, $\alpha = 256$, no dropout, on attention q/k/v/o and output gate, MLP gate/up/down (416 modules) \\
Instruction adapter & same shape, initialized as a copy of the history adapter, on instruction and readout tokens; reads the history's keys and values, sending 0.05 of their gradient back to the history adapter; never runs on items \\
Item encoder & the query network with the history adapter; every evaluated checkpoint re-encodes all 12{,}660{,}465 items \\
Trainable parameters & 1{,}676{,}673{,}024 \\
History loss & multi-positive InfoNCE at the end-of-history token (one term per positive, the row's other positives masked), temperature 0.03, up to 10 positives; in-batch negatives only (at most 10{,}230 per query), no hard negatives, no sampling correction; other rows' candidates that duplicate a positive's item or text masked \\
Instruction loss & the same InfoNCE at the readout token (weight 1.0), toward the row's positives that carry $c$; item gradients scaled by 0.05 \\
Hinge & $\mathrm{relu}(0.7 - \cos(h_u, q_s))$ on rows with an instruction, weight 1.0, history vector $h_u$ detached \\
Next-token term & weight 0.3 on the instruction line's text and, after a category, an end token, with the released output head frozen (not in MetaEncoder's objective) \\
Optimizer & AdamW with $\beta=(0.9, 0.999)$, weight decay 0, gradient norm clipped to 1.0 per adapter \\
Schedule & peak $6\times10^{-5}$, 50 warmup steps, linear decay to 0 \\
Data & 1{,}000{,}448 rows (half with an instruction), one epoch, global batch 1{,}024 rows, 977 steps \\
Seeds & 42, 43, 44 (adapter initialization and data order); 42 designated primary before any result \\
Search & exact (brute force, fp16) over all 12{,}660{,}465 items; nothing excluded from the top 250 \\
\bottomrule
\end{tabularx}
\end{table}

\paragraph{Training} \Cref{tab:train} lists the configuration, and \cref{fig:prompt} shows a rendered query and item. In training, every candidate is encoded live at each step. For a query $q$ with positives $P$ and negatives $N$, the history loss is
\begin{equation*}
\ell(q) = -\frac{1}{|P|}\sum_{p \in P} \log \frac{e^{l_p}}{e^{l_p} + \sum_{n \in N} e^{l_n}}, \qquad l_x = \cos(q, x)/\tau,\ \tau = 0.03,
\end{equation*}
averaged over queries with at least one positive. Each term's denominator leaves out the row's other positives, which are not in $N$. Each query is scored against the positives of every row in its global batch: at most 10{,}240 candidates, and for seed 42 an average of 9{,}858 per query, the query's own positives included. Without its own positives, a query has up to 10{,}230 negatives. From the other rows' candidates, items or rendered texts that duplicate one of the query's positives are removed from that query's denominator. For the hinge check of \cref{sec:instruction}, \ours was also retrained without the hinge at seed 42, all else unchanged. All training runs used NVIDIA B200 GPUs; some analyses, where noted, ran on H100 GPUs.

\begin{table}[t]
\centering
\footnotesize
\caption{\textbf{The retriever against whole-catalog baselines} on oracle-category retrieval (recall@250 on the pre-specified evaluation; exact search over all items). Each seed scores the same positives. Recall and hits (in parentheses) are pooled over the three seeds, so rankings that do not depend on the retriever's seed (SASRec and MetaEncoder) count each hit three times. Relative changes are against the steered query's recall, with seed-paired 95\% intervals over users. The steered query, Rocchio and MetaEncoder use the oracle category $c$, and the history vector and SASRec do not. Rocchio adds the centroid of the items tagged $c$ to the history vector with weight 0.25, chosen on users who are never evaluation users. The centroid is their mean vector minus the mean of all items, scaled to unit length. SASRec is a sequential recommender on item ids, trained on the retriever's training users. MetaEncoder reads $c$ in the retriever's prompt, with no adapters; its row is one eager run shared by the three seeds (10 hits each) and has no paired interval.}
\label{tab:baselines}
\setlength{\tabcolsep}{5pt}
\begin{tabular}{@{}lrr@{}}
\toprule
Ranking & Recall@250 & Relative change \\
\midrule
Steered query & 3.64\% (205) & -- \\
History vector & 1.40\% (79) & −61.5\% [−72.8, −50.0] \\
History vector + centroid of $c$ (Rocchio) & 3.05\% (172) & −16.1\% [−29.8, −0.5] \\
SASRec on item ids & 1.70\% (96) & −53.2\% [−69.6, −32.4] \\
MetaEncoder, same prompt (no adapters) & 0.53\% (30) & -- \\
\bottomrule
\end{tabular}
\end{table}

\paragraph{Evaluation details} The task is \emph{oracle-category retrieval}. Each of 1{,}500 evaluation users gets an instruction for a category of one of their own future positives, so every ranking that uses $c$ has oracle information about the targets. These users are the first evaluation users, in a fixed hashed order, with at least two future positives that share a category. The category is drawn among those carried by at least two of the user's future positives, each with weight 3 if the history lacks it and 1 otherwise. The other future positives that carry the category are scored (the same 1{,}878 at each seed, over all users), but the earliest one (the anchor) never is. This \emph{pre-specified evaluation} was fixed in our study plan before any results. \emph{Recall@K} is the share of scored positives found among the top $K$ of all 12.66M items, pooled over users, and \emph{hits} count the positives found. Search is exact, and nothing is excluded from the top $K$. Scored positives are not filtered against the history: of the 1{,}878, 20 lie in the visible history window and 61 anywhere in the history. Pooled over seeds 42, 43 and 44, the retriever's recall@250 is 3.64\% (205 of 5{,}634 scored positives; 73, 69 and 63 hits). Paired comparisons use deterministic runs without compiled kernels (\emph{eager} runs), and so does this recall. A few checks use \emph{compiled} kernels, and the post-hoc sums of \cref{app:instruction} recompute the query vectors on H100 GPUs (\emph{re-embedding runs}). Kernel numerics move a few items across rank 250, so recall differs by at most two hits per seed between kinds of run (\cref{app:checks}), and every comparison pairs runs of the same kind. MetaEncoder, read with the same prompt and pooling, reaches 0.53\% (10 hits per seed). We did not train MetaEncoder, so one eager run of it counts for all three seeds. This comparison shows only that fine-tuning changed the model's behavior. \Cref{tab:baselines} compares the steered query with rankings that search the whole catalog: the history vector, the history vector plus the centroid of the items tagged $c$ (Rocchio), SASRec on item ids \citep{kang2018sasrec} and MetaEncoder. The instruction acts as a soft category filter: averaged over the evaluation users and the three seeds, 76\% of the items in a steered query's top 250 carry $c$, against 15\% for the history vector. Seed~42 is the primary seed for the interpretability analyses. Our study plan designated it three days before the first trained-model result, so it was not chosen for its results, though it later had the highest recall@250 of the three seeds. \Cref{app:history} repeats the neuron curves of the history's move at the other two seeds.

\section{Additional results}
\label{app:more}

The subsections follow the main text. \Cref{app:lineage} supports \cref{sec:census}, and \cref{app:history} covers decisions without an instruction (\cref{sec:history,sec:contrast}). \Cref{app:patching} covers the top neurons and activation patching (\cref{sec:spread}). The next three support \cref{sec:siteq}: the decision features, layer~38, and the dictionary's size and sparsity. The seventh covers the instruction as a vector (\cref{sec:instruction}), and the last collects the consistency checks of all three appendices (\cref{app:checks}).
\subsection{Neuron explanations along the lineage}
\label{app:lineage}

\paragraph{Pass rates} \Cref{tab:censusfull} gives every audit-sample measure by stage. Almost every explanation that does not pass ties: 73 tie and 0 lose at Glimmer, 96 and 0 at MetaEncoder, and 101 and 1 at the retriever. One Glimmer pole has no explanation and counts as not passed. No distant-concept text generated for a stage's own main explanation fired strongly at that stage.

\begin{table}[H]
\centering
\small
\caption{\textbf{Audit-sample measures by stage} (the same 600 poles at every stage; \%, 95\% bootstrap intervals over neurons within depth thirds). Unless noted, rows use each stage's own main explanations and pole maxima over 9.93B FineWeb token positions. Pass shares are out of 600 poles (explanations fixed: out of 1{,}799 pole-explanation pairs). Glimmer has 599 own explanations: the primary labeler refused one pole and the fallback model returned no answer, so that pole counts as not passed. ``Explanations fixed'': each pole's three explanations, one generated at each stage, scored at every stage. 0.1B: maxima recomputed over a random 0.1B-token document subsample (exact for all 600 poles; \cref{app:lineage}). \citet{cammarata2026clean} (a different model, labeler and corpus): 164 / 15 / 4 of the 183 tested neurons whose explanations describe their positive side (89.6\% passed), 76\% strong examples, 11\% strong near misses.}
\label{tab:censusfull}
\begin{tabular}{@{}lccc@{}}
\toprule
Measure & Glimmer & MetaEncoder & Retriever (ours) \\
\midrule
Own main explanations: passed / tied / lost & 526 / 73 / 0 & 504 / 96 / 0 & 498 / 101 / 1 \\
Passes, own explanations & 87.7 [84.8, 90.3] & 84.0 [80.7, 87.2] & 83.0 [79.5, 86.3] \\
Strong examples, own explanations & 62.3 [59.4, 65.2] & 58.3 [55.2, 61.4] & 57.6 [54.5, 60.7] \\
Strong near misses, own explanations & 3.6 [2.8, 4.4] & 3.1 [2.4, 3.9] & 3.4 [2.6, 4.2] \\
Passes, explanations fixed (1{,}799 pole-explanation pairs) & 84.5 [81.9, 87.0] & 84.2 [81.5, 86.7] & 82.2 [79.3, 84.8] \\
Passes, own explanations, 0.1B-token maxima & 90.7 [88.0, 93.2] & 88.3 [85.5, 91.0] & 88.2 [85.3, 90.8] \\
Strong examples, 0.1B-token maxima & 72.9 [70.1, 75.6] & 70.1 [67.1, 73.1] & 68.4 [65.3, 71.4] \\
Codex: passed / tied / lost & 470 / 130 / 0 & 470 / 129 / 1 & 458 / 140 / 2 \\
Codex: passes, own explanations & 78.3 [74.8, 81.7] & 78.3 [74.8, 81.7] & 76.3 [72.8, 79.7] \\
Either labeler's explanation passes & 90.8 [88.3, 93.2] & 90.3 [87.8, 92.7] & 90.5 [88.0, 92.8] \\
Both labelers' explanations pass & 75.2 [71.5, 78.7] & 72.0 [68.2, 75.8] & 68.8 [64.8, 72.7] \\
\bottomrule
\end{tabular}
\end{table}

\begin{table}[H]
\centering
\footnotesize
\caption{\textbf{Contrasts between stages in the audit sample} (the same 600 poles at every stage), percentage points with paired 95\% intervals; intervals that exclude zero are in bold. ``Own explanations'': each stage's main explanations; ``explanations held fixed'': all three stages' main explanations for each pole, scored at both stages; ``both'' and ``either'': the pole counts as passed if Claude's and Codex's own main explanations both pass, or if at least one does; ``0.1B'': maxima over a 0.1B-token random subsample instead of the full 9.93B tokens.}
\label{tab:census}
\begin{tabular}{@{}lrrr@{}}
\toprule
Measure & MetaEncoder $-$ Glimmer & Retriever $-$ MetaEncoder & Retriever $-$ Glimmer \\
\midrule
Passes, own explanations (Claude) & \textbf{−3.7 [−6.7, −0.7]} & −1.0 [−4.3, +2.5] & \textbf{−4.7 [−7.5, −1.8]} \\
Passes, explanations held fixed (Claude) & −0.4 [−1.4, +0.7] & \textbf{−2.0 [−3.4, −0.7]} & \textbf{−2.4 [−3.8, −1.1]} \\
Passes, own explanations (Codex) & 0.0 [−3.3, +3.3] & −2.0 [−5.7, +1.7] & −2.0 [−5.7, +1.7] \\
Passes, both labelers' explanations & −3.2 [−6.7, +0.3] & −3.2 [−7.0, +0.7] & \textbf{−6.3 [−10.2, −2.5]} \\
Passes, either labeler's explanation & −0.5 [−2.8, +2.0] & +0.2 [−2.2, +2.7] & −0.3 [−2.7, +2.2] \\
Passes, own explanations, 0.1B corpus (Claude) & −2.3 [−5.3, +0.5] & −0.2 [−3.0, +2.7] & −2.5 [−5.0, +0.0] \\
Strong examples, own explanations (Claude) & \textbf{−4.0 [−6.1, −1.8]} & −0.8 [−3.1, +1.5] & \textbf{−4.7 [−6.8, −2.7]} \\
\bottomrule
\end{tabular}
\end{table}

\paragraph{Contrasts} \Cref{tab:census} lists the paired contrasts. We call the step from Glimmer to MetaEncoder contrastive training and the step from MetaEncoder to the retriever our fine-tuning. With each stage's own explanations, retriever minus Glimmer is $-4.7$ points \ci{$-7.5$}{$-1.8$}. Contrastive training lowers the pass rate ($-3.7$ \ci{$-6.7$}{$-0.7$}). For our fine-tuning, the contrast's interval includes zero ($-1.0$ \ci{$-4.3$}{$+2.5$}): 42 poles passed only at the retriever and 48 only at MetaEncoder. With the explanations held fixed (each pole's three explanations, one per stage, scored at both stages of a contrast), the drop comes from our fine-tuning instead: $-2.0$ \ci{$-3.4$}{$-0.7$} for our fine-tuning, against $-0.4$ \ci{$-1.4$}{$+0.7$} for contrastive training. The AUROC contrasts agree with the basic rule on which intervals exclude zero, except on retriever minus Glimmer with own explanations, whose interval includes zero ($-0.008$ \ci{$-0.018$}{$+0.002$}; \cref{tab:threshold}). With explanations held fixed, that contrast's AUROC change is $-0.006$ \ci{$-0.009$}{$-0.003$}, which excludes zero. The AUROC with which an explanation's examples outscore its near misses averages 0.938, 0.922 and 0.930 at the three stages (median 1.00 at each). Its contrast for our fine-tuning is $+0.008$ \ci{$-0.003$}{$+0.019$} with own explanations and $-0.004$ \ci{$-0.007$}{$-0.002$} with the explanations held fixed. With the threshold for a strong text moved to 20\% or 50\%, the interval of the own-explanation contrast for our fine-tuning still includes zero (\cref{tab:threshold}). Examples are strong less often than in the original study: 62.3\%, 58.3\% and 57.6\% at the three stages, against 76\%.

\begin{table}[H]
\centering
\footnotesize
\caption{\textbf{Threshold sweep and a threshold-free score for the audit sample} (own explanations or explanations held fixed; pole maxima; GL, ME and RT: Glimmer, MetaEncoder and the retriever). Passes: share of the 600 poles (explanations held fixed: of the 1{,}799 pole-explanation pairs) whose explanation passes the basic rule when a response counts as strong at 20\%, 30\% (the test's threshold) or 50\% of the maximum, \%. AUROC: the probability that a random example's response exceeds a random near miss's, over each explanation's 25 pairs (ties count half), averaged over poles; it does not depend on any threshold or maximum. Anatomy, at 30\% with own explanations: the poles with no strong near miss, out of each stage's explained poles, and the passes that rest on exactly one strong example, out of each stage's passes. Contrasts in points (AUROC: in AUROC units) with paired 95\% intervals; intervals that exclude zero are in bold.}
\label{tab:threshold}
\scriptsize
\setlength{\tabcolsep}{3pt}
\begin{tabular}{@{}lrrrrrr@{}}
\toprule
& GL & ME & RT & ME $-$ GL & RT $-$ ME & RT $-$ GL \\
\midrule
\multicolumn{7}{@{}l}{\textit{Own explanations}} \\
\quad basic rule, strong at 20\% & 91.5 & 90.3 & 89.2 & −1.2 [−3.8, +1.5] & −1.2 [−3.7, +1.3] & −2.3 [−4.7, +0.0] \\
\quad basic rule, strong at 30\% & 87.7 & 84.0 & 83.0 & \textbf{−3.7 [−6.7, −0.7]} & −1.0 [−4.3, +2.5] & \textbf{−4.7 [−7.5, −1.8]} \\
\quad basic rule, strong at 50\% & 66.3 & 59.8 & 61.3 & \textbf{−6.5 [−10.5, −2.3]} & +1.5 [−2.5, +5.3] & \textbf{−5.0 [−8.8, −1.2]} \\
\quad AUROC & 0.938 & 0.922 & 0.930 & \textbf{−0.016 [−0.027, −0.005]} & +0.008 [−0.003, +0.019] & −0.008 [−0.018, +0.002] \\
\multicolumn{7}{@{}l}{\textit{Explanations held fixed}} \\
\quad basic rule, strong at 20\% & 89.7 & 90.4 & 89.5 & +0.7 [−0.1, +1.6] & −0.8 [−1.7, +0.1] & −0.1 [−1.1, +0.9] \\
\quad basic rule, strong at 30\% & 84.5 & 84.2 & 82.2 & −0.4 [−1.4, +0.7] & \textbf{−2.0 [−3.4, −0.7]} & \textbf{−2.4 [−3.8, −1.1]} \\
\quad basic rule, strong at 50\% & 63.1 & 60.9 & 58.2 & \textbf{−2.2 [−3.7, −0.8]} & \textbf{−2.7 [−4.2, −1.2]} & \textbf{−4.9 [−6.7, −3.2]} \\
\quad AUROC & 0.932 & 0.930 & 0.926 & −0.001 [−0.004, +0.001] & \textbf{−0.004 [−0.007, −0.002]} & \textbf{−0.006 [−0.009, −0.003]} \\
\multicolumn{7}{@{}l}{\textit{Anatomy at 30\%, own explanations}} \\
\quad no strong near miss & 518/599 & 533/600 & 525/600 & & & \\
\quad passes on one strong example & 65/526 & 62/504 & 69/498 & & & \\
\bottomrule
\end{tabular}
\end{table}

\paragraph{The strict rule} \Cref{tab:strictaudit} compares the two rules on the audit sample. The strict rule passes fewer poles at every stage, with a similar small decline along the lineage: with each stage's own explanations, the drop from Glimmer to the retriever is 4.7 points under both rules.

\begin{table}[H]
\centering
\footnotesize
\caption{\textbf{The basic rule and the strict rule on the audit sample.} The strict rule also requires the tester's blind maximum to reach 50\% of the unit's maximum (\cref{sec:protocol}). Pass rates (\%) and contrasts (points), with 95\% bootstrap intervals over neurons within depth thirds; ``held fixed'' scores each pole's explanations from all three stages at both stages.}
\label{tab:strictaudit}
\setlength{\tabcolsep}{5pt}
\begin{tabular}{@{}lrr@{}}
\toprule
& Basic rule & Strict rule \\
\midrule
\multicolumn{3}{@{}l}{\emph{Audit sample (600 poles); rates use each stage's own explanations}} \\
\quad Glimmer & 87.7 [84.8, 90.3] & 59.7 [55.7, 63.7] \\
\quad MetaEncoder & 84.0 [80.7, 87.2] & 56.7 [52.5, 60.8] \\
\quad Retriever (ours) & 83.0 [79.5, 86.3] & 55.0 [50.8, 59.2] \\
\quad Retriever $-$ MetaEncoder, own & −1.0 [−4.3, +2.5] & −1.7 [−5.3, +2.0] \\
\quad Retriever $-$ MetaEncoder, held fixed & −2.0 [−3.4, −0.7] & −3.7 [−5.1, −2.3] \\
\quad Retriever $-$ Glimmer, own & −4.7 [−7.5, −1.8] & −4.7 [−8.7, −0.7] \\
\quad Retriever $-$ Glimmer, held fixed & −2.4 [−3.8, −1.1] & −5.9 [−7.6, −4.3] \\
\bottomrule
\end{tabular}
\end{table}

\paragraph{Borrowed explanations} To see how often a wrong explanation passes, we gave each pole the tester texts generated for another pole's explanation, keeping the pole's own maximum and the pass rule. No new texts were needed, because the scorer had recorded every audit neuron on every tester text. A random other explanation from the same depth third (never from the same neuron) passes for 1 of 599 labeled poles at Glimmer (0.17\% \ci{0.03}{0.94}), 1 of 600 at MetaEncoder (0.17\% \ci{0.03}{0.94}) and none of 600 at the retriever (0\% \ci{0}{0.64}). The poles' own explanations pass 526, 504 and 498 times. The most similar other explanation, by the cosine of Qwen3-Embedding-4B embeddings \citep{zhang2025qwen3embedding} (median 0.77), passes for 3.8\% \ci{2.6}{5.7}, 3.2\% \ci{2.0}{4.9} and 3.7\% \ci{2.4}{5.5}, mostly where two neurons were labeled with the same job, such as base64 strings or machine-spun web copy. A wrong explanation rarely loses either: its texts seldom reach 30\% of the pole's maximum, so 596 to 598 random swaps per stage tie with no strong example or near miss, and 1 or 2 lose. That real explanations almost never lose thus says little: the test's evidence is the pass. Under the strict rule, explanations borrowed at random pass for no pole, and the most similar ones for 0.17--0.67\% of poles.

\begin{figure}[H]
\centering
\includegraphics{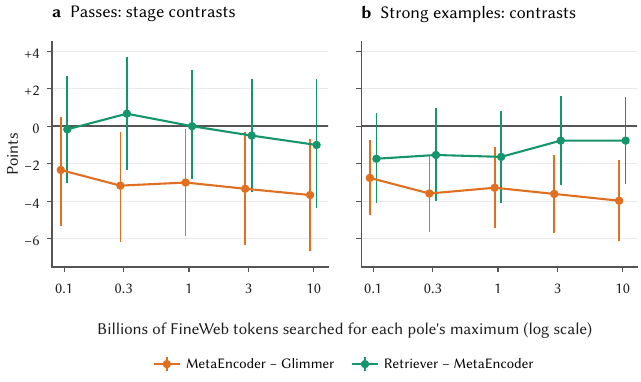}
\caption{\textbf{Stage contrasts against corpus size.} Paired stage differences in passes (\textbf{a}) and in strong examples (\textbf{b}), Claude's own explanations, in percentage points, when each pole's maximum is taken over nested random-document subsamples of the corpus, with explanations and tester texts unchanged; the rightmost points use the full 9.93B tokens. Bars: paired 95\% bootstrap intervals over neurons within depth thirds.}
\label{fig:corpus}
\end{figure}

\paragraph{Untrained controls} The untrained controls of \cref{tab:strict} use the audit's depth thirds, with 34, 33 and 33 neurons (not in proportion to the layer counts), and the audit's full protocol. Their maxima come from the random-document 0.1B-token subsample behind the 0.1B rows of \cref{tab:censusfull}, the smallest subsample in \cref{fig:corpus}. The randomly initialized copy redraws every linear and embedding weight from a normal distribution with mean 0 and standard deviation 0.02 and sets every norm weight to 1, as the model's own initializer does. The shuffled copy permutes the entries of each weight matrix and keeps the norms. In bf16, an untrained network amplifies rounding differences, so its activations depend on batch shape (a median relative change in activation of 10.0\% between two batch sizes, against 0.42\% for the trained model). All three networks therefore recorded activations and scored texts with fp32 weights and compute. Under the basic rule, the trained model's pass rate exceeds the two untrained copies' by $+57.5$ points \ci{$+49.6$}{$+64.1$} and $+64.0$ \ci{$+55.6$}{$+70.7$} (paired differences). The untrained passes are thin. Of the 62 and 49 passes in the two untrained copies, 42 and 38 have a single strong example and no strong near miss, far more than in the audit (\cref{app:protocol}). The untrained copies' blind maxima also reach a median of only 0.20 and 0.16 of the maximum, against 0.65 in the trained model.

\paragraph{Run-to-run variation} The intervals above resample neurons (within depth thirds, keeping both poles of a neuron together), not labeling runs. Two fresh runs of the whole protocol on 200 random audit poles agree on the outcome for 93.0\% of poles at MetaEncoder and 88.5\% at the retriever. Their pass rates differ by $+4.0$ points \ci{$+0.3$}{$+8.0$} at MetaEncoder (87.5\% and 83.5\%) and by $+0.5$ \ci{$-4.3$}{$+5.3$} at the retriever (81.0\% and 80.5\%). On the same poles, the audit's own run passes 82.0\% at MetaEncoder and 80.0\% at the retriever. So at this size two fresh runs differ in pass rate by 0.5--4.0 points and agree on 89--93\% of outcomes. On these poles the retriever $-$ MetaEncoder contrast is negative in all three runs, but its size varies ($-6.5$, $-3.0$ and $-2.0$ points), so we report its direction with that spread. Three negative runs on one 200-pole subset, one of them the audit itself, suggest a direction without establishing it (a one-sided sign test gives $p=1/8$). The audit's $-1.0$ \ci{$-4.3$}{$+2.5$} on the full sample comes from one run, and its interval does not include run-to-run variation. Under the strict rule, the two fresh runs pass 126 and 115 of the 200 poles at MetaEncoder and 108 and 104 at the retriever (on the same 200 poles, the audit's run passes 113 at MetaEncoder and 107 at the retriever). Their pass rates differ by $+5.5$ points \ci{$-2.0$}{$+13.0$} and $+2.0$ \ci{$-5.5$}{$+9.5$}, and they agree on 141 and 144 poles. The retriever $-$ MetaEncoder contrast is $-9.0$ \ci{$-15.5$}{$-2.5$}, $-5.5$ \ci{$-13.0$}{$+2.0$} and $-3.0$ \ci{$-9.5$}{$+3.5$} in the three runs.

\paragraph{The neurons' activity changed} Stable pass rates do not mean that our fine-tuning left the neurons alone. On one fixed FineWeb sample (1{,}048{,}762 positions in 1{,}578 documents), a pole's activations in layers 0--16 barely move at either step (median correlation 0.988 between consecutive stages, with 58 of its 64 strongest positions kept). Deeper poles change. From MetaEncoder to the retriever, poles in layers 17--34 have a median correlation of 0.828 and keep a median 36 of their 64 strongest positions; poles in layers 35--51 have a median correlation of 0.806 and keep a median 32.5 of 64. Both keep only about half. Contrastive training gives 0.911 and 0.884, with 43 and 40 kept (\cref{tab:actchange}). When the instruction adapter replaces the history adapter, poles in layers 17--34 and 35--51 keep a median 31 and 28 of 64. So the neurons' activity changed, but across the three audited stages, read through the history adapter, their explanations still pass at nearly the same rate.

\begin{table}[H]
\centering
\footnotesize
\caption{\textbf{How far each training step moved the audit poles' activations}, on one fixed FineWeb sample of 1{,}048{,}762 positions (1{,}578 documents, inside the 0.1B-token sample), as medians over poles by depth third. Pole correlation: Pearson $r$ over all positions of the pole's sign-adjusted activation, zero outside its regime; strongest positions kept: how many of the pole's 64 strongest positions both networks share; maximum ratio: the pole's largest activation in the later network over the earlier one. The last step runs the instruction adapter instead of the history adapter on every token of the same text.}
\label{tab:actchange}
\setlength{\tabcolsep}{4pt}
\begin{tabular}{@{}llrrrr@{}}
\toprule
& & \multicolumn{3}{c}{By depth third (layers)} & \\
\cmidrule(lr){3-5}
Step & Measure & 0--16 & 17--34 & 35--51 & All \\
\midrule
Glimmer $\to$ MetaEncoder & pole correlation & 0.988 & 0.911 & 0.884 & 0.924 \\
 & strongest 64 positions kept & 58 & 43 & 40 & 46 \\
 & maximum ratio & 1.006 & 0.984 & 0.942 & 0.983 \\
\addlinespace
MetaEncoder $\to$ retriever, history adapter & pole correlation & 0.988 & 0.828 & 0.806 & 0.854 \\
 & strongest 64 positions kept & 58 & 36 & 32.5 & 39 \\
 & maximum ratio & 1.010 & 1.008 & 1.057 & 1.019 \\
\addlinespace
history adapter $\to$ instruction adapter, same text & pole correlation & 0.982 & 0.790 & 0.758 & 0.816 \\
 & strongest 64 positions kept & 56 & 31 & 28 & 34.5 \\
 & maximum ratio & 0.984 & 0.926 & 0.851 & 0.943 \\
\bottomrule
\end{tabular}
\end{table}

\paragraph{A second labeler} Codex's own main explanations pass less often than Claude's at every stage: 78.3\%, 78.3\% and 76.3\%. Paired by pole, Codex minus Claude is $-9.3$ points \ci{$-12.3$}{$-6.5$} at Glimmer, $-5.7$ \ci{$-9.2$}{$-2.2$} at MetaEncoder and $-6.7$ \ci{$-10.5$}{$-2.8$} at the retriever. Codex's examples fire strongly 48.8\%, 49.4\% and 49.1\% of the time at the three stages. With Codex's explanations, the contrast for our fine-tuning is $-2.0$ \ci{$-5.7$}{$+1.7$}, and the drop at contrastive training does not reproduce ($0.0$ points \ci{$-3.3$}{$+3.3$}). Otherwise, the two labelers' contrasts do not differ detectably. An explanation from either labeler passes for 90.3--90.8\% of poles at every stage.

\paragraph{Crossing labeler and tester} In the Codex arm one model family both labels and tests, so on the 200 poles of the repeat runs we crossed the two roles and scored all four combinations of labeler and tester with the same scorer (Claude's explanations are the first fresh run's). At the retriever, Claude's tester passes 81.0\% of Claude's explanations and 82.0\% of Codex's. Codex's tester passes 74.0\% of Claude's explanations and 73.5\% of its own family's. Claude's explanations minus Codex's is thus $-1.0$ points \ci{$-6.3$}{$+4.3$} under Claude's tester and $+0.5$ \ci{$-6.6$}{$+7.6$} under Codex's, and neither interval excludes zero. Codex's tester is stricter on both families' explanations alike: Claude's tester minus Codex's is $+7.0$ \ci{$+2.1$}{$+12.0$} for Claude's explanations and $+8.5$ \ci{$+2.2$}{$+14.8$} for Codex's. At MetaEncoder, each tester favors its own family's explanations. Under Claude's tester, Claude's explanations pass 87.5\% against 82.5\% for Codex's ($+5.0$ \ci{$+0.9$}{$+9.4$}). Under Codex's tester, Codex's explanations pass 82.0\% against 71.5\% for Claude's ($+10.5$ \ci{$+3.9$}{$+17.1$}). At the retriever, then, neither tester shows a detectable preference for its own family's explanations, but at MetaEncoder a tester prefers its own family's explanations, by about 5 points for Claude and 10 for Codex. On the full audit sample, the share that passes under both end-to-end protocols (each labeler's explanations tested by its own model family) drops the most along the lineage, from 75.2\% to 68.8\% ($-6.3$ points \ci{$-10.2$}{$-2.5$}). In contrast, at least one of the two explanations passes for about 90\% of poles at every stage. So passing under both protocols becomes rarer along the lineage, while some explanation still passes.

\paragraph{Corpus size} The 30\% rule is relative to each pole's maximum, which grows with the corpus. Taking maxima over nested random-document subsamples raises every stage's pass rate, to 90.7\%, 88.3\% and 88.2\% at 0.1B tokens, while the paired contrasts change little (\cref{fig:corpus}). The contrast for our fine-tuning, for example, moves by $+0.8$ points \ci{$-2.0$}{$+3.7$}, from $-1.0$ at 9.93B tokens to $-0.2$ at 0.1B (\cref{tab:census}). At 0.1B tokens, strong examples rise to 72.9\%, 70.1\% and 68.4\% and strong near misses to 7.6\%, 6.8\% and 6.9\% at the three stages. This subsample matches the original study's neuron gallery, which shows examples from a saved 100M-token corpus. The explanations, however, came from contexts chosen with full-corpus maxima, and the tester texts were not regenerated, so this measures how the rule responds to a smaller maximum, not what an audit on a smaller corpus would find. Maxima at 0.1B and 0.3B tokens come from recording the activations again and are exact. At 1B and 3B tokens, a pole's subsample maximum is exact when one of its 64 stored top contexts falls inside the subsample. At 1B, 2 or 3 poles per stage have no such context, so their maxima are known only within bounds. Pass rates and the stage contrasts of \cref{fig:corpus} are the same at both bounds.

\subsection{Decisions without an instruction}
\label{app:history}

\paragraph{The history vector} \Cref{sec:history} studies the history vector $h_u$, read at the end-of-history token, because the history loss trains it directly and it is the instruction-free vector of the history-plus-category sum (\cref{app:instruction}). We also checked the empty-instruction query $q_e$ as a second instruction-free vector, with its move defined in the same way, as the user's vector minus the selection users' mean. No loss trains the readout after the bare line to retrieve (the instruction loss applies only to rows with a category), and its move mixes in features that respond to the form of the instruction line. Across the users' top-five lists for the empty-instruction query's moves, 31 distinct features already had labels, and 9 of them name the form of the instruction line. In the history vector's top-five lists, 5 features already had labels, and none of them does. The empty-instruction query's move also takes more units. Pooled over the 80 users whose move raises precision, its shared ranking needs 5{,}000 neurons or 100 features to recover half of that gain, and 50{,}000 neurons or 500 features to recover 80\%. Otherwise it tells the same story, except that its shared ranking of features does not beat random features on precision at $n=10$.

\paragraph{Users, moves and units} The 200 attribution users are split as in \cref{fig:lfl} (seed 20261030) into 100 selection and 100 held-out users. The mean $\bar h$ averages the selection users' vectors and is not renormalized. A selection user's own credits use the mean of the other 99. A held-out user's move is $h_u-\bar h$, and $d_u$ follows the rule for $d$, from the top 250 of $\bar h$ to the top 250 of $h_u$. A neuron's vector is its term in the decomposition of \cref{sec:recovery}, as in \cref{sec:spread}, computed for all 1{,}038{,}336 neurons at the token where the vector is read. It is the neuron's write there plus its share of what one attention head carries there, with norms, attention patterns and attention output gates frozen at their values in the user's run. A neuron's move vector is its vector for the user minus its mean over the selection users, and its credit is the move vector's projection on $d_u$. A feature's move vector is $(z_f(h_u)-z_f(\bar h))\,W_f$ in the output-vector dictionary's units, with the reconstruction error left out. A history vector's move changes a median of 111 features (10th--90th percentile 107--115). Half of its summed absolute credit sits on a median of 5 of them, and 80\% on 17. An instruction's shift changes a median of 92 features. Half of its summed absolute credit sits on a median of 4 of them, and 80\% on a median of 12. For neurons, half of a move's summed absolute credit takes a median of about 132{,}000 of them.

\begin{table}[H]
\centering
\scriptsize
\caption{\textbf{Units needed without an instruction} (100 held-out users, seed 42). A history's \emph{move} is the user's history vector minus the mean of the 100 selection users' history vectors. Each neuron's move vector is its change in what it writes to the vector, directly and through one attention head, with norms, attention patterns and attention output gates frozen; each feature's is its code change times its decoder direction (TopK, 106{,}496 latents). Units are ranked in one of three ways. The \emph{shared ranking}, one for every user, orders them by credit along $d_u$ summed over the selection users. The \emph{per-user ranking} (in-sample) uses the user's own credits. Random rankings draw neurons from all 1{,}038{,}336 and features among the user's own changed ones, each draw rescaled to the norm of the shared ranking's sum. The top $n$ are added to the mean. Cells give the smallest $n$ of the grid that recovers 50\% / 80\% of each measure: the gain in precision for the user's later categories, the score change along $d_u$, or the user's own top 250. Precision is pooled over the users whose move raises it, because a fraction of a gain needs a positive gain. Intervals for the shared rankings come from 10{,}000 bootstrap resamples of users. n.r.: not reached at any $n$ (features up to 1{,}000, beyond every changed feature). Mixed rankings: per-category instruction rankings for all 2{,}000 categories, built like those of \cref{fig:lfl} over the same 4 selection users, mixed over each user's history categories (history) or over the categories of the user's future positives (future; the future-weighted rankings). Bottom rows: the share recovered by all neurons together and by the top 99 principal directions of the selection users' moves, a basis without units. For the instruction's shift, the categories' shared rankings need 50 [50, 100] / 200 [200, 500] neurons and 5 [5, 5] / 10 [10, 10] features (\cref{tab:lfl}).}
\label{tab:history}
\setlength{\tabcolsep}{2.2pt}
\begin{tabular}{@{}lrrr@{}}
\toprule
& precision & score along $d_u$ & top 250 \\
\midrule
Neurons, shared ranking & 200 / 5,000 & 10,000 / 50,000 & n.r. / n.r. \\
\quad\emph{interval} & {\tiny [100, 500] / [500, 10,000]} & {\tiny [10,000, 10,000] / [50,000, 100,000]} & {\tiny } \\
Neurons, per-user ranking (in-sample) & 10 / 50 & 200 / 1,000 & n.r. / n.r. \\
Random neurons & 200,000 / all & 500,000 / 500,000 & n.r. / n.r. \\
Features, shared ranking & 10 / 100 & 200 / n.r. & n.r. / n.r. \\
\quad\emph{interval} & {\tiny [10, 50] / [50, 200]} & {\tiny [100, 200] / --} & {\tiny } \\
Features, per-user ranking (in-sample) & 1 / 2 & 5 / 10 & 50 / n.r. \\
Random changed features & 20 / 100 & 100 / n.r. & 200 / n.r. \\
\addlinespace
Neurons, mixed rankings (history) & 1,000 / 100,000 & 200,000 / 500,000 & n.r. / n.r. \\
Neurons, mixed rankings (future) & 500 / 5,000 & 500,000 / n.r. & n.r. / n.r. \\
Features, mixed rankings (history) & n.r. / n.r. & n.r. / n.r. & n.r. / n.r. \\
Features, mixed rankings (future) & n.r. / n.r. & n.r. / n.r. & n.r. / n.r. \\
\addlinespace
All neurons together, \% & 87.3 & 72.9 & 45.1 \\
Top 99 principal directions, \% & 93.4 & 56.7 & 15.8 \\
\bottomrule
\end{tabular}
\end{table}

\begin{table}[H]
\centering
\scriptsize
\caption{\textbf{Recovery curves without an instruction} (100 held-out users, seed 42; rankings and units as in \cref{tab:history}). Each cell is the share, in \%, of the move's gain in precision (over the 72 users with a positive gain, because a fraction of a gain needs a positive gain), of its score change along $d_u$, or of the user's own top 250 that the top $n$ units recover, as a ratio of sums over users, with 95\% intervals from 10{,}000 bootstrap resamples of users for the shared rankings. Features stop at $n=1{,}000$, beyond every feature that a move changes (a median of 111).}
\label{tab:historycurve}
\setlength{\tabcolsep}{3pt}
\begin{tabular}{@{}rrrrrrr@{}}
\toprule
& \multicolumn{3}{c}{Neurons} & \multicolumn{3}{c}{Features} \\
\cmidrule(lr){2-4}\cmidrule(l){5-7}
$n$ & shared & per-user & random & shared & per-user & random \\
\midrule
\multicolumn{7}{@{}l}{\emph{Precision}} \\
1 & 0.5 [−0.1, 1.1] & 11.2 & 0.2 & 4.8 [2.5, 7.5] & 75.3 & 1.3 \\
10 & 17.7 [7.9, 28.8] & 55.2 & 0.2 & 50.2 [35.6, 67.6] & 103.9 & 38.7 \\
50 & 27.7 [17.0, 39.5] & 82.0 & 0.8 & 76.2 [61.1, 93.3] & 106.5 & 66.5 \\
200 & 51.4 [37.7, 67.0] & 93.1 & 2.2 & 99.1 [84.8, 114.6] & 103.2 & 95.2 \\
1,000 & 75.1 [61.0, 90.8] & 98.2 & 2.8 & 96.5 [84.2, 108.9] & 103.2 & 98.8 \\
5,000 & 88.9 [74.9, 104.2] & 103.1 & 6.5 & -- & -- & -- \\
20,000 & 101.9 [89.6, 115.6] & 104.8 & 14.1 & -- & -- & -- \\
100,000 & 108.6 [96.5, 122.3] & 105.5 & 47.7 & -- & -- & -- \\
all & 87.3 [81.2, 93.1] & 87.3 & 87.3 & -- & -- & -- \\
\addlinespace
\multicolumn{7}{@{}l}{\emph{Score along $d_u$}} \\
1 & 0.4 [0.1, 0.7] & 7.1 & 0.0 & 1.9 [1.2, 2.7] & 28.1 & 0.6 \\
10 & 3.8 [2.6, 5.3] & 23.0 & 0.1 & 15.9 [13.0, 19.0] & 81.7 & 9.7 \\
50 & 8.0 [6.4, 9.7] & 36.7 & −0.1 & 38.4 [34.2, 42.7] & 107.1 & 38.1 \\
200 & 15.3 [13.3, 17.5] & 52.6 & 0.1 & 59.4 [54.8, 63.9] & 98.2 & 68.2 \\
1,000 & 28.6 [26.1, 31.1] & 84.3 & 0.6 & 72.2 [67.6, 76.7] & 98.2 & 79.8 \\
5,000 & 44.9 [42.3, 47.5] & 156.5 & 4.3 & -- & -- & -- \\
20,000 & 64.5 [61.5, 67.5] & 302.0 & 8.9 & -- & -- & -- \\
100,000 & 103.6 [99.0, 108.4] & 661.6 & 28.8 & -- & -- & -- \\
all & 72.9 [71.4, 74.4] & 72.9 & 72.9 & -- & -- & -- \\
\addlinespace
\multicolumn{7}{@{}l}{\emph{Overlap with the user's top 250}} \\
1 & 0.0 [0.0, 0.0] & 0.0 & 0.0 & 0.0 [0.0, 0.0] & 4.6 & 0.0 \\
10 & 0.2 [0.0, 0.5] & 2.3 & 0.0 & 0.6 [0.2, 1.2] & 35.4 & 1.5 \\
50 & 0.4 [0.1, 0.9] & 7.9 & 0.0 & 6.4 [4.5, 8.5] & 52.7 & 9.6 \\
200 & 1.3 [0.6, 2.1] & 17.0 & 0.0 & 18.8 [15.4, 22.1] & 59.9 & 55.8 \\
1,000 & 4.5 [3.0, 6.1] & 30.0 & 0.0 & 29.8 [25.6, 34.0] & 59.9 & 58.4 \\
5,000 & 13.7 [11.2, 16.5] & 35.0 & 0.1 & -- & -- & -- \\
20,000 & 25.2 [22.0, 28.5] & 32.5 & 0.2 & -- & -- & -- \\
100,000 & 27.8 [24.6, 31.1] & 30.3 & 3.6 & -- & -- & -- \\
all & 45.1 [41.6, 48.6] & 45.1 & 45.1 & -- & -- & -- \\
\bottomrule
\end{tabular}
\end{table}

\paragraph{Rankings and measures} The shared ranking orders units by their signed credit summed over the selection users, and every held-out user shares it. The per-user ranking orders them by the user's own credit, in-sample. Random neurons are drawn uniformly from all neurons, and random features from the user's own changed features, in one random order per user, rescaled at each $n$ to the norm of the shared ranking's sum. The top $n$ move vectors are added to $\bar h$, and the resulting query is searched exactly over all 12{,}660{,}465 items. For each measure, the share recovered is the change from the mean to the query divided by the change from the mean to $h_u$, pooled as a ratio of sums over users. The measures are precision for the user's later categories, the score along $d_u$, and the overlap, which is the share of $h_u$'s top 250 in the query's top 250 beyond what the mean already shares. Precision is pooled over the 72 users whose move raises it, because a fraction of a gain needs a positive gain. The score and the overlap are pooled over all held-out users. Intervals come from 10{,}000 bootstrap resamples of users. As in \cref{tab:lfl}, the number of units needed for a level is the smallest $n$ of the grid that reaches it. Recall is too sparse to carry a curve: of the held-out users' 470 future positives, the history vectors' top 250 holds 7 (17 in the top 1{,}000), and the mean's holds none.

\paragraph{Controls} All neurons together, directly and through one attention head, carry 72.9\% \ci{71.4}{74.4} of the history vector's move along $d_u$, as a ratio of sums over users, against a median of 112.7\% of the shift's score change over pairs (\cref{app:patching}). The rest of a move passes through paths that this decomposition leaves out. The top 99 principal directions of the selection users' moves, a fixed basis without units, recover 93.4\%, 56.7\% and 15.8\% of the history vector's gain in precision, score along $d_u$ and top 250. For the shift, one vector per category recovers 93.0\% of the precision gain and 86.2\% of the score change (\cref{fig:lfl}). On the history vector, random features drawn from the user's own changed set recover 38.7\% of the precision gain at $n=10$ against 50.2\% for the shared ranking, and 94.8\% against 89.0\% at $n=100$, where the draw takes nearly every changed feature. From $n=200$ they recover more of the score along $d_u$ (68.2\% against 59.4\%) and of the user's top 250 (55.8\% against 18.8\%; \cref{tab:historycurve}). So the feature counts mostly reflect how few features TopK lets a move change.

\paragraph{Seeds} Seeds 43 and 44 have no dictionaries, so for them we repeated only the neuron analysis, on each seed's checkpoint and item index, with the same 200 users, the same split into selection and held-out users and the same grid of counts (\cref{tab:historyseeds}). For the history vector, we pool at each seed over the users whose move raises precision. Half and 80\% of the precision gain then take 200 and 5{,}000 neurons at seed 42, 200 and 2{,}000 at seed 43, and 500 and 5{,}000 at seed 44. Half and 80\% of the score along $d_u$ take 10{,}000 and 50{,}000 neurons at every seed, and all neurons together recover 45.1\%, 43.0\% and 44.7\% of the user's top 250. For the empty-instruction query, the counts on its shared ranking are the same at all three seeds.

\paragraph{The instruction's per-category rankings} The comparison of \cref{sec:contrast} needs a per-category ranking for every category in a user's history. We therefore rebuilt the instruction's per-category rankings of \cref{fig:lfl} for all 2{,}000 vocabulary categories, each from the shifts of the same 4 selection users given an instruction for the category. These 4 are among the 8 selection users who each received all 2{,}000 categories (\cref{app:instruction}). A unit's credit is its change from the empty-instruction run to the instructed run, projected on the pair's $d$ and computed with the decomposition of \cref{sec:recovery} for neurons and with the output-vector dictionary's credits for features. On the 188 categories that the main analysis's selection pairs cover, the rebuilt per-category credits correlate with its rankings at a median of 0.959 (10th percentile 0.883) and share a median 69.3\% of their top 1{,}000 neurons. For each held-out user, we sum each unit's per-category credits, weighting each category by the number of history items in the user's prompt that carry it (the \emph{history-weighted rankings}). Units are ranked by that weighted sum, and the user's own move vectors are added in that order. Every history category now has a ranking, and so does every future category for the \emph{future-weighted ranking}, which weights each category by the number of the user's future positives that carry it instead, because the history's categories can miss the later categories that precision counts.

\begin{table}[H]
\centering
\scriptsize
\caption{\textbf{Neurons at three retriever seeds} (100 held-out users each; units, rankings and grid as in \cref{tab:history}). Each seed's retriever, item index and users' vectors are its own; the 200 users and their split are the same. Columns: the smallest $n$ of the grid that recovers 50\% / 80\% on the shared ranking (interval over 10{,}000 bootstrap resamples of users) and on the per-user ranking (in-sample); the share, in \%, recovered by all neurons together and by the top 99 principal directions of the selection users' moves. There is no dictionary for seeds 43 and 44, so features are seed~42 only. Precision: the precision gain for the user's later categories, pooled at each seed over the users whose move raises it, because a fraction of a gain needs a positive gain; n.r.: not reached at any $n$.}
\label{tab:historyseeds}
\setlength{\tabcolsep}{4pt}
\begin{tabular}{@{}llllrr@{}}
\toprule
& Seed & Shared ranking & Per-user ranking & All neurons & PCA (99) \\
\midrule
\multicolumn{6}{@{}l}{\textbf{History vector}} \\
Precision & 42 & 200 [100, 500] / 5,000 [500, 10,000] & 10 / 50 & 87.3 & 93.4 \\
 & 43 & 200 [200, 500] / 2,000 [500, 5,000] & 10 / 50 & 89.9 & 90.3 \\
 & 44 & 500 [200, 1,000] / 5,000 [1,000, 20,000] & 10 / 50 & 88.1 & 85.7 \\
\addlinespace
score along $d_u$ & 42 & 10,000 [10,000, 10,000] / 50,000 [50,000, 100,000] & 200 / 1,000 & 72.9 & 56.7 \\
 & 43 & 10,000 [10,000, 10,000] / 50,000 [50,000, 50,000] & 200 / 1,000 & 72.2 & 57.0 \\
 & 44 & 10,000 [10,000, 20,000] / 50,000 [50,000, 100,000] & 500 / 2,000 & 73.0 & 56.8 \\
\addlinespace
top 250 & 42 & n.r. / n.r. & n.r. / n.r. & 45.1 & 15.8 \\
 & 43 & n.r. / n.r. & n.r. / n.r. & 43.0 & 15.3 \\
 & 44 & n.r. / n.r. & n.r. / n.r. & 44.7 & 15.4 \\
\bottomrule
\end{tabular}
\end{table}

\begin{figure}[H]
\centering
\includegraphics{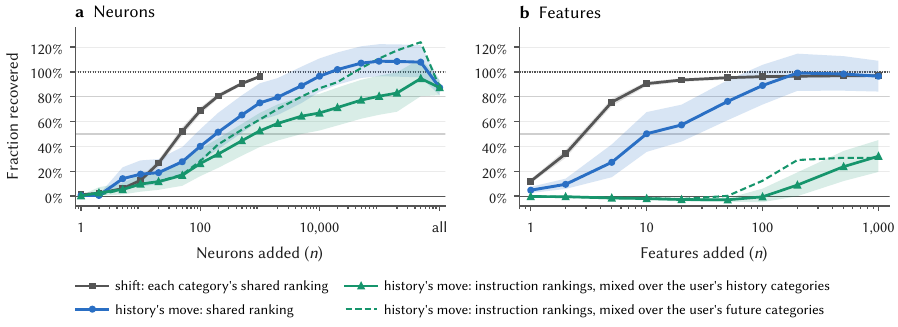}
\caption{\textbf{History-weighted rankings built for the instruction recover less of the history's move than the history's shared ranking} (100 held-out users). Fraction recovered of a gain in precision as the top $n$ units are added. Gray: the shift's gain in precision for its instructed category, with each category's shared ranking from the selection users, measured to $n=1{,}000$ (\cref{fig:lfl}a). Blue: the history's move's gain in precision for the user's later categories, with the shared ranking from the selection users' moves (\cref{fig:history}a,b), pooled over the 72 users whose move raises precision, because a fraction of a gain needs a positive gain. Green: the same gain with mixed rankings. They rank units by the sum of their per-category instruction credits over all 2{,}000 categories, each built from the same 4 selection users. Each category is weighted by how often it occurs among the user's history items (solid, the history-weighted rankings) or among the categories of the user's future positives (dashed, the future-weighted rankings). On the same users, the solid green curve's deficits against the blue one exclude zero at every count in \cref{tab:historypaired}. The gray curve and the others measure different gains from different starting points, so they compare only how concentrated each change is. Bands: 95\% bootstrap intervals over users; light lines mark 50\% and 80\%; dotted: 100\%. \textbf{a}, Neurons; \textbf{b}, output-vector features.}
\label{fig:contrast}
\end{figure}

\paragraph{Mixed rankings on the history's move} On the history vector, half and 80\% of the precision gain take 1{,}000 \ci{500}{10{,}000} and 100{,}000 \ci{5{,}000}{500{,}000} neurons with the history-weighted rankings. They take 500 and 5{,}000 with the future-weighted rankings, and 200 and 5{,}000 on the history's shared ranking. With 1{,}000 neurons, the history-weighted rankings recover 52.6\% of the gain and 14.8\% of the score along $d_u$, the future-weighted rankings 61.7\% and 9.0\%, and the shared ranking 75.1\% and 28.6\%. With features, the history-weighted rankings never reach half of the gain (32.1\% at $n=1{,}000$; future-weighted 30.8\%), whereas the shared ranking reaches half with 10 features and 80\% with 100. Ten history-weighted features recover $-2.0\%$ \ci{$-3.3$}{$-1.0$} of the gain, against 50.2\% on the shared ranking. On the history-weighted rankings, half of the score along $d_u$ takes 200{,}000 neurons, against 10{,}000 on the shared ranking. A history-weighted ranking of neurons shares a median 11.7\% of its top 1{,}000 with the shared ranking (10th--90th percentile 9.4--13.8\%). As a consistency check, we also weighted only the main analysis's rankings for its 188 categories by the user's history categories, and the picture is the same. These 188 categories cover a median 47.9\% of the category labels on a user's history items.

\paragraph{Paired comparison} \Cref{tab:historypaired} compares the rankings on the same users, with one set of 10{,}000 bootstrap resamples for both rankings and their difference. Against the history's shared ranking, the history-weighted rankings over all 2{,}000 categories recover less at every $n$ of the table and on every measure, with intervals that exclude zero. The two exceptions are on the top 250 at 100 and 1{,}000 neurons ($0.0$ \ci{$-0.7$}{$+0.8$} and $-2.0$ \ci{$-4.0$}{0.0} points). The future-weighted ranking's deficits on the score along $d_u$, on the top 250 and with features have intervals that exclude zero, but its neuron deficits on the precision gain do not: $-11.9$, $-13.4$ and $-9.7$ points at 100, 1{,}000 and 10{,}000 neurons.

\begin{table}[H]
\centering
\scriptsize
\caption{\textbf{Mixed per-category instruction rankings against the shared ranking, paired on the same users} (history vector, 100 held-out users; precision for the user's later categories, pooled over the 72 whose move raises it, because a fraction of a gain needs a positive gain). Each cell is the fraction of the history's move that the top $n$ units of a mixed ranking recover, minus the fraction that the top $n$ units of the shared ranking recover, in points (the shared ranking is built on the selection users' moves; \cref{tab:history,tab:historycurve}). The 95\% interval uses the same 10{,}000 bootstrap resamples of users for both rankings. Negative: the mixed ranking recovers less. Per-category rankings are mixed over each user's history categories (history-weighted) or over the categories of the user's future positives (future-weighted).}
\label{tab:historypaired}
\setlength{\tabcolsep}{4pt}
\begin{tabular}{@{}lrrr@{}}
\toprule
Ranking and units & Precision & Score along $d_u$ & Top 250 \\
\midrule
\multicolumn{4}{@{}l}{\emph{History categories, 2{,}000 rankings}} \\
\quad neurons, $n=100$ & −13.8 [−27.9, −0.6] & −5.0 [−7.2, −2.9] & 0.0 [−0.7, 0.8] \\
\quad neurons, $n=1{,}000$ & −22.5 [−38.4, −7.6] & −13.8 [−17.2, −10.3] & −2.0 [−4.0, 0.0] \\
\quad neurons, $n=10{,}000$ & −29.6 [−43.6, −16.2] & −25.0 [−29.0, −20.8] & −13.4 [−16.6, −10.2] \\
\quad features, $n=10$ & −52.2 [−69.6, −37.7] & −15.3 [−18.6, −12.2] & −0.5 [−1.2, −0.1] \\
\quad features, $n=100$ & −89.6 [−106.8, −73.8] & −46.0 [−50.8, −41.2] & −9.8 [−12.5, −7.3] \\
\addlinespace
\multicolumn{4}{@{}l}{\emph{Future categories (future-weighted), 2{,}000 rankings}} \\
\quad neurons, $n=100$ & −11.9 [−26.2, 2.0] & −8.3 [−10.2, −6.6] & −0.5 [−1.1, −0.2] \\
\quad neurons, $n=1{,}000$ & −13.4 [−29.5, 2.7] & −19.6 [−22.1, −17.0] & −4.1 [−5.7, −2.7] \\
\quad neurons, $n=10{,}000$ & −9.7 [−24.5, 6.2] & −35.8 [−38.8, −32.7] & −18.7 [−21.8, −15.8] \\
\quad features, $n=10$ & −51.9 [−69.5, −37.2] & −15.8 [−19.0, −13.0] & −0.6 [−1.2, −0.2] \\
\quad features, $n=100$ & −76.7 [−94.9, −59.5] & −46.7 [−51.2, −42.4] & −10.0 [−12.6, −7.5] \\
\bottomrule
\end{tabular}
\end{table}

\paragraph{The shift on the history's measures} To make the contrast of \cref{sec:contrast} symmetric, we also measure the shift by the overlap used for the history and project it on a basis built like the history's. The shift's top-250 recovery has the same definition as the history's: the share of the steered query's top 250 that the empty-instruction query plus the top $n$ units' shift vectors retrieves, beyond what the empty-instruction query already shares. It is measured on the 826 held-out pairs whose category the selection users cover. On the categories' shared rankings, neurons recover 5.9\%, 26.2\%, 44.5\% and 53.6\% of it at $n=$ 10, 50, 200 and 1{,}000; they reach half at 500 and never reach 80\%. Features recover 60.3\% \ci{58.9}{61.6} at $n=10$ and first reach half at 10. All changed features together recover 87.1\%, and random neurons at most 0.2\%. We project a held-out shift on the top 99 right singular vectors of the selection users' 900 shifts and add it to the empty-instruction query. It keeps 95.0\% \ci{93.8}{96.1} of its precision gain, 92.4\% \ci{91.4}{93.2} of its score change and 82.4\% \ci{81.3}{83.5} of its gain in top-250 overlap. On 10 directions, it keeps 50.4\%, 62.7\% and 43.5\% of the same three. The history's move, projected on a basis from 100 selection moves, keeps 93.4\%, 56.7\% and 15.8\%. One vector per category recovers 75.9\% \ci{74.6}{77.1} of the shift's gain in top-250 overlap. \Cref{tab:historysym} sets the two changes side by side.

\paragraph{Labeling the history's top features} Before this analysis, labeled features carried only 2.6\% of the history's moves' summed absolute credit; they were 5 of the 236 distinct features in the held-out users' own top five. We therefore labeled the held-out users' own top five and the top 50 of the shared ranking (249 features), less those 5, which gave 244 features fixed before labeling. They went through the protocol, models, prompts and scorer of the output-vector features of \cref{sec:siteq}, with Claude Opus~5.5 in every role and no call answered by the fallback model. On the query side, 238 features fire on at least 50 queries and are testable, almost all in the history form. The tester generates short histories for the query side, each scored on the vector it produces, and captions for the item side. \Cref{tab:historylegib} gives the outcomes. Features whose query explanations pass carry 73.9\% of the moves' summed absolute feature credit (54.2\% under the strict rule). We also classified the 243 top features with a query explanation (these 238 and the 5 labeled earlier) into four classes by our own reading of each explanation under a fixed rule, not by a labeler's judgment. A topic is a subject, including named works, people and games. A type of user or feed is an age, gender, region or mixed feed. A word or caption template is a word or character in captions, a stock caption or a caption style rather than a subject. The fourth class covers the form of the instruction line or of the history, whatever the subject. Under this rule, there are 200 topic features, 28 that name a type of user or feed, 14 that name a word or caption template and one that names the form of the instruction line or of the history. Over all held-out users, features whose explanations name a type of user or feed account for at least 23.2\% of the moves' summed absolute feature credit. This is a lower bound: the sum covers every changed feature, labeled or not, and unlabeled features may also describe viewers. By their explanations, part of what a history contributes describes the viewer, not only the videos.

\paragraph{Against the instruction's decision features} \Cref{tab:historylegib} compares the history's top features with the instruction's decision features of \cref{sec:siteq}, labeled and scored the same way. The comparison is not matched: the history's top features fire on a median of 28{,}084 queries against 3{,}010, and they were tested on short histories, whereas most decision features were tested on request lines. Under the basic rule the two sets pass on the query side at 94.5\% and 95.6\% (difference not tested). Under the strict rule, the history's top features pass less often than the decision features (80.3\% against 91.5\%). The testers' texts also drive them less strongly: 76.4\% of their examples are strong, against 91.5\% (1{,}135 of 1{,}240) for the decision features, and their blind maximum reaches a median of 73\% of the unit's maximum, against 85\%.

\begin{table}[H]
\centering
\scriptsize
\caption{\textbf{The instruction's shift against the history's move on the same measures} (100 held-out users, seed 42). For the shift: the share recovered of its gain in precision for the instructed category, of its score change along $d$ and of the overlap with the steered query's top 250 that the empty-instruction query lacks, on the 826 held-out pairs whose category the selection users cover, adding units or projections to the empty-instruction query (\cref{tab:lfl}). For the history's move: the same three shares, adding to the mean history vector (\cref{tab:historycurve}); its overlap counts the user's top 250 beyond what the mean history vector retrieves, and its gain in precision for the user's later categories is pooled over the 72 users whose move raises it, because a fraction of a gain needs a positive gain. The shared rankings are one per category for the shift and one for all users for the history's move; the 99 principal directions come from the selection users' 900 shifts or 100 moves. Half of the gain in overlap with the steered query's top 250 takes 500 neurons or 10 features; the history's never reaches half with neurons. Top-250 overlap shares carry 95\% intervals from 10{,}000 bootstrap resamples of users.}
\label{tab:historysym}
\setlength{\tabcolsep}{2.4pt}
\begin{tabular}{@{}lrrrrrr@{}}
\toprule
& \multicolumn{3}{c}{Instruction's shift} & \multicolumn{3}{c}{History's move} \\
\cmidrule(lr){2-4}\cmidrule(l){5-7}
Units or basis & precision gain & score & top-250 overlap gained & precision gain & score & top-250 overlap gained \\
\midrule
Neurons, shared ranking, $n=1{,}000$ & 96.3 & 125.8 & 53.6 [52.6, 54.7] & 75.1 & 28.6 & 4.5 [3.0, 6.1] \\
Features, shared ranking, $n=10$ & 90.5 & 82.7 & 60.3 [58.9, 61.6] & 50.2 & 15.9 & 0.6 [0.2, 1.2] \\
Every changed feature (per-user ranking) & 100.4 & 99.7 & 87.1 & 103.2 & 98.2 & 59.9 \\
99 principal directions of the selection users' changes & 95.0 & 92.4 & 82.4 [81.3, 83.5] & 93.4 & 56.7 & 15.8 [13.1, 18.7] \\
One vector per category & 93.0 & 86.2 & 75.9 [74.6, 77.1] & -- & -- & -- \\
\bottomrule
\end{tabular}
\end{table}

\begin{table}[H]
\centering
\scriptsize
\caption{\textbf{Whether the features with the most credit for the history's move are clean}, compared with the instruction's decision features and their matched features (\cref{sec:siteq}; on the query side, instruction-form features are scored after the 16 fixed histories, the fixed-history scoring), all at the output vector and labeled with the same protocol, models, prompts and scoring. History vector's top features: the held-out users' own top five and the top 50 of the shared ranking, ranked on the selection users' moves, fixed before labeling, less the 5 labeled earlier (244, of which 238 fire on at least 50 queries and are testable on the query side, almost all in the history form). Pass rates under the basic rule and the strict rule, in \%, with 95\% intervals from 20{,}000 bootstrap resamples of features; strong: the share of the testers' examples and near misses that reach 30\% of the unit's maximum; fires: the median number of queries or items on which a feature fires. $^{*}$Under the own-history scoring, the primary scoring (each feature's own histories; \cref{app:protocol}), the matched features pass 87.9\% (131 of 149) on the query side; the decision features pass as often under either scoring.}
\label{tab:historylegib}
\setlength{\tabcolsep}{3pt}
\begin{tabular}{@{}lrrrrrr@{}}
\toprule
Features & Labeled & Pass / tie / loss & Basic rule & Strict rule & Strong: ex.\ / n.m. & Fires \\
\midrule
\multicolumn{7}{@{}l}{\emph{Query side}} \\
\quad History vector's top features & 238 & 225 / 12 / 1 & 94.5 [91.6, 97.1] & 80.3 [75.2, 85.3] & 76.4 / 3.7 & 28,084 \\
\quad Decision features (instruction) & 248 & 237 / 11 / 0 & 95.6 [92.7, 98.0] & 91.5 [87.9, 94.8] & 91.5 / 4.2 & 3,010 \\
\quad Matched features, fixed-history$^{*}$ & 149 & 116 / 33 / 0 & 77.9 [71.1, 84.6] & 69.1 [61.7, 76.5] & 69.8 / 2.8 & 2,259 \\
\addlinespace
\multicolumn{7}{@{}l}{\emph{Item side}} \\
\quad History vector's top features & 244 & 162 / 82 / 0 & 66.4 [60.7, 72.1] & 52.5 [46.3, 58.6] & 51.1 / 2.0 & 8,465 \\
\quad Decision features (instruction) & 253 & 187 / 66 / 0 & 73.9 [68.4, 79.1] & 53.8 [47.4, 59.7] & 52.4 / 0.9 & 273 \\
\quad Matched features & 148 & 101 / 47 / 0 & 68.2 [60.8, 75.7] & 53.4 [45.3, 61.5] & 53.2 / 1.4 & 1,375 \\
\bottomrule
\end{tabular}
\end{table}

\subsection{The top neurons and activation patching}
\label{app:patching}

\paragraph{The instruction's top neurons} With every normalization's scale frozen at its value in the actual run, the query vector is an exact sum of writes. A neuron's direct credit is the change in its write at the readout, projected onto $d$. Its credit through attention is its share of what single attention heads carry from its position to the readout, with their attention patterns frozen. Over the users and instructions of \cref{sec:spread}, these credits rank poles with the gate open by their summed $|$credit$|$. The union of the top poles of each instruction class (\cref{app:protocol}) gives 450 poles of 449 neurons, one of which contributes both of its poles. This selection ranks by absolute credit over all of these users, whereas the recovery curves of \cref{fig:lfl} rank by signed credit over the selection users. As medians over pairs, these poles' credits make up 14--47\% of a pair's score change along $d$ but only 1.4--4.5\% of the summed absolute credit of all poles with the gate open, because the other poles' credits largely cancel one another. Both shares are lowest for near and highest for far instructions. We labeled and tested them with the audit protocol on FineWeb, where the history adapter runs, with maxima over 1B tokens. Their main explanations pass 423 times, tie 27 times and never lose (94.0\% \ci{91.4}{95.8}). We group poles by the position where the largest part of their summed $|$credit$|$ enters. Poles credited at the category-name tokens pass 97.4\% (260 of 267), and poles credited at the readout token 89.2\% (157 of 176). Of the 7 credited through the history, 6 pass. Each relatedness call compares one pole's passing FineWeb explanations with one of up to three categories whose instructions selected the pole, and the closest explanation decides the call (959 calls over 439 of the top poles). For these calls only, we separately tested each of a pole's FineWeb explanations: the pre-revision explanation, the final main explanation and any alternatives. A pole's passing explanations are those that pass their own test, a median of 3 per pole. The pass rates above use only the pre-revision explanation. The judge finds them the same as the instructed category or related to it on 86.8\% of calls, against 8.5\% when the same calls use a category shuffled with a fixed seed ($+78.3$ points \ci{$+75.2$}{$+81.3$}).

\begin{table}[H]
\centering
\footnotesize
\caption{\textbf{Activation patching}, by the number of neurons copied (the 200 attribution users, with 12 of their instructions each: 2{,}400 user--instruction pairs, 2{,}199 with a precision gain). The paraphrase and the exclusion are scored on precision for the user's true category, and the request for something new, which names no category, only on the score change. Each row copies neurons' activations $a$ (and, where named, attention writes), in every layer, from the run with the instruction into the run with the empty instruction, at the readout token only or at the instruction line and the readout. Cells give the median share, in \%, of the instruction's score change along $d$ and of its gain in precision, with 95\% intervals from 10{,}000 bootstrap resamples of users. The empty-instruction line is only ``\texttt{Next category:}'', so its three positions receive the instructed line's last three tokens, aligned from the end; category names longer than three tokens lose their first tokens. Top-$n$ rows copy each pair's $n$ neurons with the largest credit for that pair, so they are in-sample. The readout columns rank by credit at the readout, and the line columns by credit at the readout and the category's tokens; the two lists share 31--50\% of their neurons. The top 20{,}000 are 1.9\% of all neurons. Copying every attention and MLP write at the readout reproduces the query exactly. Random rows copy, for each top-$n$ neuron, a random neuron of the same layer. $^{\dagger}$The two rows under their own heading copy at the three line positions only, not at the readout: every MLP neuron there, and every MLP neuron with every attention write there. The readout columns come from the readout run and the line columns from the line run, both on H100 GPUs. An earlier readout run on B200 GPUs with another attention kernel agrees pair by pair at $n \leq 200$ (Pearson $r \geq 0.9999$) and gives 31.4\% [31.0, 31.7] of the score change and 17.9\% [14.4, 21.1] of the precision gain for the top 200. $^{*}$From the B200 run: each pair's 200 most-credited neurons among the 480 with an explained pole.}
\label{tab:patchcurve}
\setlength{\tabcolsep}{3.5pt}
\begin{tabular}{@{}lrrrr@{}}
\toprule
& \multicolumn{2}{c}{Readout only} & \multicolumn{2}{c}{Instruction line and readout$^{\dagger}$} \\
\cmidrule(lr){2-3}\cmidrule(l){4-5}
Neurons copied & score change & precision gain & score change & precision gain \\
\midrule
Top 10 & 17.0 [16.5, 17.4] & 1.2 [0.9, 1.6] & 17.4 [16.8, 18.0] & 1.2 [0.8, 1.6] \\
Top 50 & 25.3 [24.8, 25.8] & 7.6 [6.0, 9.1] & 29.7 [29.1, 30.2] & 12.3 [10.0, 14.8] \\
Top 200 & 31.3 [31.0, 31.7] & 17.8 [14.7, 21.2] & 44.9 [44.3, 45.6] & 41.2 [37.0, 44.9] \\
Top 1,000 & 35.9 [35.4, 36.3] & 27.3 [23.4, 30.7] & 63.7 [63.1, 64.3] & 72.7 [70.2, 75.0] \\
Top 5,000 & 39.3 [38.9, 39.8] & 33.3 [30.0, 37.3] & 77.8 [77.4, 78.2] & 86.9 [85.8, 87.8] \\
Top 20,000 & 41.9 [41.4, 42.5] & 38.5 [35.3, 42.3] & 85.4 [85.1, 85.7] & 92.7 [92.2, 93.6] \\
Every MLP neuron & 44.7 [44.3, 45.1] & 41.4 [36.9, 44.9] & 94.0 [93.8, 94.3] & 98.4 [98.1, 98.6] \\
\addlinespace
\multicolumn{5}{@{}l}{\emph{Copied at the three line positions only, not at the readout}} \\
\quad every MLP neuron & -- & -- & 93.7 [93.5, 94.0] & 97.1 [96.8, 97.4] \\
\quad every MLP neuron and every attention write & -- & -- & 96.9 [96.8, 97.0] & 99.5 [99.4, 99.5] \\
\addlinespace
Every MLP and attention write & 100 (exact) & 100 (exact) & -- & -- \\
\addlinespace
Top 200 of the 480 explained neurons$^{*}$ & 16.3 [15.7, 16.8] & 1.1 [0.7, 1.6] & -- & -- \\
Random same-layer neurons, any $n$ & within $\pm$0.04 & 0.0 & within $\pm$0.3 & 0.0 \\
\bottomrule
\end{tabular}
\end{table}

\paragraph{Activation patching at the readout} We then test \emph{activation patching} in an in-sample pilot on the 200 attribution users, with 12 of their instructions each: the true, four near, four far and three free-form ones (2{,}400 user--instruction pairs). The paraphrase and the exclusion name the user's true category, so their precision gain counts that category as relevant. The request for something new names no category, so it enters only the medians of the score change, and the medians of the precision gain cover the 2{,}199 pairs with a positive gain. For the exclusion, a positive gain means that the instruction raised precision for the excluded category (\cref{app:instruction}). In every layer, the activations of chosen neurons at the readout token are copied from the run with the instruction into the run with the empty instruction. The copied neurons are each pair's top $n$ neurons by credit (selected and patched on the same pair), one random neuron of the same layer per copied neuron, or every MLP neuron (\cref{tab:patchcurve}; medians over pairs, intervals clustered by user). The share of the score change along $d$ rises from 17.0\% at $n=10$ to 41.9\% at $n=20{,}000$, against 44.7\% for every MLP neuron at the readout. Copying every attention and MLP write at the readout reproduces the query exactly, a check that holds by construction. Copying every MLP neuron at the readout leaves out 55.3\% of the score change. Because patching recomputes norms and attention around the copied activations, this remainder cannot be assigned to attention from earlier positions. The precision gain, which changes only when items cross rank 250, rises more slowly, from 1.2\% to 38.5\% over the same range, and reaches 41.4\% for every MLP neuron. Random same-layer neurons reproduce at most 0.04\% of the score change and 0.0\% of the precision gain. The curve comes from one run on H100 GPUs. An earlier run on B200 GPUs with another attention kernel, which agrees with the H100 run pair by pair (\cref{app:checks}), gives 31.4\% \ci{31.0}{31.7} of the score change and 17.9\% \ci{14.4}{21.1} of the precision gain at $n=200$. In that run, each pair's top 200 among the 480 neurons whose poles we explained (the 449 top neurons and 31 more chosen by an earlier pilot selection on fewer users) reproduce 16.3\% \ci{15.7}{16.8} of the score change and 1.1\% \ci{0.7}{1.6} of the precision gain. This restricted curve is nearly flat after $n=50$, at 16.2--16.3\% of the score change.

\paragraph{Patching the instruction line} A second run patches the instruction line as well as the readout (\cref{tab:patchcurve}, right). The empty-instruction line's three positions receive the instructed line's last three tokens, aligned from the end (\cref{fig:tokens}). For names shorter than three tokens, the last tokens of the instructed prefix are copied into the remaining positions. For ``\texttt{comedy sketch}'' (\cref{fig:prompt}), the bare line's ``\texttt{Next}'', ``\texttt{category}'' and ``\texttt{:}'' receive the activations of ``\texttt{:}'', ``\texttt{comedy}'' and ``\texttt{sketch}''. A category name longer than three tokens therefore loses its first tokens. This alignment copies the whole category name of every true and far instruction, of 89\% of near ones and of 23\% of the paraphrases and exclusions. It cuts every eight-token request for something new. Copying every MLP neuron at the line alone reproduces 94.4--94.9\% of the score change for true, near and far instructions, and less for the free-form wordings, down to 66.5\% for requests for something new, whose wordings are cut. This run's top-$n$ lists rank neurons by their credit at the readout and the category's tokens together, and they share 31--50\% of their neurons with the readout run's lists at the same $n$. A third run, the position-against-selection run, separates where neurons are copied from how they are chosen. Copying each pair's top 200 readout-credited neurons at the line, in addition to the readout, adds 1.5 points \ci{$+1.5$}{$+1.6$} of the score change along $d$. Choosing the 200 by credit at the readout and the category's tokens instead adds a further 10.7 points \ci{$+10.3$}{$+11.2$}. By name length, every MLP neuron at the line alone recovers 94.7\% \ci{94.6}{94.8} of the score change for the 1{,}806 pairs whose names have at most three tokens and are copied whole, and 83.2\% \ci{82.5}{84.1} for the 594 pairs with longer names. Adding the line's attention writes raises the share of the score change to 97.1\% (short names) and 95.2\% (longer names), so adding the attention writes at the three copied positions recovers most of the score change lost with the dropped tokens (83.2\% to 95.2\% for longer names). The line patch is a transplant, and it has further limits. The transplanted positions keep the embeddings of the empty-instruction prefix's own tokens, and in the MLP-only conditions their attention is recomputed in the empty-instruction context, so each position is a hybrid of the two runs. Aligning from the end keeps each transplanted token's distance to the readout but moves it closer to the history by the name's length. The readout no longer sees the instructed prefix or any name tokens before the last three. Under these limits, copying every attention and MLP write at the three line positions recovers a median 96.9\% \ci{96.8}{97.0} of the score change. The retrieved items agree: with every MLP neuron copied at the line and the readout, the top 250 overlaps the steered query's with a Jaccard index of 0.80, against 0.17 with every MLP neuron copied at the readout alone. None of these copies depends on a ranking of neurons. They show that what sets the shift is present at the instruction line, from which attention must move it to the readout, much as factual attributes are computed at a subject's tokens and moved to the last position by attention \citep{meng2022locating,geva2023dissecting}.

\paragraph{The top neurons on the retriever's own inputs} We recorded the 450 top poles, with the instruction adapter on, at the instruction line's tokens and the readout of 30{,}000 queries (149{,}403 positions). These queries are a uniform draw, with a fixed seed, from the dictionary-split queries on which the decision features were recorded (\cref{app:protocol}; about half of those queries carry an instruction). Each pole was labeled from those contexts with the audit's protocol and tested in the decision features' forms: 449 in the instruction form, scored at the line's strongest token after each of the 16 fixed histories, and one in the history form. On these inputs the explanations pass 98.7\% \ci{97.1}{99.4} of the time, 4.7 points \ci{$+2.6$}{$+7.1$} more often than the same poles' FineWeb explanations. This test is easier, though: request lines are short, and most poles fire on the category's own words. We ran no category-name control on these neurons, but for the decision features an explanation that is only the category name passes 84--87\% of the time, depending on the scoring histories (\cref{app:siteq}). On these inputs the poles also respond strongly to more texts: 8.2\% of near misses are strong, against 3--4\% for the audit's poles. Sorted instead by where a pole fires on these inputs, not by where its credit enters, explanations pass for 345 of the 349 poles whose strongest task contexts lie mostly on the instruction line's tokens and for 99 of the 101 whose strongest task contexts lie mostly at the readout. Of the 450, 442 also pass the strict rule. Examples are strong 96.6\% of the time, and the blind maximum reaches a median 0.97 of the maximum. All six ties are deep poles at which every example and near miss is strong, distant texts included. Five of them are in the instruction form and one in the history form. The relatedness judge calls a pole's explanation on these inputs the same job as its FineWeb explanation for 30.4\% of poles and a related one for 64.2\%, so the same or related for 94.7\% \ci{92.2}{96.4}. The share called the same falls with depth, from 53\% of poles in layers 0--16 (66 of 125) to 29\% in layers 17--34 (42 of 143) and 16\% in layers 35--51 (29 of 182), where the FineWeb explanation tends to name a broader concept, of which the job on these inputs is one use. The judge calls 24 poles unrelated, among them the six ties. The prompts for these neurons are those for layer-38 features at task positions (\cref{app:protocol}), with three changes. They describe the unit as a pole of an MLP neuron ($a=\mathrm{silu}(g)\cdot v$ with the gate open and one sign, strength $|a|$). They give strengths as a share of the pole's maximum over the instruction-line and readout tokens of the 30{,}000 queries. And they mark those positions. Unlike the decision features' prompts, they show the line's strongest token rather than the value at the readout. The strata, probe rounds, breadth round, answer format and 16 fixed histories of \cref{app:protocol} are unchanged.

\paragraph{Neurons and features, by the same procedure} \Cref{tab:lfl} gives the curves of \cref{fig:lfl}. The pairs are the true, near and far instructions of the 200 attribution users, each against the empty instruction, with $d$ built as for the credits (from the top 250 of the vectors used for retrieval). The users are split at random (seed 20261030) into 100 selection and 100 held-out users, which gives 900 held-out pairs. A category's shared ranking orders units by the selection users' credits summed over every pair with that category. The selection pairs span 188 categories, each with a shared ranking, and 123 of them also occur among the held-out pairs. These cover 826 held-out pairs (71 true, 355 near and 400 far). The curves of the categories' shared rankings and of the per-user rankings, which here rank each pair's own credits, are measured on these pairs, and the random curves on all 900 pairs. Every pair has a positive precision gain. The neuron vectors were recomputed from the same checkpoint on H100 GPUs (\cref{app:checks} compares them with the credits of \cref{sec:spread}). A feature's term is $(z_f(s)-z_f(e))\,W_f$ in the dictionary's units, and the reconstruction error is left out. For both neurons and features, we add the top $n$ terms to the empty-instruction query and search all 12{,}660{,}465 items exactly. Shares are pooled as ratios of sums over pairs (the precision gain over pairs with a positive gain), with 95\% intervals from 10{,}000 bootstrap resamples of users. With the categories' shared rankings, half and 80\% of the held-out gain take 50 \ci{50}{100} and 200 \ci{200}{500} neurons, against 5 \ci{5}{5} and 10 \ci{10}{10} features. Along $d$, the neurons overshoot because their contributions partly cancel. Over the 900 held-out pairs, all neurons together, directly at the readout and through one attention head, carry a median 112.7\% of the score change. No neuron vector includes the paths through two or more attention heads, the writes of earlier heads that the readout's heads carry on. These paths contribute a median $-14.5\%$ (negative for 97\% of pairs), and the embeddings 1.9\%. Let $m_c$ be the selection users' mean shift $q_s-q_e$ over their pairs with category $c$. Added to a held-out user's empty-instruction query, this one vector per category recovers 93.0\% \ci{91.4}{94.4} of the precision gain and 86.2\% \ci{84.9}{87.3} of the score change on the 826 pairs (\cref{fig:lfl}). We searched these queries exactly over all items on CPUs in float32 (\cref{app:checks} checks the CPU search against the GPU search on the steered and empty-instruction queries).

\begin{table}[H]
\centering
\footnotesize
\caption{\textbf{Neurons against dictionary features, by the same procedure.} Both kinds split the shift into linear terms at the output vector: a neuron's term is the change in its vector (what it writes to the query vector, directly at the readout and through one attention head) between the instructed and the empty-instruction run, with norms, attention patterns and attention output gates frozen; a feature's term is its code change times its decoder direction, with the reconstruction error left out (TopK, 106{,}496 latents). Units are ranked by credit along $d$, summed over the 100 selection users' pairs with the same category (\emph{held out}: the category's shared ranking) or taken from the pair itself (\emph{own}: the per-user ranking), and the top $n$ terms are added to the empty-instruction query; search is exact over all items. Each cell is the share, in \%, of the instruction's gain in precision (top) or of its score change along $d$ (bottom), as a ratio of sums over the 826 pairs of the 100 held-out users whose category has a shared ranking (every pair has a positive precision gain), with 95\% intervals from 10{,}000 bootstrap resamples of users. The random columns draw neurons uniformly from all 1{,}038{,}336 and features among the pair's changed ones (79 to 106, the minimum and maximum over pairs), rescaled at each $n$ to the norm of the sum on the category's shared ranking (on the per-user ranking for a pair whose category has none), over all 900 held-out pairs; from $n=100$ the random draw takes nearly every changed feature. Bottom row: units needed for 50\% / 80\% of the gain on the categories' shared rankings (the smallest $n$ of the grid that reaches it).}
\label{tab:lfl}
\setlength{\tabcolsep}{3.2pt}
\begin{tabular}{@{}rrrrrrr@{}}
\toprule
& \multicolumn{3}{c}{Neurons} & \multicolumn{3}{c}{Features} \\
\cmidrule(lr){2-4}\cmidrule(l){5-7}
$n$ & held out & own & random & held out & own & random \\
\midrule
\multicolumn{7}{@{}l}{\emph{Share of the precision gain}} \\
1 & 1.2 [0.8, 1.6] & 1.2 & 0.0 & 12.0 [10.3, 13.6] & 12.8 & 1.1 \\
2 & 2.3 [1.8, 2.9] & 2.5 & 0.0 & 34.0 [30.8, 37.2] & 35.6 & 2.7 \\
5 & 6.1 [5.0, 7.2] & 6.2 & 0.0 & 75.6 [72.5, 78.4] & 79.6 & 7.7 \\
10 & 12.7 [10.9, 14.6] & 13.4 & −0.1 & 90.5 [88.6, 92.2] & 95.0 & 16.2 \\
20 & 26.5 [23.7, 29.3] & 27.6 & −0.1 & 93.5 [91.9, 94.8] & 98.7 & 31.3 \\
50 & 52.2 [48.6, 55.5] & 53.9 & 0.0 & 95.3 [93.9, 96.6] & 100.6 & 70.1 \\
100 & 68.7 [65.9, 71.4] & 71.3 & 0.1 & 96.2 [94.8, 97.4] & 100.4 & 99.7 \\
200 & 80.6 [78.6, 82.6] & 83.3 & 0.2 & 96.5 [95.2, 97.6] & 100.4 & 99.8 \\
500 & 90.6 [89.4, 91.9] & 93.2 & 0.6 & 96.9 [95.7, 97.9] & 100.4 & 99.9 \\
1,000 & 96.3 [95.3, 97.3] & 98.0 & 0.8 & 97.0 [95.9, 98.0] & 100.4 & 100.0 \\
\addlinespace
\multicolumn{7}{@{}l}{\emph{Share of the score change along $d$}} \\
1 & 4.5 [4.4, 4.7] & 4.7 & 0.0 & 23.5 [22.9, 24.1] & 24.1 & 3.3 \\
2 & 7.9 [7.7, 8.1] & 8.1 & 0.0 & 39.8 [39.0, 40.6] & 40.7 & 7.4 \\
5 & 15.3 [15.0, 15.6] & 15.6 & 0.0 & 65.9 [64.9, 66.9] & 69.9 & 19.5 \\
10 & 23.2 [22.7, 23.6] & 23.7 & 0.0 & 82.7 [81.5, 83.9] & 91.0 & 33.1 \\
20 & 33.4 [32.9, 34.0] & 34.2 & 0.0 & 91.0 [89.6, 92.3] & 104.0 & 50.7 \\
50 & 50.4 [49.7, 51.1] & 51.9 & 0.1 & 95.0 [93.5, 96.3] & 111.0 & 77.5 \\
100 & 65.4 [64.5, 66.3] & 67.9 & 0.4 & 96.5 [95.0, 97.9] & 99.8 & 97.0 \\
200 & 81.6 [80.5, 82.7] & 85.7 & 0.7 & 97.4 [96.0, 98.8] & 99.7 & 97.4 \\
500 & 105.3 [103.9, 106.6] & 113.1 & 1.9 & 97.3 [95.9, 98.6] & 99.7 & 97.8 \\
1,000 & 125.8 [124.1, 127.4] & 138.2 & 3.8 & 97.5 [96.2, 98.8] & 99.7 & 98.1 \\
\bottomrule
\end{tabular}

\vspace{4pt}
\begin{tabular}{@{}lrrrrrrrr@{}}
\toprule
& \multicolumn{2}{c}{True} & \multicolumn{2}{c}{Near} & \multicolumn{2}{c}{Far} & \multicolumn{2}{c}{All} \\
\cmidrule(lr){2-3}\cmidrule(lr){4-5}\cmidrule(lr){6-7}\cmidrule(l){8-9}
& neurons & features & neurons & features & neurons & features & neurons & features \\
\midrule
Units for 50\% / 80\% & 20 / 200 & 1 / 5 & 100 / 500 & 5 / 10 & 50 / 200 & 5 / 10 & 50 / 200 & 5 / 10 \\
\bottomrule
\end{tabular}
\end{table}

\subsection{Decision features}
\label{app:siteq}

\begin{table}[H]
\centering
\small
\caption{\textbf{The near-miss test at the retriever's output vector}, own main explanations, TopK dictionary with 106{,}496 latents and $k=64$. Intervals: 95\% bootstrap over features. Query side: features with at least 50 query fires, with request lines scored after the 16 fixed histories (the fixed-history scoring). Item side: 253 of the 254 decision features; one never fires on items. Random live: the 376 live features (those that fire at least once) of a seeded uniform draw of latents. Of these, 46 fire on at least 50 queries, and 303 fire on items, 302 of which have an item explanation. They fire on few items (a median of 36 item fires among those 303), so their rows are not matched on fire count, and every comparison between decision and other features uses the matched features. No explanation loses here; a tie means as many strong near misses as strong examples. $^{*}$Under the own-history scoring, the primary scoring (each feature's own histories; \cref{app:protocol}), the matched features pass 87.9\% (131 of 149), the rate that the text compares; the decision features pass as often under either scoring.}
\label{tab:siteq}
\begin{tabular}{@{}llrcrr@{}}
\toprule
Set & Side & Labeled & Passed / tied / lost & Passes, \% & Strong examples, \% \\
\midrule
Decision & query & 248 & 237 / 11 / 0 & 95.6 [92.7, 98.0] & 91.5 [88.7, 94.1] \\
Matched, fixed-history$^{*}$ & query & 149 & 116 / 33 / 0 & 77.9 [71.1, 84.6] & 69.8 [63.1, 76.4] \\
Random live (unmatched) & query & 46 & 34 / 12 / 0 & 73.9 [60.9, 87.0] & 62.2 [50.0, 73.9] \\
\addlinespace
Decision & item & 253 & 187 / 66 / 0 & 73.9 [68.4, 79.1] & 52.4 [47.2, 57.5] \\
Matched non-decision & item & 148 & 101 / 47 / 0 & 68.2 [60.8, 75.7] & 53.2 [46.2, 60.1] \\
Random live (unmatched) & item & 302 & 179 / 123 / 0 & 59.3 [53.6, 64.9] & 41.8 [37.1, 46.6] \\
\bottomrule
\end{tabular}
\end{table}

\begin{figure}[H]
\centering
\includegraphics{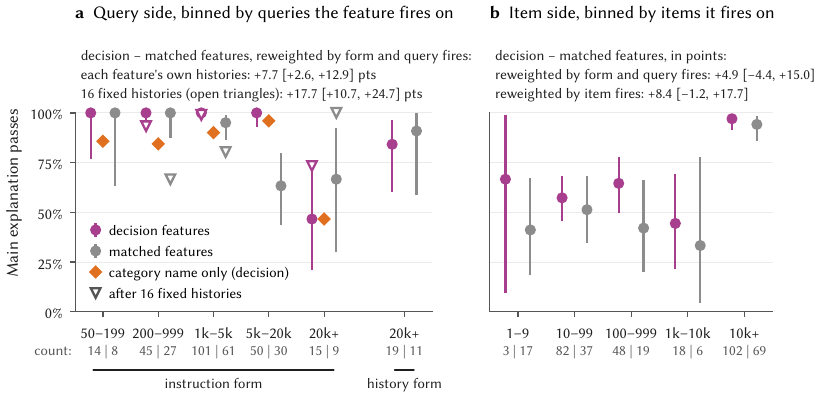}
\caption{\textbf{Decision features against matched features at the retriever's output vector} (TopK, 106{,}496 latents). \textbf{a}, Query side, by test form and number of queries the feature fires on. Circles are pass rates after each feature's own histories, and open triangles the rates after 16 fixed histories, where they differ (history-form features keep their outcome). Diamonds are the rate at which the category name alone (``The instruction asks for the category~$c$'') passes for the same instruction-form decision features. \textbf{b}, Item side, by number of items the feature fires on. Bin labels with k exclude their upper edge (1k--5k stops below 5k). Bars: exact 95\% intervals; count: labeled features (decision $\mid$ matched). The annotations give the pass-rate difference, decision minus matched features, in points, with the matched features reweighted to the decision features' mix of test form and query-fire bin (b gives two reweightings: by test form and query-fire bin, and by item-fire bin); in a, after each feature's own histories and after the fixed histories. Three history-form bins holding one or two features per set are omitted (all passed).}
\label{fig:siteqfixed}
\end{figure}

\paragraph{Explanations pass on queries, without a clear lead on items} On the query side, the explanations of the 248 testable decision features pass for 95.6\% \ci{92.7}{98.0} (counting the six untestable ones as not passed gives 93.3\%). Tested on each feature's own histories, the 149 matched features pass for 87.9\% (131 of 149). Reweighted to the decision features' cells (a cell is a test form crossed with a bin of query-fire counts), the difference is $+7.7$ points \ci{$+2.6$}{$+12.9$} (\cref{fig:siteqfixed}a). Of these points, 7.4 come from instruction-form features with 5{,}000--19{,}999 query fires, where all 50 decision features but only 19 of 30 matched features pass. After the 16 fixed histories alone, the matched features pass only 77.9\%, and the difference is $+17.7$ \ci{$+10.7$}{$+24.7$}. The 20 matched features that pass on their own histories but not on the fixed ones had no strong example or near miss after the fixed histories, so they need a matching history to respond strongly. Another 5, all dense, pass after the fixed histories but tie on their own. We therefore take the own-history difference as the fairer comparison. Paired by feature, this own-history difference is 10.0 points \ci{3.9}{16.2} below the fixed-history difference. A threshold-free score on the fixed histories shows the same query-side lead (AUROC 0.980 against 0.901, $+0.079$ \ci{$+0.049$}{$+0.111$}). On the item side, 73.9\% \ci{68.4}{79.1} of 253 decision features pass, against 68.2\% \ci{60.8}{75.7} of the matched features. Reweighted to the decision features' cells, which bin query fires, the difference is $+4.9$ points \ci{$-4.4$}{$+15.0$}; reweighted by item-fire bin, it is $+8.4$ \ci{$-1.2$}{$+17.7$}. The AUROC difference is unresolved ($-0.013$ \ci{$-0.057$}{$+0.030$}). \Cref{tab:siteq} also tests random live features, drawn among the features that are not dead (\cref{app:protocol}). On the item side, those that fire on few items pass far less often: 36.7\% (40 of 109) at 1--9 item fires, against 100\% (37 of 37) at 1{,}000--9{,}999. This is why every comparison between decision and matched features is matched on fire count. The random-live rows of \cref{tab:siteq} are not matched.

\paragraph{A category-only baseline} Decision features are selected through category instructions, so many of their query explanations name a category, and a request line naming that category is an easy example to generate. To measure how much of the pass rate this explains, the blind tester also received a category-only explanation for each testable decision feature, ``The instruction asks for the category~$c$'', with $c$ the category whose instruction gave the feature the largest summed signed credit. For the one feature without such a category, the explanation used the text of its strongest instruction. For the instruction-form features, on their own histories, the category-only explanations pass for 87.1\% (196 of 225) and the real explanations for 96.4\% (217 of 225), a difference of $+9.3$ points \ci{$+5.8$}{$+13.7$}. Paired, 21 features pass only with the real explanation and none only with the category-only explanation (exact McNemar $p = 9.5 \times 10^{-7}$). Under the strict rule, the instruction-form decision features' explanations pass 96.4\%, the matched features' 86.7\% and the category name 78.7\%. The real explanations thus lead the category name by 17.8 points \ci{$+12.9$}{$+23.1$}, with 40 features passing only with the real explanation and none only with the category name, and they lead the matched features by 9.8 \ci{$+4.0$}{$+17.4$}, reweighted to the decision features' cells. Under the basic rule, at 10{,}000 or more query fires the real explanations do not lead: the same 21 of the 29 features pass with both kinds of explanation and the rest with neither, so for these dense features the outcome does not depend on the explanation. On the 135 instruction-form matched features, real explanations pass 87.4\%, against 87.1\% for the category-only explanations on decision features (difference not tested). The decision features' real explanations pass 9.0 points more often than these matched features'. After the 16 fixed histories, the real explanations lead the category name by $+12.4$ \ci{$+8.2$}{$+17.4$} (96.4\% against 84.0\%).

\paragraph{Insertion and ablation} Both tests use the decision features on 1{,}800 pairs: the true, four near and four far instructions of each of the 200 attribution users. The decision features were selected on these pairs, so the test is in-sample. For each pair we add its change in decision-feature codes, $\sum_f (z_f(s)-z_f(e))\,W_f$, to the empty-instruction query (\emph{insertion}) or subtract it from the steered query (\emph{ablation}), and search exactly over all items. A pair changes a median of 18 decision features for true and near instructions and 27 for far ones. A control draws, for each pair, as many matched or random live features as the pair has changed decision features and gives them the decision features' code changes, one to each. A third control is a random direction. Every control is rescaled to the norm of the decision features' summed change. For the four far categories, insertion reproduces 97.1\% \ci{96.3}{97.8} of the instruction's gain in precision, and ablation removes 99.9\% \ci{99.8}{99.9}. For true instructions, insertion reproduces 90.7\% \ci{88.1}{92.9} of the gain and ablation removes 83.4\% \ci{80.3}{86.4}. For near categories, the shares are only 20.2\% \ci{17.8}{22.8} and 36.3\% \ci{33.7}{38.9}. The controls reproduce none of the gain and remove at most 6.8\% of it. The shares follow the selection's coverage. Each far category had its own top 30 features, and the true instructions had each user's top 3 plus a pooled top 30. The 183 near categories shared one pooled top 30 (\cref{app:protocol}). When features are ranked per category instead, as in \cref{fig:lfl}, ten of them recover 89.0\% of the near categories' gain on held-out users. At the output vector these operations are linear, so this test is close to a consistency check of the dictionary's reconstruction. Beyond that check, the test adds two things: for far and true categories the selected features carry the shift while equal-norm controls recover none of it, and the effect follows the selection's coverage.

\subsection{Layer 38: features against neurons}
\label{sec:r38}

\paragraph{Features and nearby neurons, matched on density} At the output vector there are no neurons to compare with: the query vector is a sum of writes from every layer. At layer~38, the residual stream's features and the neurons of nearby layers can be compared on the same corpus, each against its own maximum. We drew 20 random retriever neurons from each of layers 36--40, leaving out the audit sample's neurons. We recorded both poles of each neuron over the full 9.93B-token corpus, as for the audit and the layer-38 features, and labeled and tested them with the audit protocol end to end. The basic rule passes 190 of the 200 poles (95.0\% \ci{92.0}{98.0}; 37, 38, 39, 37 and 39 of 40 by layer), and the strict rule passes 129 (64.5\%). Their examples fire strongly 68.6\% \ci{64.4}{72.7} of the time, and their mean AUROC is 0.950 \ci{0.938}{0.961}. The 300 random layer-38 features pass 91.3\% \ci{88.0}{94.3}, with 75.9\% \ci{72.3}{79.4} strong examples and a mean AUROC of 0.903 \ci{0.885}{0.920}. We count each unit's firing density, the number of positions at or above 30\% of its own maximum, in the same way on the same corpus for neurons and features, and bin densities by factors of ten. Every neuron falls in a bin that also holds features. We reweight the features to the neurons' distribution over these bins. Neurons minus features is then $+4.9$ points \ci{$-0.9$}{$+10.3$} in passes and $-4.3$ points \ci{$-9.9$}{$+1.4$} in strong examples, and $+0.060$ \ci{$+0.037$}{$+0.084$} in AUROC. So neither the pass rate nor the strong-example rate separates the random neurons from the random features (both intervals include zero), and the neurons have the higher AUROC. For comparison, the audit's own retriever poles in these five layers pass 48 of 54 (difference from the random neurons' rate not tested).

\paragraph{Ties at layer 38} The 211 layer-38 decision features pass 78.2\% \ci{72.5}{83.9} on FineWeb and 81.0\% (171 of 211; exact Clopper--Pearson interval \ci{75.1}{86.1}) in task contexts, against task maxima. All 40 non-passes in task contexts are instruction-form ties in which every example and every near miss is strong. For these features, the readout after the empty instruction, before any text generated from an explanation is added, already reaches a median 0.46 of the task maximum, above the 30\% bar. The 30\% rule loses resolution when unrelated text already reaches the bar, so it is uninformative for these features.

\subsection{Dictionary size and sparsity}
\label{app:composition}

\begin{table}[H]
\centering
\small
\caption{\textbf{Size $\times$ $k$ sweep of TopK dictionaries at the retriever's output vector} (learning rate $2\times10^{-4}$, which gave lower held-out error than $4\times10^{-4}$ in every configuration; 50{,}000 steps of 4{,}096 vectors). EV: explained variance on the decision queries held out from dictionary training; gate: met when the dictionary passes both reconstruction checks of \cref{app:protocol} (EV $\geq 0.80$ and a median absolute error share of at most 20\%); error: median absolute share of the shift's score change along $d$ left in the reconstruction error, \%; never fire: latents that fire on none of the 12.66M items and 1.24M query vectors, \%. Labeling (where run): decision features whose explanations pass, item side (at least 50 item fires) and query side (at least 50 query fires), \% (decision features with at least 50 fires on that side in parentheses).}
\label{tab:sweep}
\begin{tabular}{@{}rrrcrrrr@{}}
\toprule
Latents & $k$ & EV & Gate & Error & Never fire & Items & Queries \\
\midrule
32{,}768 & 64 & 0.863 & met & 3.4 & 0.0 & 80.0 (125) & 97.9 (144) \\
106{,}496 & 64 & 0.865 & met & 3.6 & 0.7 & 76.6 (209) & 95.6 (248) \\
262{,}144 & 64 & 0.862 & met & 3.8 & 11.8 & -- & -- \\
524{,}288 & 64 & 0.863 & met & 3.7 & 26.3 & 72.2 (108) & 93.8 (146) \\
32{,}768 & 128 & 0.887 & met & 2.7 & 0.3 & -- & -- \\
106{,}496 & 128 & 0.889 & met & 2.8 & 5.3 & -- & -- \\
262{,}144 & 128 & 0.888 & met & 2.9 & 18.9 & -- & -- \\
524{,}288 & 128 & 0.887 & met & 2.7 & 34.2 & 78.3 (138) & 96.6 (149) \\
\bottomrule
\end{tabular}
\end{table}

\paragraph{Size and sparsity of the dictionary}\label{sec:robustness} TopK dictionaries at four sizes and two values of $k$ (\cref{tab:sweep}) differ little in explained variance and reconstruction error. The four dictionaries that we labeled differ little in pass rates. Larger dictionaries leave more latents unused: from 0.0\% to 26.3\% of latents never fire at $k=64$, and from 0.3\% to 34.2\% at $k=128$. Explained variance is flat in size and rises with $k$, from 0.862--0.865 at $k=64$ to 0.887--0.889 at $k=128$. Three more of these dictionaries, each with decision features selected by the rule of \cref{app:protocol} and 150 of them drawn at random for labeling with the main protocol, give similar pass rates for the sampled decision features. On the item side, 72.2--80.0\% of their decision features with at least 50 item fires pass, against 76.6\% (160 of 209) for the main dictionary under the same restriction (73.9\% over all 253 of its decision features with an item test; \cref{app:siteq}). On the query side, 93.8--97.9\% pass, against 95.6\% for the main dictionary under the same restriction.

\subsection{The instruction as a vector}
\label{app:instruction}

\paragraph{A shared direction} We test one instruction template, ``\texttt{Next category:~c}'', with $c$ among the 1{,}799 of the 2{,}000 vocabulary categories that label at least one item (the comparison over all vocabulary categories below is the exception). The retriever (\cref{sec:retriever}) is trained with a hinge that penalizes a cosine below 0.7 between the steered query and the history vector, and it reads the history and the instruction in one prompt. It moves the query along a mostly shared direction. For the attribution users, we take the far, near and true user--instruction pairs whose category another user also receives as the same kind of instruction. Within each category and kind, the user's change in the query vector, $\delta_u$, has a median $\cos^2$ of 0.93--0.95 with the other users' mean change $m_u$, the share of its squared length that lies along $m_u$. The median $\cos^2(\delta_u, m_u)$ is 0.948 \ci{0.944}{0.951} for far categories, 0.935 \ci{0.931}{0.938} for near and 0.935 \ci{0.927}{0.942} for true ones (intervals clustered by user). Added to a user's own empty-instruction query, $m_u$ reproduces 82\%, 78\% and 69\% of the steered query's top 250 (raw overlap, not net of what $q_e$ already shares) for far, near and true categories. On 8 of the selection users, each given all 2{,}000 categories, we took each category's direction, $m_c^{(8)}$, as the mean shift of the other seven users. There, the median $\cos^2$ of a user's shift is 0.928 with its own category's direction $m_c^{(8)}$, against 0.698 with the most similar other category's, 0.055 with a random other category's and 0.240 with the mean shift over all 2{,}000 categories. So the direction is specific to the category rather than one shift shared by all categories. The hinge does not build this in. We retrained the retriever without the hinge at seed 42 and compared it with the hinged retriever on H100 GPUs, with the same 200 users, instructions and code. Without the hinge, the median $\cos^2$ is higher: 0.962, 0.953 and 0.949 for far, near and true categories, against 0.948, 0.935 and 0.934 with the hinge. The 0.935 given above for true categories comes from a B200 run of the same hinged checkpoint. Without the hinge, the residual, the share of $\delta_u$'s squared norm that lies off $m_u$, is also smaller than with the hinge for 96.8\% of the 800 far pairs, 98.6\% of the 726 near pairs and 100\% of the 158 true pairs. The instruction loss, which pulls every steered query toward items of category $c$, may still favor a shared direction.

\begin{figure}[H]
\centering
\includegraphics{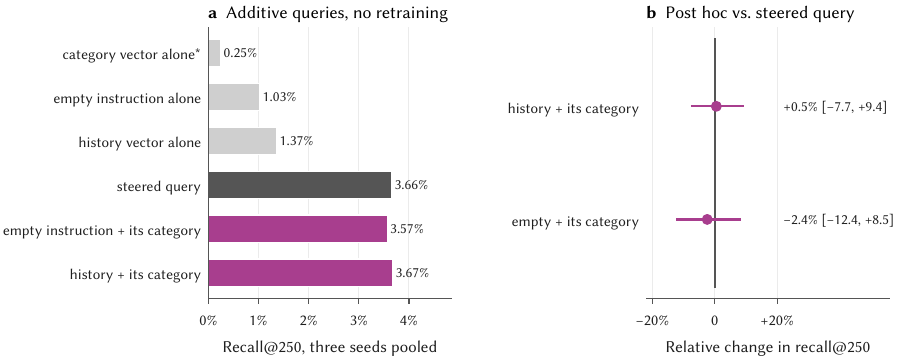}
\caption{\textbf{The instruction acts largely as a vector} (one template, seed-pooled recall on the pre-specified evaluation). \textbf{a}, Recall@250, three seeds pooled, for parts of the query and their sums, all from one set of re-embedding runs. A category vector is the mean change that the instruction for the category causes in 64 reference users outside training and evaluation. Measured from the empty-instruction query, it is $v_c^{e}$ (``empty instruction + its category''); measured from the history vector, it is $v_c$ (``history + its category''). $^{*}$: $v_c^{e}$ used as a query on its own. \textbf{b}, The two post-hoc sums of panel a against the steered query: relative changes in recall@250 with paired 95\% user-bootstrap intervals.}
\label{fig:instruction}
\end{figure}

\paragraph{User plus category comes close to the steered query, post hoc} We replace the steered query by the user's history vector plus a category vector $v_c$, the mean change that the instruction for $c$ causes from the history vector over 64 reference users, dictionary-split users outside training and evaluation (not $m_c$, the selection users' mean shift of \cref{sec:siteq}). On the pre-specified evaluation, with three seeds pooled, this sum reaches recall@250 of 3.67\% (207 hits), against 3.66\% (206) for the steered query on the same re-embedding runs. The relative difference is $+0.5$\% \ci{$-7.7$}{$+9.4$} (\cref{fig:instruction}a,b). \Cref{app:retriever} explains why recall differs by at most two hits per seed between kinds of run. On the same re-embedding runs, the history vector alone reaches 1.37\% (77; 1.40\% in the main runs). With the empty-instruction query as the base, and the category vector $v_c^e$ measured from that query (\cref{fig:instruction}), the sum reaches 3.57\% (201 hits; a relative difference of $-2.4$\% \ci{$-12.4$}{$+8.5$}). These intervals exclude a relative cost in recall larger than about 8\% with the history vector as the base, and larger than 12\% with the empty-instruction query, but not a smaller cost. The two base vectors answer different questions. The empty-instruction query sits where the steered query is read, so the change from it isolates the category name. The history vector never sees the instruction, so adding to it tests whether the whole effect of the instruction line is one added vector.

\paragraph{Negation} Trained only on ``\texttt{Next category:~c}'', the retriever reads a negated instruction as an instruction for the category. For the 200 attribution users, with $X$ each user's true category, ``\texttt{Next category:~not X}'' puts 70.2\% \ci{67.6}{72.7} of the top 250 in $X$, against 74.3\% for ``\texttt{Next category:~X}'' and 10.3\% for the empty instruction (\cref{tab:negation}). The negated instruction thus brings 93.6\% \ci{92.0}{95.0} of the gain that the instruction for $X$ brings. In contrast, subtracting $X$'s direction (the other users' mean change for $X$) from the empty-instruction query removes $X$. These comparisons use the 162 users whose category $X$ occurs in another user's true, near or far pair, a wider set than the 158 true pairs above, which need another user with the same true category. After subtraction, only 0.1\% \ci{0.0}{0.3} of the top 250 carries $X$, 11.6 points \ci{9.0}{14.4} below the empty-instruction query. Adding the direction instead keeps 94.9\% \ci{93.2}{96.4} of the gain. The users' future positives that do not carry $X$ are too few to show what subtraction costs: between 2 and 8 of them reach the top 250 under any query.

\begin{table}[H]
\centering
\scriptsize
\caption{\textbf{Negation on the retriever} (seed 42; the 200 attribution users, with $X$ each user's true category; exact search over all items; 95\% intervals from 10{,}000 bootstrap resamples of users). $X$ share: the share of the top 250 that carries $X$. Overlap: the share of the top 250 of ``\texttt{Next category:~X}'' that the query also retrieves. Share of the gain: the query's $X$ share minus the empty-instruction query's, as a share of the same difference for ``\texttt{Next category:~X}'', pooled over the users for whom that difference is positive. The vector rows add $X$'s direction to the empty-instruction query or subtract it, with the direction computed from the other users only.}
\label{tab:negation}
\setlength{\tabcolsep}{3.2pt}
\begin{tabular}{@{}lrrr@{}}
\toprule
Query & $X$ share (\%) & Overlap (\%) & Share of the gain (\%) \\
\midrule
``\texttt{Next category:~X}'' & 74.3 [72.0, 76.6] & 100 & 100 \\
``\texttt{Next category:~not X}'' & 70.2 [67.6, 72.7] & 58.0 [55.7, 60.3] & 93.6 [92.0, 95.0] \\
``\texttt{Next category:~anything but X}'' & 70.0 [67.5, 72.5] & 51.5 [49.1, 54.0] & 93.3 [91.8, 94.6] \\
``\texttt{Next category:~anything except X}'' & 68.4 [65.8, 70.9] & 53.4 [51.2, 55.6] & 90.6 [89.2, 92.0] \\
Empty instruction, ``\texttt{Next category:}'' & 10.3 [8.0, 12.7] & 3.9 [2.9, 5.2] & 0 \\
History vector & 15.9 [12.6, 19.5] & 8.6 [6.8, 10.6] & 8.8 [5.5, 12.3] \\
\midrule
\multicolumn{4}{@{}l}{\textit{The 162 users whose category $X$ occurs in other users' pairs; $X$'s direction is the other users' mean change for $X$}} \\
Empty instruction & 11.8 [9.1, 14.6] & 4.6 [3.3, 6.0] & 0 \\
Empty instruction $+$ $X$'s direction & 70.7 [67.7, 73.5] & 66.9 [64.6, 69.0] & 94.9 [93.2, 96.4] \\
Empty instruction $-$ $X$'s direction & 0.1 [0.0, 0.3] & 0.3 [0.0, 0.8] & −18.7 [−24.2, −14.0] \\
\bottomrule
\end{tabular}
\end{table}

\paragraph{Composition} The retriever was not trained on ``\texttt{Next category:~X and Y}'' either. Yet for a $Y$ from the user's history (200 users, seed 42), adding the two categories' directions $m_X^{(8)}+m_Y^{(8)}$ to the empty-instruction query puts 71.4\% of the top 250 in either category, against 68.6\% for this instruction. The sum favors $X$ (47.3\% against 41.6\% in $Y$), whereas the instruction favors $Y$ (36.9\% against 47.7\%).

\subsection{Consistency checks}
\label{app:checks}
Each check below compares a computation in these appendices with a separate computation or recording of the same quantity.
\begin{itemize}[leftmargin=1.2em]
\item \textbf{Scorers of the main dictionary and the matched features} (\cref{app:protocol}). For the main dictionary, the item side reproduced all 553 calibration contexts exactly, and the query side reproduced 584 contexts to a 99th-percentile difference of $3\times10^{-6}$ of the maximum. For the matched features, 148 of 148 item-side contexts were exact, and the query side reached $3\times10^{-6}$ over 298 contexts.
\item \textbf{Recall on each kind of run} (\cref{app:retriever}). The steered query's recall@250 is 3.62\% (204 hits) on compiled runs and 3.66\% (206) on the re-embedding runs of the post-hoc sums (\cref{app:instruction}). Each is within one pooled hit of the canonical 3.64\% (205) of the eager runs, and within two hits for any seed. Every comparison pairs runs of the same kind.
\item \textbf{Untrained controls} (\cref{app:lineage}). Each network had three scoring runs, one for the probes of each of the labeler's first two answers and one for the tester texts. Each of these nine runs first rescored 200 calibration contexts, one per pole, and reproduced their recorded activations exactly.
\item \textbf{Activations on the fixed FineWeb sample} (\cref{app:lineage}). At the audit's contexts inside the sample, the activations behind \cref{tab:actchange} match the audit's recorded activations ($r \geq 0.99995$, all signs equal). They come from one H100 run. A second run on eight B200 GPUs with a different attention kernel gives the same median correlations over all poles to three decimals (per-unit correlation between the two runs: median 0.9996, minimum 0.984).
\item \textbf{The history's computations, on the shift} (\cref{app:history}). Applied to the 71 true-category pairs of the held-out users, the computations of \cref{app:history} reproduce the true-category neuron results behind \cref{fig:lfl} and \cref{tab:lfl} exactly, on the categories' shared rankings and the per-user rankings, at all 10 values of $n$, both points and intervals. The recomputed neuron vectors match those of \cref{sec:spread} to a relative error of at most $1.4\times10^{-6}$, and their projections on $d$ match the credits of \cref{sec:spread} with a correlation of 0.99998 over 71{,}000 pair--neuron values (the top 1{,}000 neurons of each of the 71 pairs). The history vectors recomputed in float32 for the decomposition match the vectors used for retrieval with a cosine of at least 0.99975.
\item \textbf{The rebuilt per-category rankings} (\cref{app:history}). On 18 pairs of the attribution users, their neuron credits reproduce those of the main analysis (correlation at least 0.99994, median 0.99998, slope 0.9998, 99.4\% of the top 1{,}000 shared).
\item \textbf{The shift on the history's measures} (\cref{app:history}). This computation first reproduced exactly the matching cells of \cref{tab:lfl} and the one-vector point of \cref{fig:lfl}.
\item \textbf{Scorer for the history's top features} (\cref{app:history}). Before testing, the scorer was checked against the recorded activations of calibration contexts (\cref{app:protocol}). On the query side, the 99th-percentile relative difference over 476 contexts was $3\times10^{-6}$. On the item side, the contexts of 243 of the 244 features were reproduced exactly, and those of the remaining feature to within the same relative difference.
\item \textbf{Readout patching on two kinds of GPU} (\cref{app:patching}). The H100 run and the earlier B200 run, which used another attention kernel, selected identical neuron lists for the 14{,}400 patches the two runs share ($n \leq 200$, top and random), and they agree pair by pair (Pearson $r \geq 0.9999$).
\item \textbf{The position-against-selection run} (\cref{app:patching}). Its readout-credit lists are identical to the readout run's, and its random controls stay within 0.1\%.
\item \textbf{Scoring the top neurons on the retriever's own inputs} (\cref{app:patching}). Every scoring run reproduced the poles' calibration contexts (99th percentile of the relative difference 0; maximum 1.8\%).
\item \textbf{Neuron vectors for the shift's recovery curves} (\cref{app:patching}). Projected on $d$, the neuron vectors recomputed on H100 GPUs reproduce the credits of \cref{sec:spread}, which came from B200 GPUs, with a per-pair correlation of at least 0.99989 (median 0.99998) over every pair's own top 1{,}000 neurons.
\item \textbf{CPU search for the one-vector queries} (\cref{app:patching}). For the steered and empty-instruction queries, the counts of category-matching items among the top 250 differ from the GPU search by at most 2, and are identical for 86.8\% of the 1{,}652 queries.
\item \textbf{Layer-38 neurons and features on two kinds of GPU} (\cref{sec:r38}). The neurons were scored on H100 GPUs and the features on B200 GPUs. On the neurons' calibration contexts, the H100 scorer reproduced the recorded activations to a median relative difference of 0.66\%.
\end{itemize}

\end{document}